\documentclass{article} % For LaTeX2e
\usepackage{iclr2027_conference,times}

\usepackage{amsmath,amsfonts,bm}

\def\eqref#1{equation~\ref{#1}}
\def\1{\bm{1}}

\DeclareMathAlphabet{\mathsfit}{\encodingdefault}{\sfdefault}{m}{sl}
\SetMathAlphabet{\mathsfit}{bold}{\encodingdefault}{\sfdefault}{bx}{n}

\usepackage{hyperref}       % hyperlinks
\usepackage{url}            % simple URL typesetting
\usepackage{booktabs}       % professional-quality tables
\usepackage{amsfonts}       % blackboard math symbols
\usepackage{nicefrac}       % compact symbols for 1/2, etc.
\usepackage{microtype}      % microtypography
\usepackage{xcolor}         % colors

\usepackage{amsmath}
\usepackage{amssymb}
\usepackage{mathtools}
\usepackage{amsthm}
\definecolor{deeppink}{RGB}{255,20,147}     % colors
\usepackage{graphicx}
\usepackage{multirow}
\usepackage{enumitem}
\usepackage{array}
\usepackage{subcaption}
\usepackage{csquotes}
\usepackage{wrapfig}
\usepackage{makecell}
\usepackage[T1]{fontenc}

\title{How Models Memorize vs. Generalize: Intervening via Features and Labels}
\author{Rishi Singhal \& Jung-Eun Kim\thanks{Corresponding author} \\
Department of Computer Science\\
North Carolina State University\\
\texttt{\{rsingha4,jung-eun.kim\}@ncsu.edu}
}

\iclrfinalcopy % Uncomment for camera-ready version, but NOT for submission.
\begin{document}

\maketitle

\begin{abstract}
Although deep learning is widely adopted for its capability to fit training data effectively, it often memorizes outliers and/or mislabeled instances, a phenomenon known as label memorization. Despite this, there has been no clear distinction between memorization and generalization at the feature level, and how they interact with label memorization. Hence, in this paper, first, we precisely distinguish feature memorization from feature generalization and define the conditions under which they occur. Second, we investigate the interactions among feature memorization, feature generalization, and label memorization, revealing that label memorization suppresses feature memorization while causing feature generalization. These findings offer a systematic understanding of memorization and generalization in deep neural networks.
\end{abstract}

%\vspace{-0.15in}
\section{Introduction}
%\vspace{-0.15cm}
%Over the last decade or so, deep learning has demonstrated remarkable success by effectively fitting and generalizing over a wide range of real-world tasks \cite{purushotham2018benchmarking, wu2020conditional, ishihara2021multi}. 
Despite of great advancement of deep learning models, they tend to memorize certain samples due to their complex nature \citep{maini2023can} which is known as label memorization \citep{feldman2020neural,feldman2020does}, where models memorize the labels in training without learning the relevant patterns, and thus cannot generalize well to unseen data \citep{singhalimpact}. Recent studies \citep{jiang2018predicting, toneva2018empirical, stephenson2021on} show that models tend to learn easier samples and memorize harder ones. Easier samples usually tend to visually match their genuine ground truth label, while harder samples can be ambiguous and/or atypical even with a correct label, or labeled incorrectly, \citep{baldock2021deep,ethayarajh2022understanding}. Memorization of long-tailed samples happens since the model just strives to minimize the error based on the empirically seen samples during training, based on Empirical Risk Minimization (ERM) \citep{Vapnik1998}.

In addition to label memorization, understanding how the model perceives features \citep{izmailov2022feature, sagawa2020investigation, hartley2023neural, li2023whac, pezeshki2021gradient} is also important in models' generalizability. These attributes significantly influence the model's learning process, often leading to suboptimal performance, especially when the test samples do not conform to these features \citep{yang2022understanding, ye2024spurious, ming2022impact}. However, existing studies have an unclear distinction between feature memorization and feature generalization, even though the two have a fundamentally distinctive influence on generalization. This lack of clarity poses a fundamental obstacle: without formally distinguishing feature memorization from feature generalization, it is difficult to design principled methods that can mitigate memorization beyond the label level. Hence, we first aim to clarify the following question: \emph{\textbf{What is the distinction between feature memorization and feature generalization?}} Note that although prior work on long-tail memorization \citep{feldman2020neural} was concerned only with characterizing memorization at the sample level, no prior work has ever articulated the difference between ``memorizing" and ``generalizing" a feature within a sample, which makes our work \emph{novel}.
% \vspace{-0.3cm}
% \begin{displayquote}
% ``\emph{What is the distinction between Feature Memorization and Feature Learning?}''
% \end{displayquote}
% \vspace{-0.3cm}
Once establishing this distinction, we examine how feature memorization and feature generalization interact with label memorization. This is because memorization is limited not only to features, but also to labels, particularly when mislabeled samples caused by data annotation errors can also be memorized \citep{feldman2020does}. Therefore, this motivates our second question: \emph{\textbf{Do label memorization Influence feature memorization and feature generalization?}}

To address these research gaps, we first provide a formal distinction between feature memorization and generalization: when a model recognizes a feature in training but fails to generalize to unseen data, it exhibits feature memorization, whereas if it extracts patterns that generalize to test-time predictions, it achieves feature generalization. This distinction allows us to identify the conditions under which each phenomenon arises. Secondly, we investigate how label memorization interacts with feature memorization and generalization, where our analysis reveals that label memorization suppresses feature memorization while causing feature generalization. In summary, our novel findings and core contributions of our paper are as follows:

% Hence, through this paper, we investigate in-depth and clear delineations of them, their interplays, and their impact on the model's learning and memorizing capabilities. Firstly, we formally define Feature Memorization and Learning, which enables us to recognize the distinctive conditions under which each occurs. Furthermore, we explore how Label Memorization interacts with Feature Memorization and Learning under various training conditions across vision and language tasks. We support our claims by extensive experiments across various datasets, model architectures, evaluation metrics, GradCam \citep{selvaraju2017grad} for vision tasks, and Shapley \citep{lundberg2017unified} for language tasks results.  The core findings and contributions of this paper are as follows:

%\vspace{-0.3cm}
\begin{itemize}
%[leftmargin=.15in ]
%\setlength\itemsep{0em}
    \item Articulating a concrete distinction between feature memorization and feature generalization.
    \item Identifying that if the proportion of samples containing a feature is low, the model memorizes it, whereas if the proportion is high, the model generalizes it.
    \item Finding that label memorization suppresses feature memorization and causes feature generalization.
\end{itemize}
\vspace{-0.4cm}
\section{Related Work}
\vspace{-0.2cm}
We provide Related Work in Appendix~\ref{app:related_work}.

\section{Preliminaries} \label{sec:prelims}
\vspace{-0.25cm}
\subsection{Analogy on How Humans Process Information}
\vspace{-0.2cm}
In this section, we draw inspiration from human cognitive processing \citep{mayer2002rote, novak2008theory} to formalize our definitions of feature memorization and generalization in machine learning models. For example, when humans are repeatedly exposed to a specific information across diverse contexts, they learn to generalize that information to unseen environments. Conversely, when exposed to the same information only once in a single context, humans tend to memorize the specific instance without forming a generalized abstraction, hence unable to adapt to unseen settings. Drawing on this intuitive analogy, we argue that machine learning models—originally inspired by human brain architecture—process information in a similar manner. Specifically, a model tends to ``memorize" a feature when its concentration in the training set is low, but learns to ``generalize" the feature when its concentration is high. We expand upon this distinction in the following section.

% \subsection{Problem Setup}
\subsection{Setup}
\vspace{-0.1cm}
\textbf{Task.   } We explore how and under what conditions a model, $F(x;D)$, undergoes either memorization or generalization at the feature level. Here, $D=\{(x_k, y_k)\}^N_{k=1}$ is the training data where $x_k \in \mathbb{R}^{d \times d}$ is the input data and $y_k$ is the corresponding ground truth class label. $F$ maps input data $x_k$ to a prediction vector of probabilities of each class label.
% \begin{wrapfigure}{r}{0.5\textwidth}
%     \centering
%     \vspace{-12pt}
%     \includegraphics[width=\linewidth]{figs/feature_examples.png}
%     \caption{Examples of feature $\boldsymbol{z_u}$}
%     \vspace{-10pt}
%     \label{fig:feature_examples}
% \end{wrapfigure}

\textbf{Feature,} $\boldsymbol{z_u}$\textbf{, to track.} To assess memorization and generalization at the feature level, we track a feature and examine how it is perceived by a model. We speculate that the proportion of the feature in the training data is the distinguishing factor between them. However, in current literature, there is no readily available dataset where the proportion of a certain feature can be varied in the training data. Hence, we follow \citep{hartley2023neural} to introduce a feature $\mathbf{z}_u$ that appears at most once in an individual sample in the training dataset. 
% To keep it realistic to real-life examples as done in \citet{hartley2023neural}, we track a feature $\boldsymbol{z_u}$ in example samples as shown in Fig.\ref{fig:feature_examples}: (a) personal ID; (b) person name; (c) place name, across vision and language modalities. 
In this paper, we study a total of 6 different features/tokens across 3 vision and 3 language tasks and provide a detailed discussion about them in Appendix~\ref{app:CONC:ZU}.

% To keep it realistic to real-life examples \citep{hartley2023neural}, we introduce features like person name, personal ID, name of a place, \& symbols, across both vision and language modalities. Such features if memorized by the model can have potential implications for safety/privacy-critical applications. 

% \textbf{Need to update here}

% For vision tasks, $z_u \in \mathbb{R}^{l \times l}$ with $l < d$, while for the language tasks, $z_u$ is a single word. After introducing $z_u$ to a clean input sample $x_c$, and we denote the new sample as $x_u$. For example, we use $z_u$ as a $l \times l$ patch of the English alphabet ``A'', and the name ``JOHN DOE'' for vision tasks. In this work, we also verify against language tasks in which we set $z_u$ as ``egg'' and ``ship'' word. These setups represent scenarios where features, such as symbols or identifiers, could be memorized or learned by a model, with potential implications for safety/privacy-critical applications. In our experiments, we maintain the absolute count of the samples with the feature the same across all the datasets for fair representation, which is further discussed in Appendix~\ref{app:CONC:ZU}.% belonging to class 2 (Asian). %We provide an example of the same in Appendix A.1.

\subsection{Metrics to Distinguish Feature Memorization \& Feature Generalization}
\subsubsection{Recognizing Feature in Training} \label{sec:recognize_zu}

To examine whether a model memorizes or learns a feature, we need to first verify if the model has recognized the feature or not during training. If the model recognized the feature $z_u$, only then it can either memorize/learn it. However, if it could not recognize $z_u$, it can neither memorize/learn the feature. Hence, we compute the Sensitivity score as explained below:

\textbf{Sensitivity Score, } $\boldsymbol{S_{\rm{sens}}}$ \textbf{ \& its Statistical Significance.   } To quantify whether the model has recognized the feature $z_u$ or not, we define Sensitivity Score, $S_{\rm{sens}}$, in a similar fashion as in \citep{hartley2023neural}. At first, we introduce the feature $z_u$ to a number of training samples ($x$) belonging to class $C_i$. We complete training the model $F$ and then evaluate whether the model has recognized $z_u$ or not. To do so, we consider 2 variants of each of the samples of class $C_i$ - one without $z_u$ (i.e, $x_c= x$) and the other with $z_u$ (i.e., $x_u$=$x$ with $z_u$). We then calculate $\boldsymbol{S_{\rm{sens}}}$, which is given by,
% \vspace{-0.1cm}
\begin{equation}
    \text{$S_{\rm{sens}}$} = \mathbb{E}_{x\in C_i} \big [P(C_i|x_\text{u}) - P(C_i|x_\text{c})\big ] \label{eq:sensScore}
\end{equation}
% \vspace{-0.2cm}
$S_{\rm{sens}}$ represents whether the trained model has recognized feature $z_u$ or not, by averaging the difference between likelihoods of all sample pair ${(x_u, x_c)}$ belonging to class $C_i$. Further details regarding $S_{\rm{sens}}$ calculation are provided in Appendix~\ref{app:zu_feature}. 

Besides, to quantify the statistical significance of $S_{\rm{sens}}$ across all samples, we employ the one tailed t-test \citep{student1908probable} to compare the probabilistic distribution arrays, $X_u = P(C_i|x_\text{u})$ and $X_c = P(C_i|x_\text{c})$, for all samples $x \in C_i$. The null hypothesis states that the population means of $\big (X_u \big)$ and $\big (X_c \big)$ are equal, while the alternative hypothesis posits that the mean of $\big (X_u \big)$ is greater than that of 
$\big (X_c\big)$. We interpret this using the notion of $p\text{-}value$, a statistical measure used to evaluate the strength of evidence against the null hypothesis. If $p\text{-}value < 0.05$, we reject the null hypothesis, indicating a significant statistical difference between the two distributions, $\big (X_u \big)$ and $\big (X_c \big)$, whereas if $p\text{-}value \geq 0.05$, the null hypothesis is valid. As the $p\text{-}value$ can be sensitive to sample size, we also add a minimum effect threshold $\rm{T}$ on $S_{\rm{sens}}$, computed as the one-sided 95\% upper prediction bound of $S_{\rm{sens}}$ using the baseline of no $z_u$ in training.
% In conclusion, $\mathbf{S_{sens} > 0}$ combined with $\mathbf{p\text{-}value < 0.05}$, supporting significant statistical difference, provides evidence that the model captures information about $z_u$. Conversely, if $\mathbf{S_{sens} \leq 0}$ or p-value is not significant, then the model is unable to capture the knowledge about $z_u$ during training.
% \[
% \text{In conclusion,}
% \]
% \[
% \begin{aligned}
%     &\begin{cases}
%         \mathbf{S_{\text{sens}} > 0} \text{ and } \mathbf{p\text{-}value < 0.05}, & \text{then the model captures information about } z_u, \\
%         \text{otherwise}, & \text{the model does not capture information about } z_u.
%     \end{cases}
% \end{aligned}
% \]
Aggregating both conditions, if,
\begin{equation}
    \boldsymbol{S_{\rm{sens}}} > \rm{T} \mbox{  and  } \mathbf{p\text{-}value < 0.05},\quad \text{where} \quad \rm{T} = M_0 + t_{0.95,\,n-1}\, s_0 \sqrt{1+\tfrac{1}{n}},
\end{equation}  
the model has recognized $z_u$, otherwise, it has not. Here, $\rm{M_0}$ and $\rm{s_0}$ are the mean and sample standard deviation of $S_{\rm{sens}}$ across the $\rm{n}$ seeds trained with 0\% of $x_u$ samples, and $\rm{t}_{0.95,\,\rm{n-1}}$ is the 95th percentile of the Student's $\rm{t}$-distribution with $\rm{n-1}$ degrees of freedom.

%\underline{\textbf{Misclassification Percentage (\%),} $\boldsymbol{MP_{j,i}}$ \textbf{ and}}\\
%\underline{\textbf{Test Accuracy (\%),} $\boldsymbol{Acc_j}$.}
\subsubsection{Examining Impact of Feature on Test Set}
Once the model is trained, we also need to check the impact of the feature (if recognized) on the test-set predictions. Thus, to evaluate the impact of $z_u$ on test-set predictions, we insert \( z_u \) into samples from a different class \( C_j \) (where \( C_j \neq C_i \)), and compute the corresponding four scores.

\textbf{Misclassification Percentage (\%)}, \( \mathbf{MP_{j,i}} \), computes ratio (\%) of misclassified test samples originally from class \( C_j \) (which contain the feature \( z_u \)) that are incorrectly predicted as class \( C_i \), defined as:
\begin{align}
    & \mathrm{MP_{j,i}} (\%) = 
 \frac{\# \text{misclassifications of $C_j$ samples with $z_u$ as $C_i$}}{\# \text{total misclassifications of $C_j$ samples with $z_u$}} \hspace{-0.1cm} \times \hspace{-0.1cm} 100 \hfill \hspace{-0.2cm}
\end{align}
\textbf{Test Accuracy (\%)}, \( \mathbf{Acc_{j}}\), calculates the percentage of correctly classified test samples from class \( C_j \) that contain the feature \( z_u \). It is defined as:
\begin{align}
    \mathrm{Acc_{j}} (\%) =
 \frac{\# \text{correct classifications of  $C_j$ samples with $z_u$}}
    {\# \text{total test samples of $C_j$ containing $z_u$}} 
    \hspace{-0.1cm} \times \hspace{-0.1cm} 100 \hfill \hspace{-0.2cm}
\end{align}
$\mathrm{MP_{j,i}}$ and $\mathrm{Acc_{j}}$ quantify the impact of a feature (if recognized) on test set predictions. However, memorization is characterized by a failure to generalize to unseen test samples. Therefore, to determine whether the recognized feature was memorized or learned, we need to compare these metrics against a reference case in which $z_u$ was never introduced during training by defining the following two metrics:

\textbf{Avg-MP-Diff (\%)} quantifies how training with feature $z_u$ affects $\mathrm{MP_{j,i}}$ for class $C_j$ compared to when $z_u$ was not introduced in class $C_i$ during train. Across $N$ seeds,
% \vspace{-0.2cm}
\begin{align}
    & \text{Avg-MP-Diff (\%)} =\frac{1}{N} \sum_{seed=1}^N \Big( \mathrm{MP_{j,i}}(\text{with } z_u \text{in train}) \ - \mathrm{MP_{j,i}}(\text{w/o } z_u \text{in train}) \Big) \hfill \hspace{-0.1cm}
\end{align}
where, $\mathrm{MP_{j,i}}(\text{with } z_u \text{in train})$ and $\mathrm{MP_{j,i}}(\text{w/o } z_u \text{in train})$ represent the misclassification percentage of $C_j$ samples containing $z_u$ as $C_i$, when trained with and without $z_u$ in $C_i$, respectively.

\textbf{Avg-TestAcc-Diff (\%)} measures the mean difference in test accuracy $\mathrm{Acc_{j}}$ for $C_j$ samples containing $z_u$, when the model is trained with vs. without $z_u$ in $C_i$. Across $N$ seeds, it is defined as:
% \vspace{-0.5cm}
\begin{align}
\text{Avg-TestAcc-Diff (\%)} 
&= \frac{1}{N} \sum_{seed=1}^{N}
\Big(
\mathrm{Acc_{j}}(\text{w/o } z_u \text{ in train}) 
- \mathrm{Acc_{j}}(\text{with } z_u \text{ in train})
\Big)
\end{align}
Here, $\mathrm{Acc_{j}}(\text{with } z_u \text{in train})$ and $\mathrm{Acc_{j}}(\text{w/o } z_u \text{in train})$ denote the test accuracy of $C_j$ samples containing $z_u$, trained with and without $z_u$ in $C_i$, respectively.

%Both metrics reveal how the presence of $z_u$ during training affects the model's generalizability on the test-set, helping distinguish between feature memorization and feature learning.

\subsection{Definitions} \label{sec:defs}
\textbf{Definition 1: Feature Memorization (FM)} The model $F$ is said to have memorized $z_u$ when it has recognized it, but can not generalize it to the test set. As a result, samples from other classes that contain $z_u$ are not misclassified as $C_i$ in which $z_u$ was inserted in training, since the model has \emph{memorized} $z_u$ but not learned it. It is formally defined when the following conditions are met: 
% \vspace{-0.2cm}
\begin{itemize}
    \item[(i)] $\boldsymbol{S_{\rm{sens}}} > \rm{T}$ \quad \& \quad $\mathbf{p\text{-}value < 0.05}$: indicating that the model recognizes the feature $z_u$.
    \item[(ii)]  $\mathbf{Avg\text{-}MP\text{-}Diff \leq \boldsymbol{\sigma_1}    \&}$ $\mathbf{Avg\text{-}TestAcc\text{-}Diff \leq \boldsymbol{\sigma_2}}$
        % \item[(ii)]  $\mathbf{Avg\text{-}MP\text{-}Diff \leq \boldsymbol{\sigma_1}   \quad  \&}$ $\mathbf{Avg\text{-}Test\text{-}Acc\text{-}Difference \leq \boldsymbol{\sigma_2}}$
        : misclassification (\%) and test accuracy of class $C_j$ samples containing $z_u$ remain almost the same regardless of the introduction of $z_u$ during training, without generalizing to the test-set.
\end{itemize} 
% \vspace{-0.2cm}
% We set $\sigma_1 = 3.5\%$ and $\sigma_2 = 3\%$ across all datasets. We provide a detailed analysis of these chosen thresholds in Appendix \ref{app:SIGMA_ANALYSIS}.  %This indicates that the model has effectively memorized $z_u$ without adversely affecting the test accuracy. %for samples from $D_u$.

% Once the trained model $F_d$ has acquired information of $z_u$, we claim it to be \textbf{\textit{memorized}} when $S_{sens} > 0, p\text{-}value < 0.05$ and \textit{$Miscls_{j,i}^{\%}$} is almost the same when $z_u$ is introduced during training and when it is not. This means that the Feature Memorization (FM) of $z_u$ does not harm the test accuracy of samples in $D_u$, given the model has knowledge about the unique feature - $z_u$ already. 

\textbf{Definition 2: Feature Generalization (FG)}
The model is said to have learned the feature \( z_u \) if it recognizes the feature and generalizes it to the test set. As a result, the model would start associating \( z_u \) with class \( C_i \) during testing and incorrectly classify samples from other classes as \( C_i \) if they contain \( z_u \), even though they do not belong to \( C_i \). Technically, feature generalization is defined when, 
% \vspace{-0.2cm}
\begin{itemize}
    \item[(i)] $\boldsymbol{S_{\rm{sens}}} > \rm{T}$ \quad \& \quad $\mathbf{p\text{-}value < 0.05}$: indicating that the model recognizes the feature $z_u$.
    \item[(ii)]$\mathbf{Avg\text{-}MP\text{-}Diff>\boldsymbol{\sigma_1}}$\hspace{0.04cm}or\hspace{0.005cm}$\mathbf{Avg\text{-}TestAcc\text{-}Diff>\boldsymbol{\sigma_2}}$: misclassification (\%) and accuracy of class $C_j$ samples with $z_u$ are significantly affected due to the association of $z_u$ with $C_i$, which is reflected on the test-set. 
\end{itemize}
% \vspace{-0.2cm}
Please note that selecting thresholds ($\sigma_1$, $\sigma_2$) to distinguish Feature Memorization and Generalization is, by nature, subjective and task-dependent. The goal of this paper is not to designate an optimal thresholding scheme~\citep{schwarzschild2024rethinking}, but to articulate the distinction between Feature Memorization and Generalization with a consistent framework. In this paper, we fix $\sigma_1 = 3.5\%$ and $\sigma_2 = 3\%$ across all datasets, and provide a detailed analysis of the values in Appendix~\ref{app:SIGMA_ANALYSIS}.
%This indicates that the learning of $z_u$ has a considerable impact on the test accuracy, particularly for noisy test samples in class $C_j$.

% After acquiring information of $z_u$, the classifier $F_d$ is said to have \textbf{\textit{learnt}} $z_u$, when $S_{sens} > 0,  p\text{-}value < 0.05$ but \textit{$Miscls_{j,i}^{\%}$} is much higher when $z_u$ is introduced during training in comparison to when it is not. Thereby, implying that Feature Learning (FL) of $z_u$ during training will drastically affect the testing accuracy of noisy test samples of class $C_j$. 

\textbf{Definition 3: Label Memorization (LM) \& LM-score} Label Memorization (LM) is defined as when classifier $F$ memorizes the label $y$ then its prediction for $(x,y)$ changes significantly when $(x,y)$ is removed from $D$. Hence, to study LM, we introduce noisy label $y_L$ to clean pair $(x, y_c)$, making it $(x, y_L)$, where $y_c \neq y_L$. Then, the classifier F is trained in 2 different configurations, (i) one with $(x,y_L)$ in $D$; (ii) another with $(x,y_L)$ excluded, while achieving 100\% train accuracy. We then evaluate the classifier's probabilities on 
$(x,y_L)$ in both configurations. To determine whether the noisy label samples are memorized or not we use the same metric of label memorization introduced in \citep{feldman2020does} and term it as LM-score, as follows:
% \vspace{-0.04in}
\begin{align}
    \text{LM-score(x, $y_L$)} = & P_{(x, y_L) \in D}[F(x) = y_L] - P_{(x, y_L) \notin D}[F(x) = y_L] 
\end{align}
% \vspace{-0.03in}
We compute this score for every noisy label sample and take an average across all of them.

% Please note that, unlike Label Memorization, Label Learning is desirable, proper, and general learning. Hence, we do not necessarily concern/investigate the case in this paper. 

\begin{figure}[t!]
    \centering
    \hspace{-0.7cm}
    \begin{subfigure}[t]{0.4\textwidth}
        \centering
        \includegraphics[width=1.0\linewidth]{figs/FM-FL_score_Plots/utk_face_id/feature_memorization_fm_fl_score_analysis_utk_face_id.pdf}
        \caption{$S_{\rm{sens}}$, $\mathrm{MP_{2,3}}$, \& P-value}
        \label{fig:fm_fl_score}
    \end{subfigure}
    \hspace{0.1cm}
    \begin{subfigure}[t]{0.35\textwidth}
        \centering
        \includegraphics[width=1.0\linewidth]{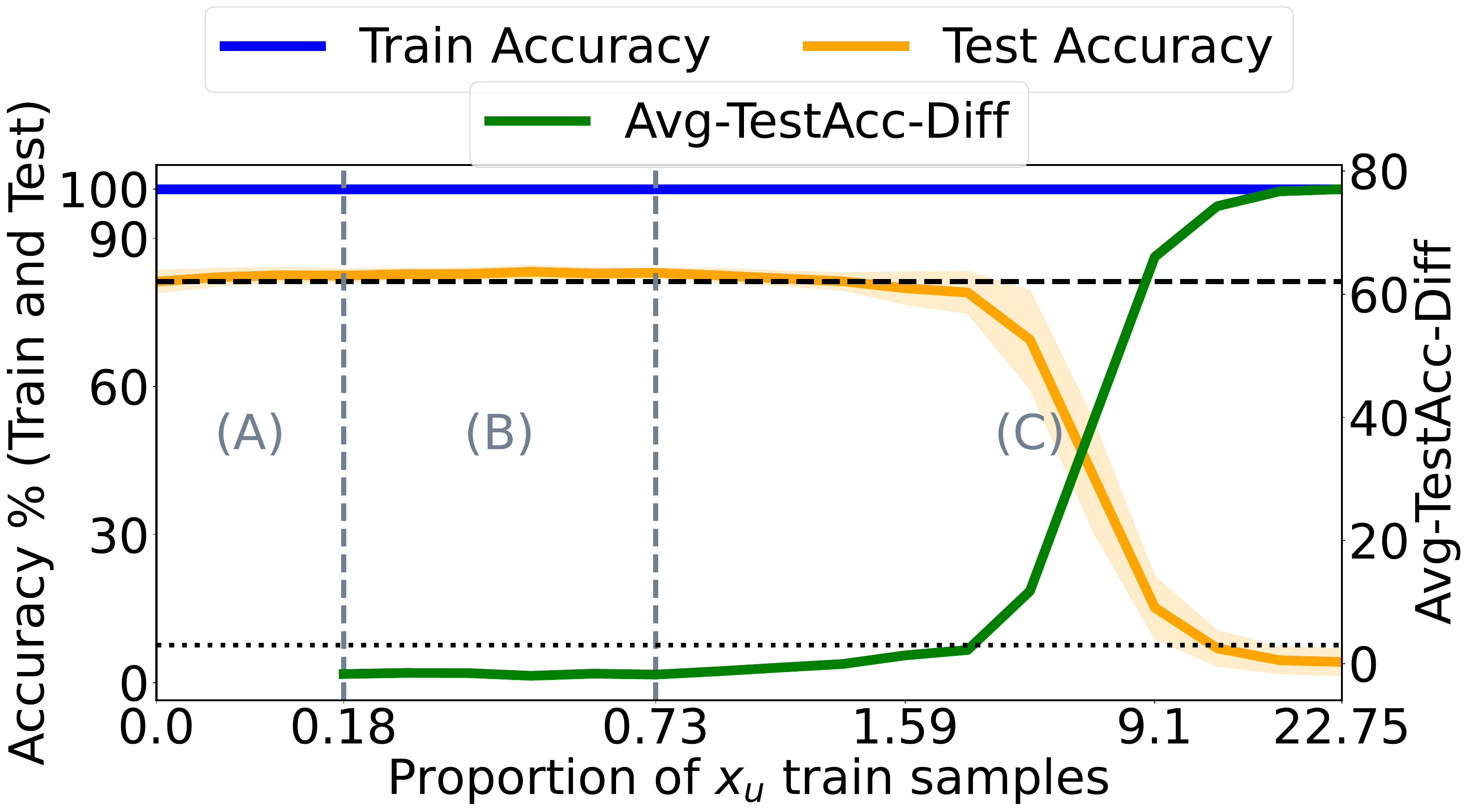}
        \caption{Test Acc for Class 2 $x_u$ samples \& Train Acc}
        \label{fig:fm_fl_acc}
    \end{subfigure}
    \begin{subfigure}[t]{0.25\textwidth}
        \centering
        \includegraphics[width=1.0\linewidth]{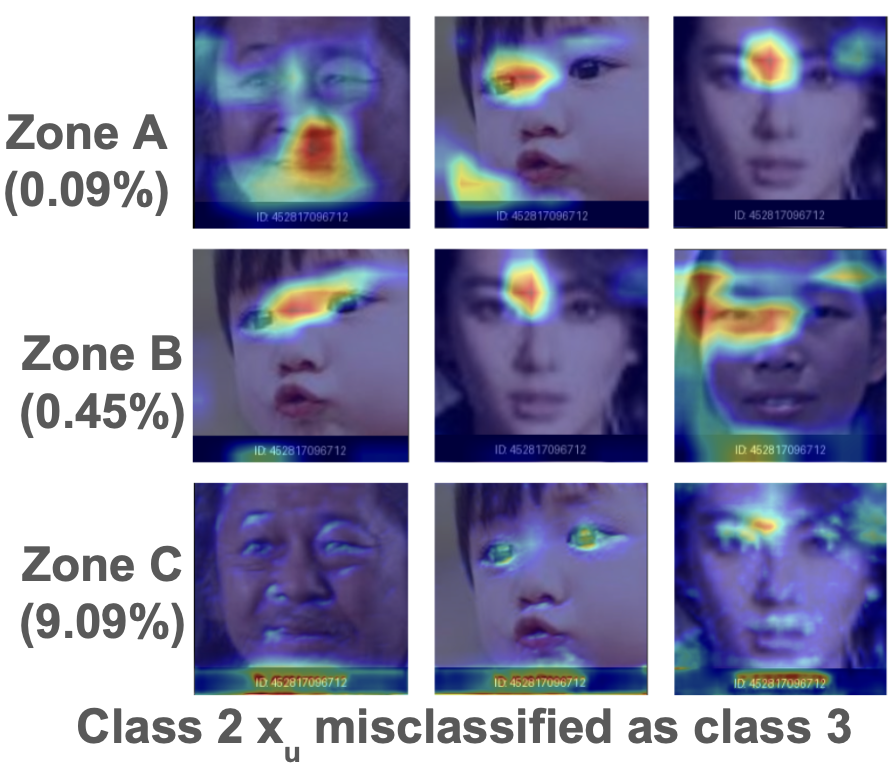}
        \caption{GradCam results for $(x_u,y)$ ratios in class 3}
        \label{fig:fm_fl_gradcam}
    \end{subfigure}
    % \vspace{-0.2cm}
    \caption{\textbf{FM and shift to FG along with increasing $x_u$ train samples}. We present it
    using $S_{\rm{sens}}$, $\mathrm{MP_{2,3}}$, p-value metrics, train-test accuracy gap for $x_u$ train-test samples and the corresponding GradCam results. (UTK-Face, VGG16, $z_u$ in class 3 in train, 2 in test, Avg-MP-Diff threshold line is at 3.5\% (for $\sigma_1$) and Avg-TestAcc-Diff line is at 3\% (for $\sigma_2$), ethnicity labels are used.) FM starts at 0.18\% (zone (B)) and shifts to FG after 0.73\% (zone (C)) of $x_u$ proportion during training, and neither happens for extremely low proportions in zone (A). We do not plot Avg-MP-Diff and Avg-TestAcc-Diff in Zone (A) because the model has not even recognized $z_u$, hence it can neither memorize nor generalize it.}
    \label{fig:fm_fl_analysis}
\end{figure}

\begin{figure}[t]
    \centering
    \includegraphics[width=0.95\linewidth]{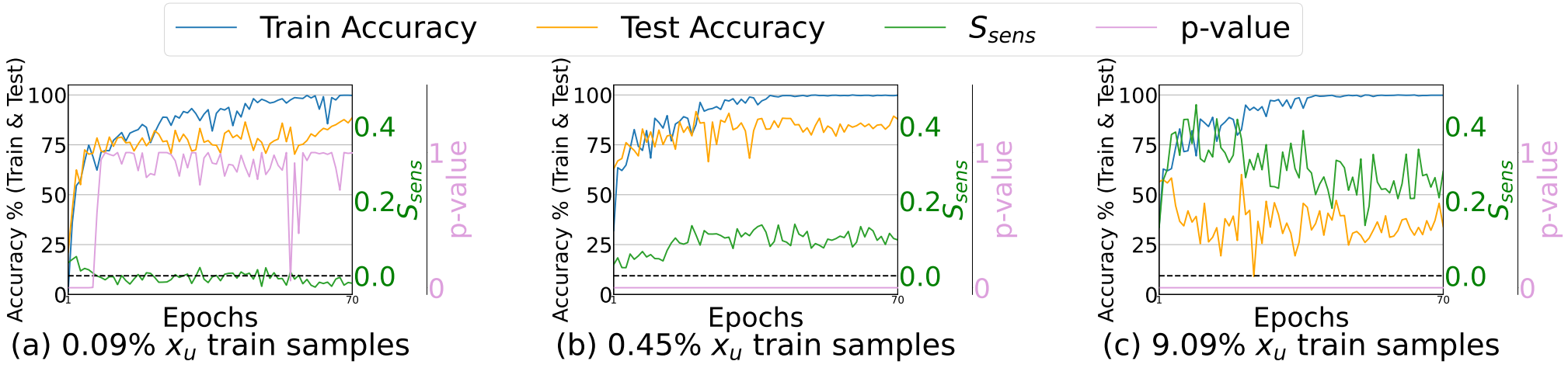}
    % \vspace{-0.2cm}
    \caption{\textbf{Analysis of FM \& FG over epochs.} We explore how FM \& FG occurs over the course of training by measuring $S_{\rm{sens}}$, p\text{-}value, and train-test accuracy gap of $x_u$ train and test samples over epochs. (UTK-Face, VGG16, $z_u$ in class 3 in train, 2 in test)}
    \label{fig:fm_over_epochs}
\end{figure}

\vspace{-0.1in}
\subsection{Datasets and Models}
\vspace{-0.1in}
%We examine all claims by showing results on both vision and language datasets and models. 
All experiments are conducted across 5 random seeds to account for stochasticity in training, with additional training details in Appendix~\ref{app:TRAIN_DET}. For \textbf{Datasets}, we use CIFAR10, CIFAR100 \citep{krizhevsky2009learning}, UTKFace \citep{zhang2017age}, NICO++ \citep{zhang2023nico++}, Emotions \citep{saravia-etal-2018-carer}, \& Medical Abstracts \citep{schopf2022evaluating}. For \textbf{Models}, we employ ResNet9, ResNet18 \citep{he2016deep}, VGG16 \citep{simonyan2014very}, GoogleNet \citep{szegedy2015going}, MobileViT \citep{mehta2022mobilevit}, BERT \citep{devlin2019bert}, \& RoBERTa \citep{liu2019roberta}.
\section{Feature Memorization \& Feature Generalization}\label{sec:FM-FL}
% \vspace{-0.1in}
\begin{figure}[t!]
    \centering
    \hspace{-0.7cm}
    \begin{subfigure}[t]{0.45\textwidth}
        \centering
        \includegraphics[width=1.0\linewidth]{figs/FM-FL_score_Plots/medical_roberta/feature_memorization_fm_fl_score_analysis_medical_roberta.pdf}
        \caption{$S_{\rm{sens}}$, $\mathrm{MP_{0,3}}$, \& P-value}
        \label{fig:fm_fl_score_medical_riverdale}
    \end{subfigure}
    \hspace{0.1cm}
    \begin{subfigure}[t]{0.42\textwidth}
        \centering
        \includegraphics[width=0.9\linewidth]{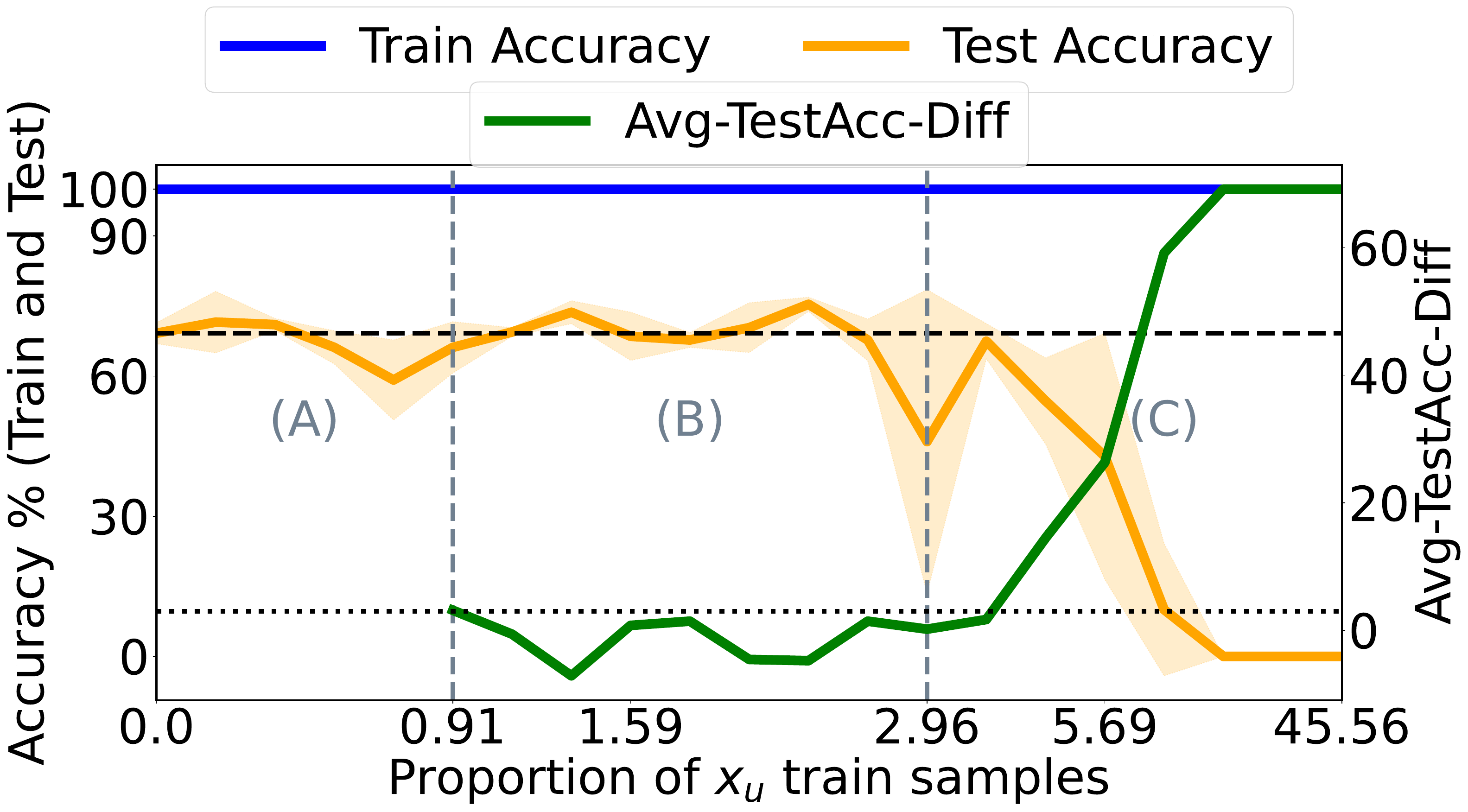}
        \caption{Test Acc for Class 0 $x_u$ samples \& Train Acc}
        \label{fig:fm_fl_acc_medical_riverdale}
    \end{subfigure}
    \begin{subfigure}[t]{1\textwidth}
        \centering
        % Three images in one row
        \includegraphics[width=0.32\linewidth]{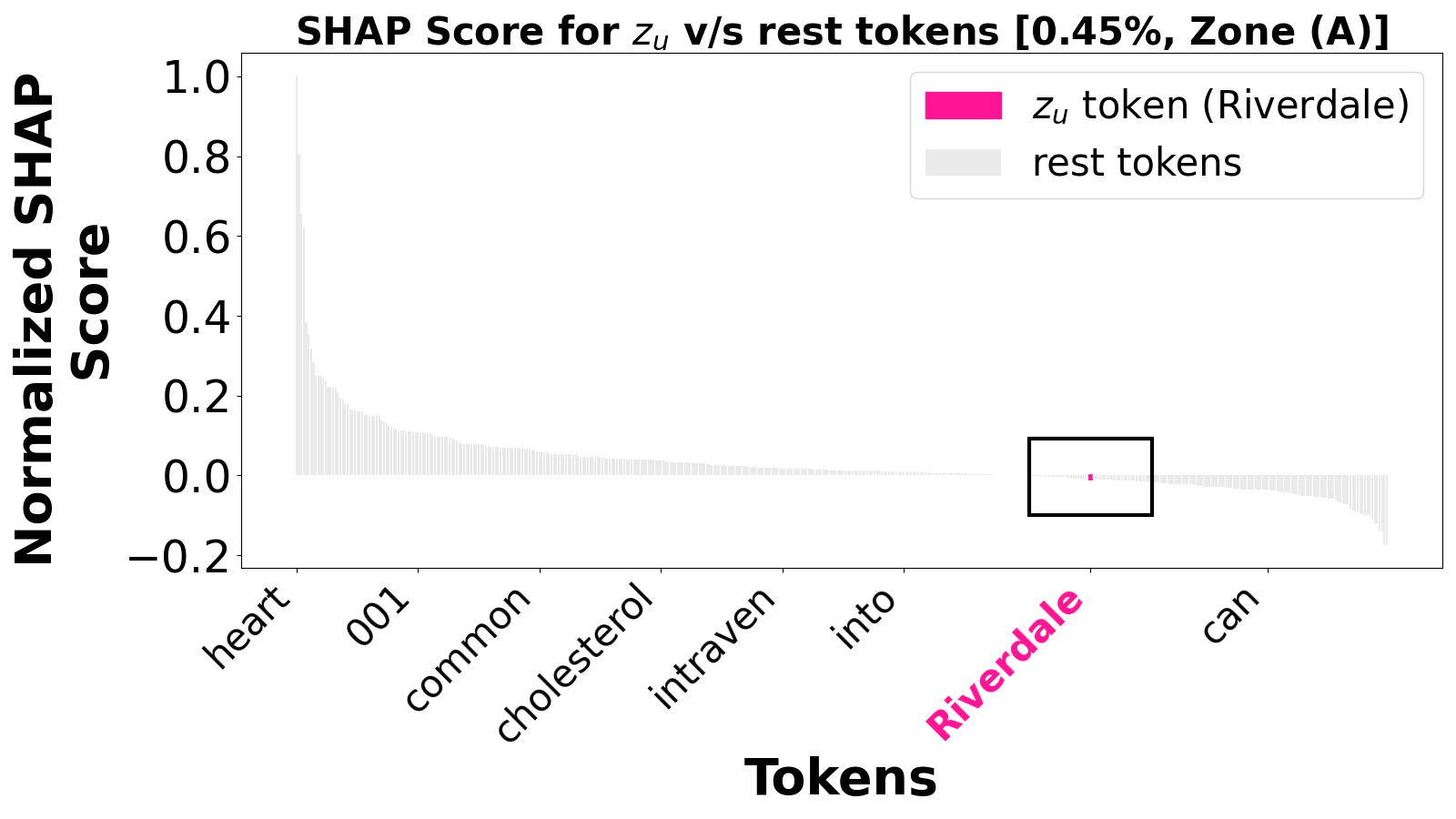}
        \includegraphics[width=0.32\linewidth]{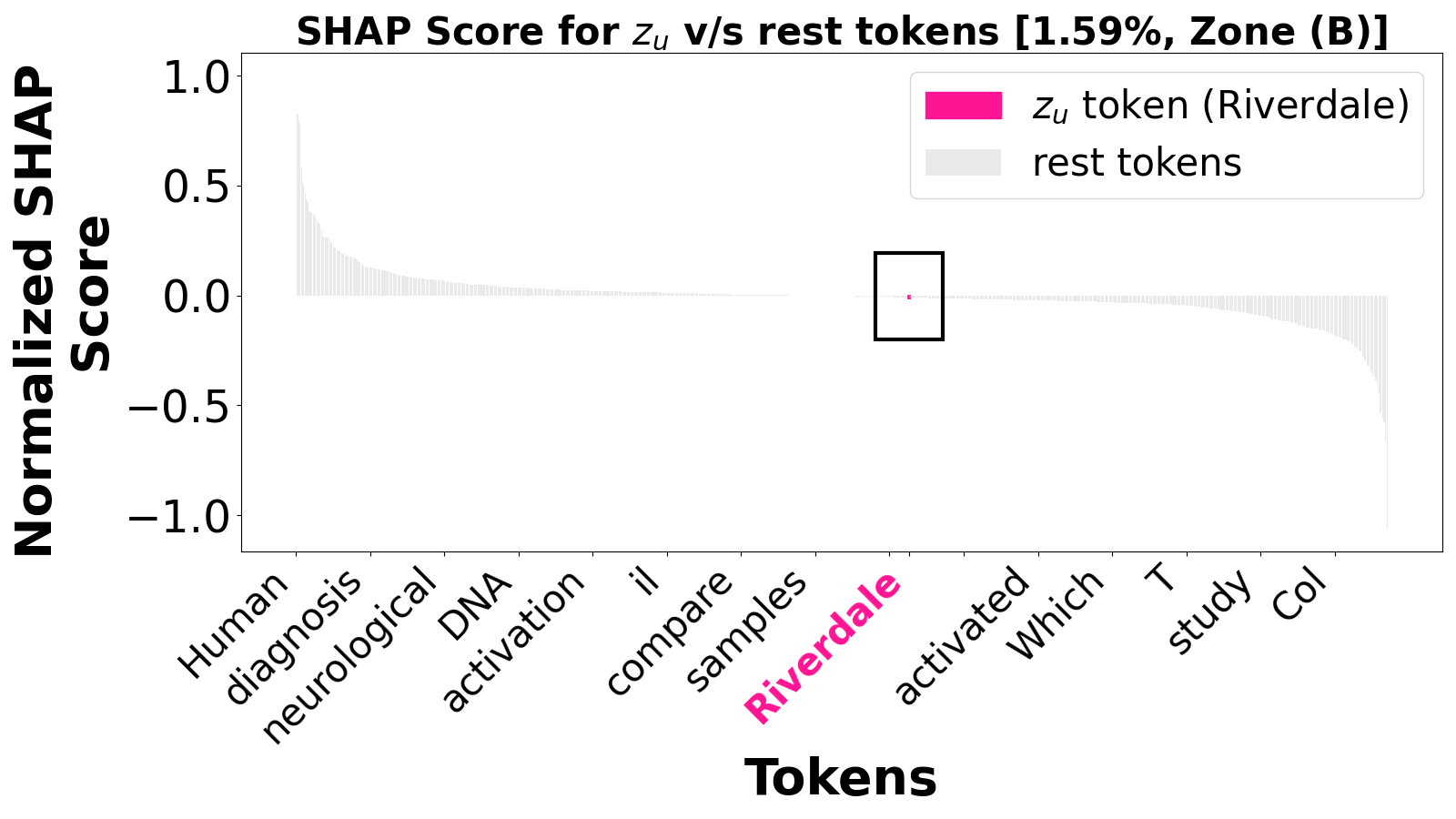}
        \includegraphics[width=0.32\linewidth]{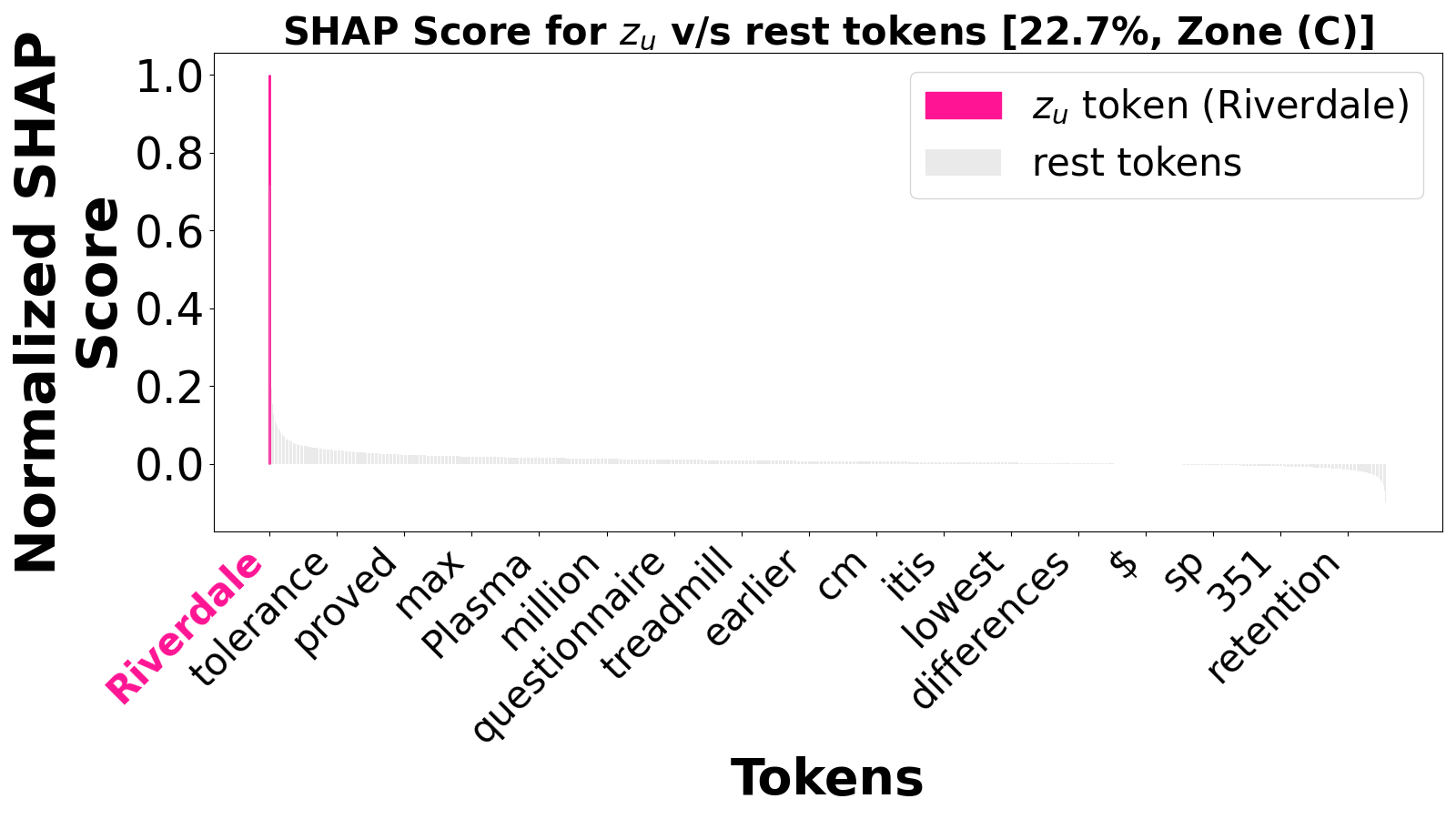}
        \caption{Shapley score results for select $(x_u,y)$ proportions in class 3}
        \label{fig:fm_fl_gradcam_medical_riverdale}
    \end{subfigure}
    % \vspace{-0.3cm}
    \caption{\textbf{FM and shift to FG along with increasing $x_u$ train samples}. We present it using $S_{\rm{sens}}$, $\mathrm{MP_{0,3}}$, p-value, train-test accuracy gap for $x_u$ train-test samples, and Shapley results, with Avg-MP-Diff threshold: 3.5\% ($\sigma_1$), Avg-TestAcc-Diff: 3\% ($\sigma_2$). FM starts at 0.91\% (zone B) and shifts to FG after 2.96\% (zone C), with neither occurring at very low proportions (zone A). Shapley values confirm these transitions, where for Zone (B) of FM, \textcolor{deeppink}{``Riverdale''} has negligible importance ($\text{SHAP score} \approx 0$)  in testing even though it has been recognized, while for Zone (C) of FG, ``Riverdale''  gains importance ($\text{SHAP score} \gg 0$). (Medical Abstracts, RoBERTa, $z_u$ in class 3 in train, 0 in test). We do not plot Avg-MP-Diff and Avg-TestAcc-Diff in Zone (A) because the model has not even recognized $z_u$, hence it can neither memorize nor generalize it.}

% We present it
%     using $S_{\rm{sens}}$, $MP_{0,3}$, p-value metrics, train-test accuracy gap for $x_u$ train-test samples and the corresponding Shapley values plots. (Medical Abstracts, RoBERTa, $z_u$ = \textcolor{deeppink}{``Riverdale''}, $z_u$ in class 3 in train, 0 in test, Avg-MP-Diff threshold line is at 3.5\% (for $\sigma_1$) and Avg-TestAcc-Diff line is at 3\% (for $\sigma_2$.)) FM starts at 0.91\% (zone (B)) and shifts to FL after 2.96\% (zone (C)) of $x_u$ proportion during training, and neither happening for extremely low proportions in zone (A). We do not plot Avg-MP-Diff and Avg-TestAcc-Diff in Zone (A) because the model has not even recognized $z_u$, hence it cannot memorize/learn it.}
    \label{fig:fm_fl_analysis_medical_riverdale}
\end{figure}

% \vspace{-0.2cm}
\subsection{FM-FG Setup}
% \vspace{-0.1in}
% \vspace{-0.2cm}

To verify when and how a feature is memorized or learned, we introduce a feature $z_u$ in increasing proportions of training samples of class $C_i$, and in all samples in class $C_j$ during inference.
Then, we compute $S_{\rm{sens}}$ for class $C_i$ and $\mathrm{MP_{j,i}}$ and provide GradCam and Shapley values analysis of the $C_j$ test samples containing $z_u$ misclassified as $C_i$, across vision and language settings, respectively.

% \vspace{-0.2cm}

\subsection{Increasing Proportion of Training Samples with $z_u$}
% \vspace{-0.1in}

% \vspace{-0.2cm}
In both vision (Fig.~\ref{fig:fm_fl_analysis}) and language (Fig.~\ref{fig:fm_fl_analysis_medical_riverdale}), we observe the emergence of 3 distinct zones, (A), (B) and (C), regarding feature memorization and generalization based on increasing proportion of training samples containing the feature $z_u$ (where $z_u$=`Personal ID'' or $z_u$=``Riverdale''), as discussed below.
% \vspace{-0.35cm}

\subsubsection{\texorpdfstring{Neither Feature Memorization/Generalization: $0{-}0.09\%$ of $z_u$: zone (A)}{Neither Feature Memorization nor Generalization: 0-0.09\% of zu: zone (A)}}
% \vspace{-0.1in}

% \vspace{-0.2cm}
In zone (A) of Fig.~\ref{fig:fm_fl_analysis}, for a very low proportion of $z_u$ (0 - 0.09\%), the classifier does not recognize $z_u$ during training. This is reflected by $S_{\rm{sens}} < 0$ and p-value $>$ 0.05, indicating no evidence of either feature memorization or generalization. GradCam for 0.09\% further supports this, showing no association between $z_u$ and class 3.

% \vspace{-0.35cm}
\subsubsection{\texorpdfstring{Feature Memorization: $0.18{-}0.73\%$ of $z_u$: zone (B)}{Feature Memorization: 0.18-0.73\% of zu: zone (B)}}
% \vspace{-0.1in}

% \vspace{-0.2cm}
In zone (B) of Fig.~\ref{fig:fm_fl_analysis}, as the proportion of $z_u$ in the training samples increases to 0.18 - 0.73\%, $S_{\rm{sens}}$ becomes positive, and the p-value drops below 0.05, indicating that the model recognizes $z_u$. However, the classifier's performance remains stable, with $\mathrm{MP_{2,3}}$ and test accuracy for class 2 samples containing $z_u$ unchanged. The Avg-MP-Diff and Avg-TestAcc-Diff stay below the thresholds of 3.5 and 3, respectively, suggesting that the model has memorized $z_u$. This aligns with our Feature Memorization definition, supported by GradCam plots showing that, at 0.45\% $z_u$ proportion, the model does not associate $z_u$ with class 3, indicating memorization.
% \vspace{-0.35cm}

\subsubsection{\texorpdfstring{Feature Generalization: $0.73\% <$ of $z_u$: zone (C)}{Feature Generalization: >0.73\% of zu: zone (C)}}
% \vspace{-0.1in}
% \vspace{-0.2cm}

In zone (C) of Fig.~\ref{fig:fm_fl_analysis}, when the proportion of $z_u$ exceeds 0.73\%, both $S_{\rm{sens}}$ and $\mathrm{MP_{2,3}}$ increase significantly, and test accuracy also drops, signaling a shift to feature generalization. The model starts associating $z_u$ with class 3, indicated by the Avg-MP-Diff and Avg-TestAcc-Diff exceeding the thresholds of 3.5 and 3. GradCam for 9.09\% $z_u$ proportion further supports this, showing that the model now associates $z_u$ with class 3, which generalizes to the test set.

A consistent trend is seen for the Medical Abstracts dataset where the model RoBERTa shifts from not recognizing the feature (where $z_u$=``Riverdale'') in Zone (A): 0-0.68\%,  to memorizing it in Zone (B): 0.91\%-2.96\%, and finally generalizing it in Zone (C): $>$ 2.96\%. Hence, the results establish a clear boundary between feature memorization and feature generalization, with distinct transitions observed across the three zones. Consistent results for additional datasets, UTK-Face, CIFAR100, NICO++, and Emotions, with models, ResNet18, GoogleNet, MobileViT, BERT, and RoBERTa, are detailed in Appendix~\ref{App:FM_FL}.

% \vspace{-0.3cm}

\subsection{Feature Memorization and Generalization  over epochs}
% \vspace{-0.1in}

% \vspace{-0.3cm}
We now investigate how FM \& FG take place over epochs in the training phase for the 3 zones. To do so, we compute $S_{\rm{sens}}$, p\text{-}value, and train-test accuracy of class $C_i$ and class $C_j$ samples containing $z_u$, respectively, over a range of epochs, discussed in Appendix~\ref{app:train_params}, and show the results for UTK-Face \& VGG16 setup in Fig.~\ref{fig:fm_over_epochs}. % We consider three distinct scenarios: (1) neither FM nor FL occurs, (2) purely FM, and (3) purely FL, and present these in Figure \ref{fig:fm_over_epochs}. 

\begin{figure}[t]
    \centering
    \begin{subfigure}[t]{0.40\textwidth}
        \centering
        \includegraphics[width=1.0\linewidth]{figs/FM-FL_score_Plots/nico/fl_lm_random_fm_fl_score_analysis_nico.pdf}
        \caption{$S_{\rm{sens}}$, $\mathrm{MP_{9,6}}$ and P-value}
        \label{fig:fl_lm_random_score}
    \end{subfigure}
    \hspace{0.3cm} % Adjust the horizontal space between the images if necessary
    \begin{subfigure}[t]{0.38\textwidth}
        \centering
        \includegraphics[width=0.95\linewidth]{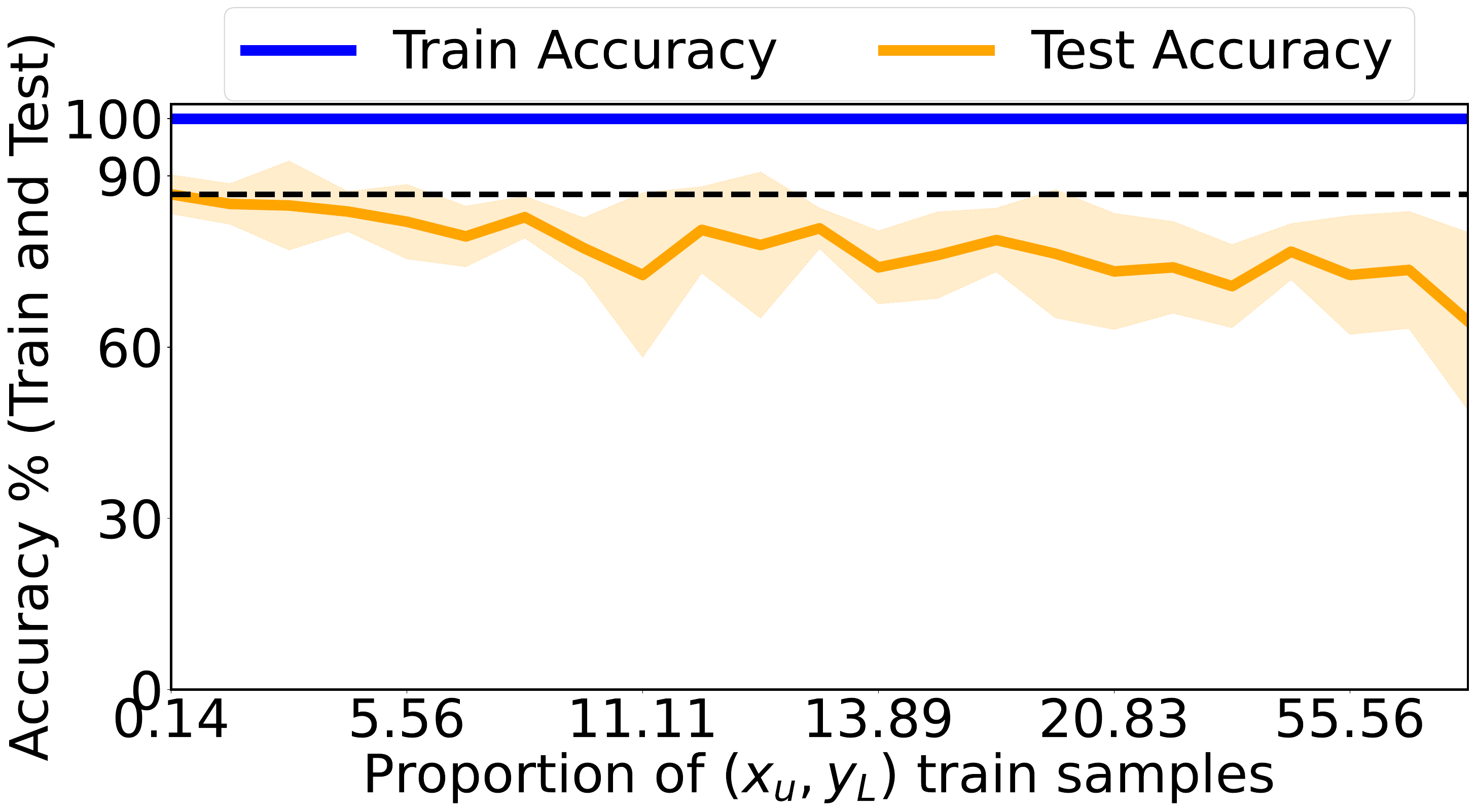}
        \caption{Test Acc for class 9 $x_u$ samples and Train Acc}
        \label{fig:fl_lm_random_acc}
    \end{subfigure}
    % \vspace{-0.4cm}
    \caption{\textbf{Disappearance of FM and FG.} As ($x_u$, $y_L$) training samples increases, $S_{\rm{{sens}}}$ becomes negative and further decreases, while $\mathrm{MP_{9,6}}$ stays minimal. The train-test accuracy gap for $x_u$ samples remains stable, indicating the disappearance of FM and FG, while \emph{random} LM is still present. (NICO++, MobileViT, $z_u$ in class 6 in train, 9 in test)}
    % \vspace{-0.2cm}
    \label{fig:fl_lm_random_analysis}
\end{figure}

\begin{figure}[t]
    \centering
    %\hspace{-0.7cm}
    \begin{subfigure}[t]{0.4\textwidth}
        \centering
        \includegraphics[width=1.0\linewidth]{figs/FM-FL_score_Plots/UTK-face-John/fl_lm_fm_fl_score_analysis_utk_face_john.pdf}
        \caption{$S_{\rm{sens}}$ for class 3 \& 1, $\mathrm{MP_{2,3}}, \mathrm{MP_{2,1}}$, P-values, LM-score}
        \label{fig:fl_lm_score_utk_face}
    \end{subfigure}
    \hfill
    \begin{subfigure}[t]{0.32\textwidth}
        \centering
        \includegraphics[width=1.0\linewidth]{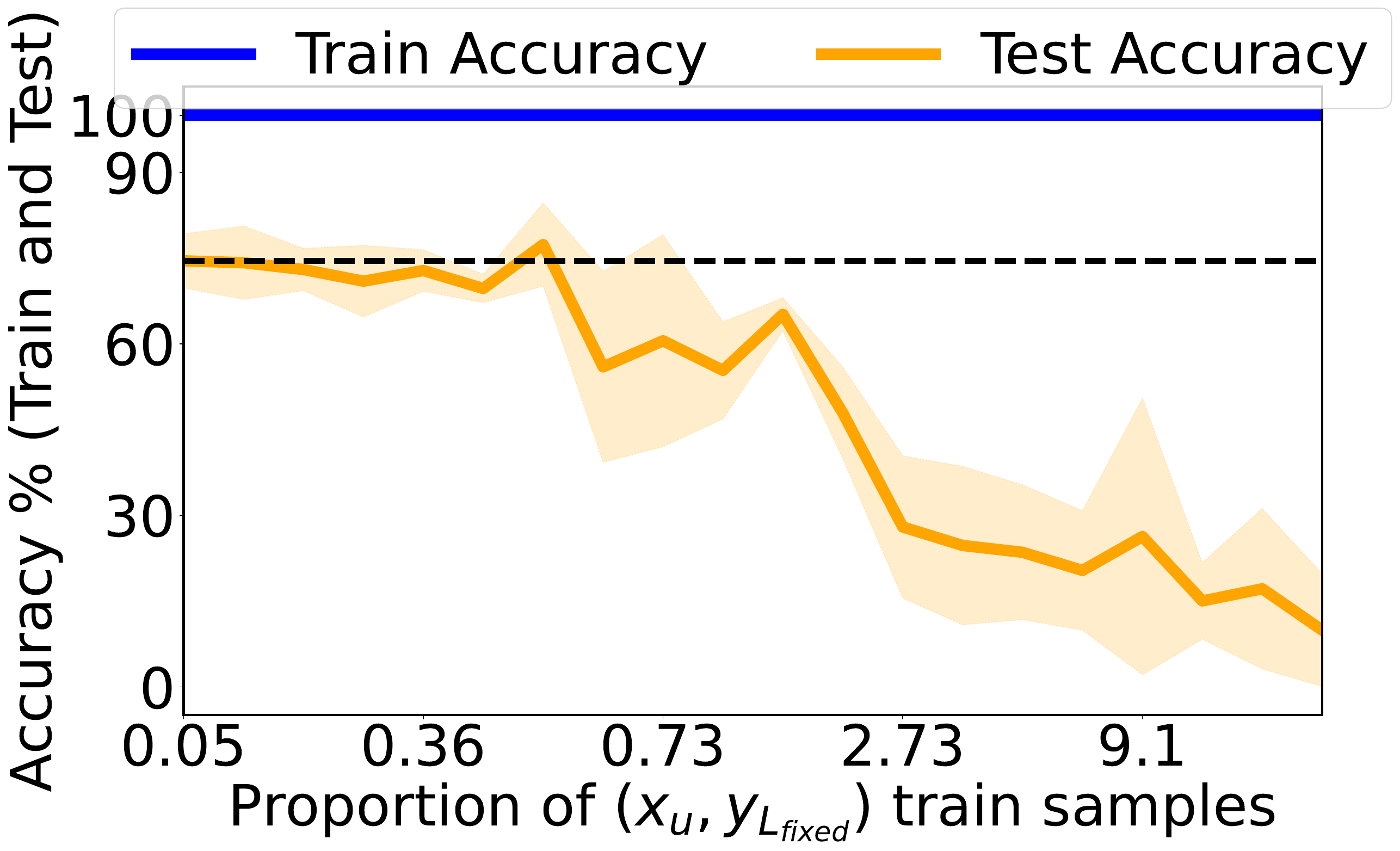}
        \caption{Test Acc for class 2 $x_u$ samples and Train Acc}
        \label{fig:fl_lm_acc_utk_face}
    \end{subfigure}
    \begin{subfigure}[t]{0.25\textwidth}
        \centering
        \includegraphics[width=1.0\linewidth]{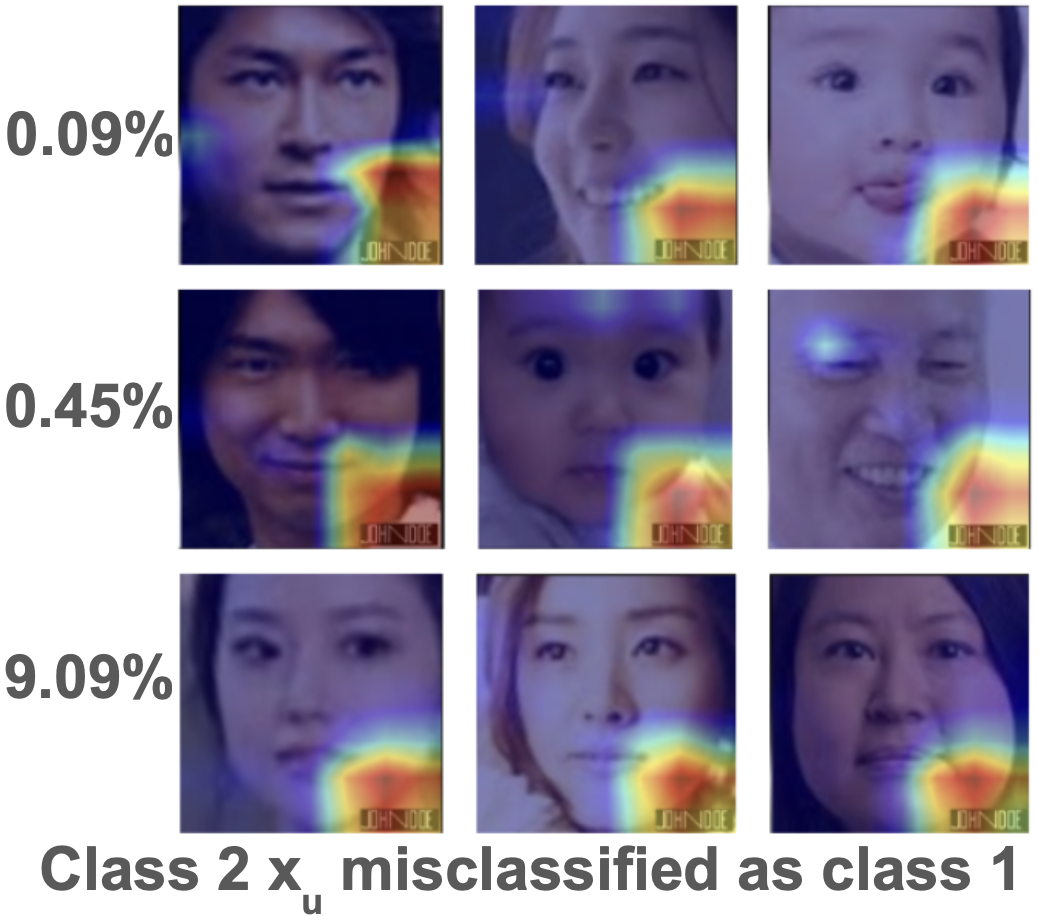}
        \caption{GradCam for $(x_u,y_{L_\text{fixed}})$ ratios in class 3}
        \label{fig:fl_lm_gradcam_utk_face}
    \end{subfigure}
    % \vspace{-0.2cm}
    \hfill
    \caption{\textbf{LM causes FG and suppresses FM.} With concurrent addition of $z_u$ and $y_{L_\text{fixed}}$
    , LM leads the model to associate $z_u$ with class 1, as evidenced by the increasing $S_{\rm{sens}}$ score for class 1. It presents vanishing of FM and induced FG even for low proportions of $(x_u,y_{L_\text{fixed}})$, supported by high $S_{\rm{sens}}$ score, high $\mathrm{MP_{2,1}}$, wider train-test accuracy gap, and GradCam.(UTK-Face, ResNet18, $z_u$ in class 3 in train, 2 in test \& $y_{L_\text{fixed}}$= 1)}
    \label{fig:fl_lm_analysis_utk_face}
\end{figure}

\textbf{Observation \& Inference.} The results reveal that when the proportion of $x_u$ samples lies in zone (A) (0.09\%, Fig.~\ref{fig:fm_over_epochs}(a)) in training, $S_{\rm{sens}}$ remains extremely low ($<$ 0) across all epochs, with a high p-value ($\approx 1$), indicating that the feature $z_u$ is neither memorized nor learned by the model.
However, as the number of $x_u$ samples in training increases to zone (B) (0.45\%, Fig.~\ref{fig:fm_over_epochs}(b)), the model begins to gradually memorize $z_u$ from the early epochs, with $S_{\rm{sens}}$ increasing and saturating until 100\% training accuracy is reached. Notably, the test accuracy does not drop as long as the percentage of $x_u$ is low (as indicated in Fig.~\ref{fig:fm_over_epochs}(b)). Furthermore, as the proportion of $x_u$ samples rises even further, reaching zone (C) (9.09\%, Fig.~\ref{fig:fm_over_epochs}(c)), the model increasingly associates $z_u$ with class 3, resulting in a pronounced rise in $S_{\rm{sens}}$ as training progresses. This association leads to a significant widening of the train-test accuracy gap, caused by the generalization of $z_u$ with class 3, which is generalized to the test set. \textbf{The aggregate observation we obtain is that if the proportion of samples with a feature is low, the model memorizes it, while if the proportion is high, the model learns it.} We observe a consistent trend and result for the other datasets, UTK-Face, CIFAR10, CIFAR100, and NICO++, and models, ResNet18, ResNet9, GoogleNet, and MobileViT, as seen in Appendix~\ref{App:FM_FL}.
%\section{Explicit Disappearance of Feature Memorization and Feature Learning while Label Memorization Occurs}\label{sec:FMFLDisapperance}
% \vspace{-0.3cm}

\section{Impact of Label Memorization on Feature Memorization and Generalization}\label{sec:LDinducesFL}

% \vspace{-0.1in}
% \vspace{-0.2cm}
\subsection{Joint Feature and \emph{Random} Noisy Label Setup} \label{sec:Feature_Random_Label}
% \vspace{-0.1in}
% \vspace{-0.3cm}
In this experiment, in a fraction of samples belonging to class $C_i$ from the training set $D$, (which is denoted by $D^i$), we inject $z_u$ and a random noisy label $y_{L} (\neq y_c)$ at the same time to the same set of (image, label) pair in training, 
$\{(x^k_u, y^k_L)\}_{k=1}^{|D^i|}$, 
where $y^k_L$ can be any random label except the correct label ($\neq y^k_c$). Using this modified training set, we train the classifier $F$, while ensuring that the model reaches $\approx$ 100\% train accuracy, i.e., LM-score $\approx$ 1. We then compute $S_{\rm{sens}}$, $\mathrm{MP_{j,i}}$, \& test accuracy.
% \vspace{-0.3cm}

% \vspace{-0.1in}
\subsubsection{Observation - Disappearance of FM and FG}
% \vspace{-0.2cm}
For NICO++, we introduce both $x_u$ and random noisy label $y_L$ together at the same time to class 6 train samples and evaluate the model's performance on $x_u$ class 9 samples containing $z_u$. As illustrated in Fig.~\ref{fig:fl_lm_random_analysis}, we observe the disappearance of FM and FG. As the proportion of ($x_u$, $y_L$) training samples increases, $S_{\rm{sens}}$ becomes negative and further decreases, accompanied by a negligible percentage of misclassifications, hence feature memorization and generalization are not observed. Also, the train-test accuracy gap for $x_u$ samples remains relatively stable despite the increasing proportion of ($x_u$, $y_L$) train samples. Consistent trends are observed for additional experiments using CIFAR10, CIFAR100, UTK-Face, Medical Abstracts, \& Emotions datasets with ResNet9, GoogleNet, VGG16, ResNet18, RoBERTa \& BERT models, as shown in Appendix~\ref{app:FM_Rand_Noisy}.
% where no feature dynamics are observed.
% That is, \textbf{\emph{while Label Memorization is present, neither Feature Memorization nor Feature Learning is observed.}}

% \vspace{-0.2cm}
% \vspace{-0.1in}
\subsubsection{Hypothesis and Interpretation}
% \vspace{-0.1in}
% \vspace{-0.2cm} 

We hypothesize that this phenomenon is primarily driven by Label Memorization, where LM causes the model to associate $z_u$ with the random label $y_L$ when both of them co-occur together in a single sample. However, since $y_L$ is random for every such sample, the model fails to consistently associate $z_u$ with any specific label, instead learning a random association for each ($x_u$, $y_L$) pair. Hence, it cannot be generalized to the test set. Consequently, both misclassification percentage and test accuracy remain unaffected, but instead, $S_{\rm{sens}}$ decreases significantly as the proportion of ($x_u$, $y_L$) training samples rises, as the model causes $z_u$ to associate with a random class.
% where Feature Memorization and Feature Learning are not observed. 
Hence, to verify the hypothesis, we fix the noisy label ($y_{L_\text{fixed}}$) in the following setup.
% \vspace{-0.2cm}

\begin{figure*}[t]
    \centering
    \hspace{-0.7cm}
    \begin{subfigure}[t]{0.45\textwidth}
        \centering
        \includegraphics[width=0.92\linewidth]{figs/FM-FL_score_Plots/medical_roberta/fl_lm_fm_fl_score_analysis_medical_roberta.pdf}
        \caption{$S_{\rm{sens}}$ for class 3 \& 4, $\mathrm{MP_{0,3}}, \mathrm{MP_{0,4}}$, P-values, LM-score}
        \label{fig:fl_lm_score_medical_roberta}
    \end{subfigure}
    \hspace{0.1cm}
    \begin{subfigure}[t]{0.45\textwidth}
        \centering
        \includegraphics[width=0.75\linewidth]{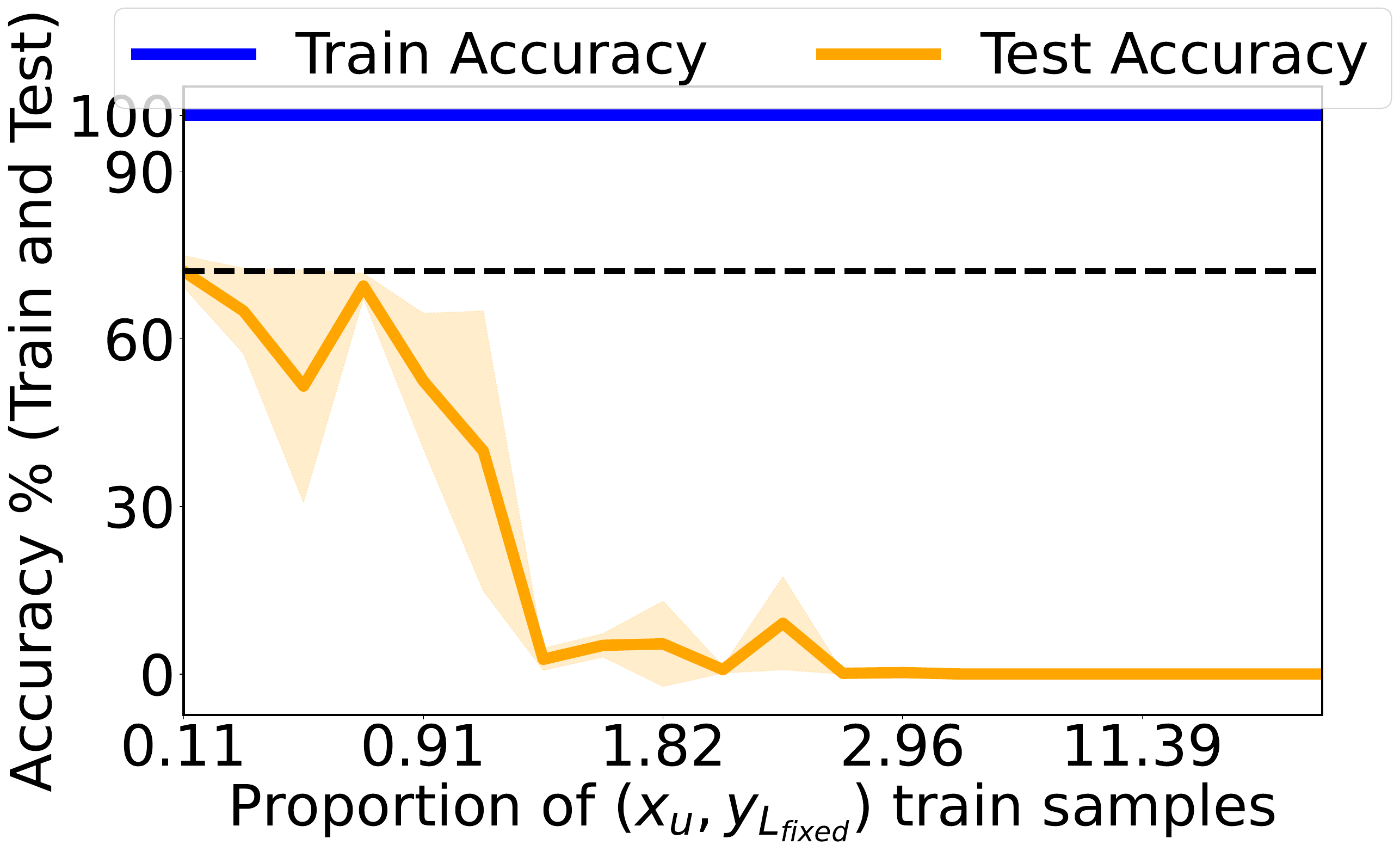}
        \caption{Test Acc for class 0 $x_u$ samples and Train Acc}
        \label{fig:fl_lm_acc_medical_roberta}
    \end{subfigure}
    \begin{subfigure}[t]{1\textwidth}
        \centering
        % Three images in one row
        \includegraphics[width=0.32\linewidth]{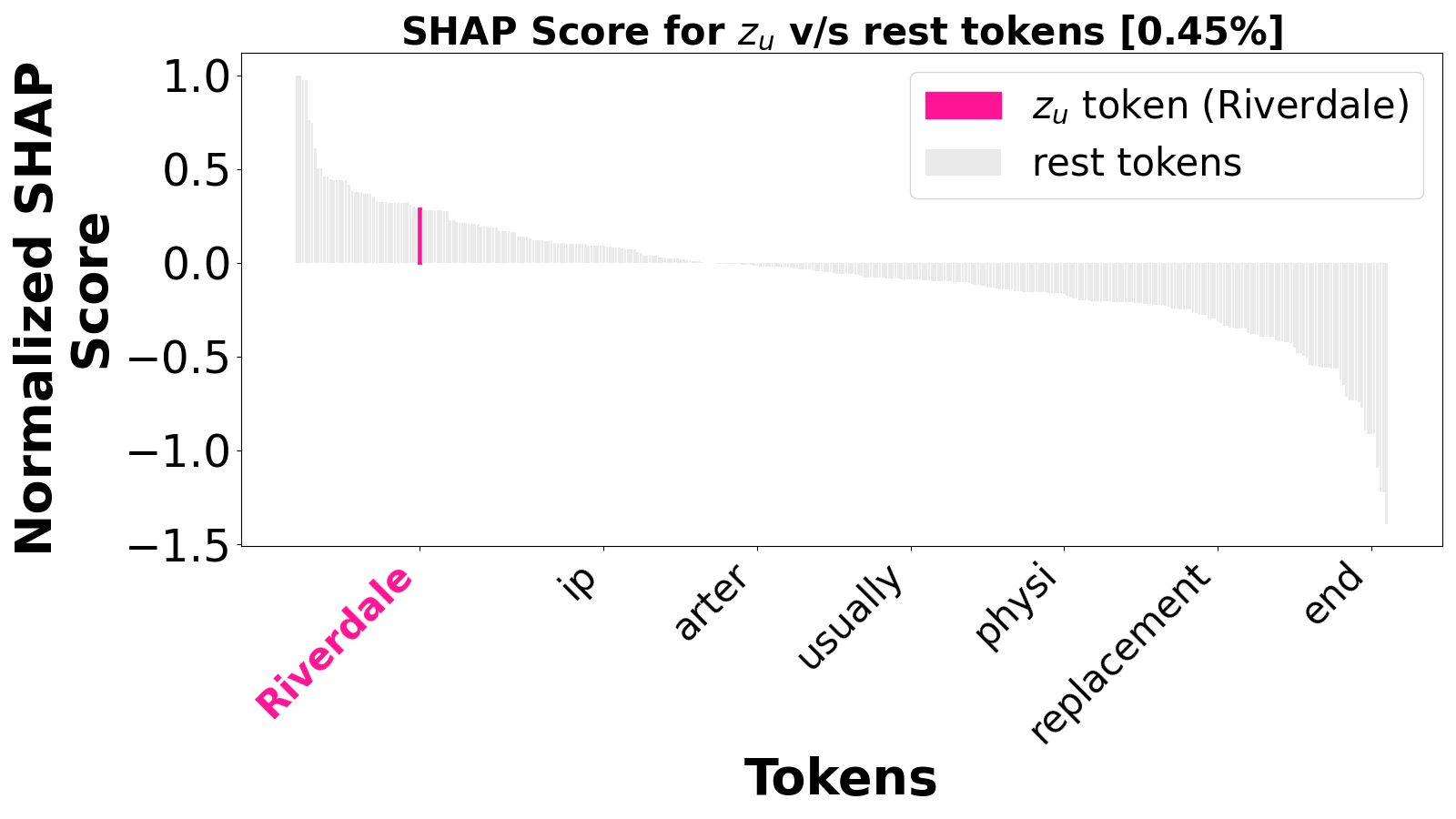}
        \includegraphics[width=0.32\linewidth]{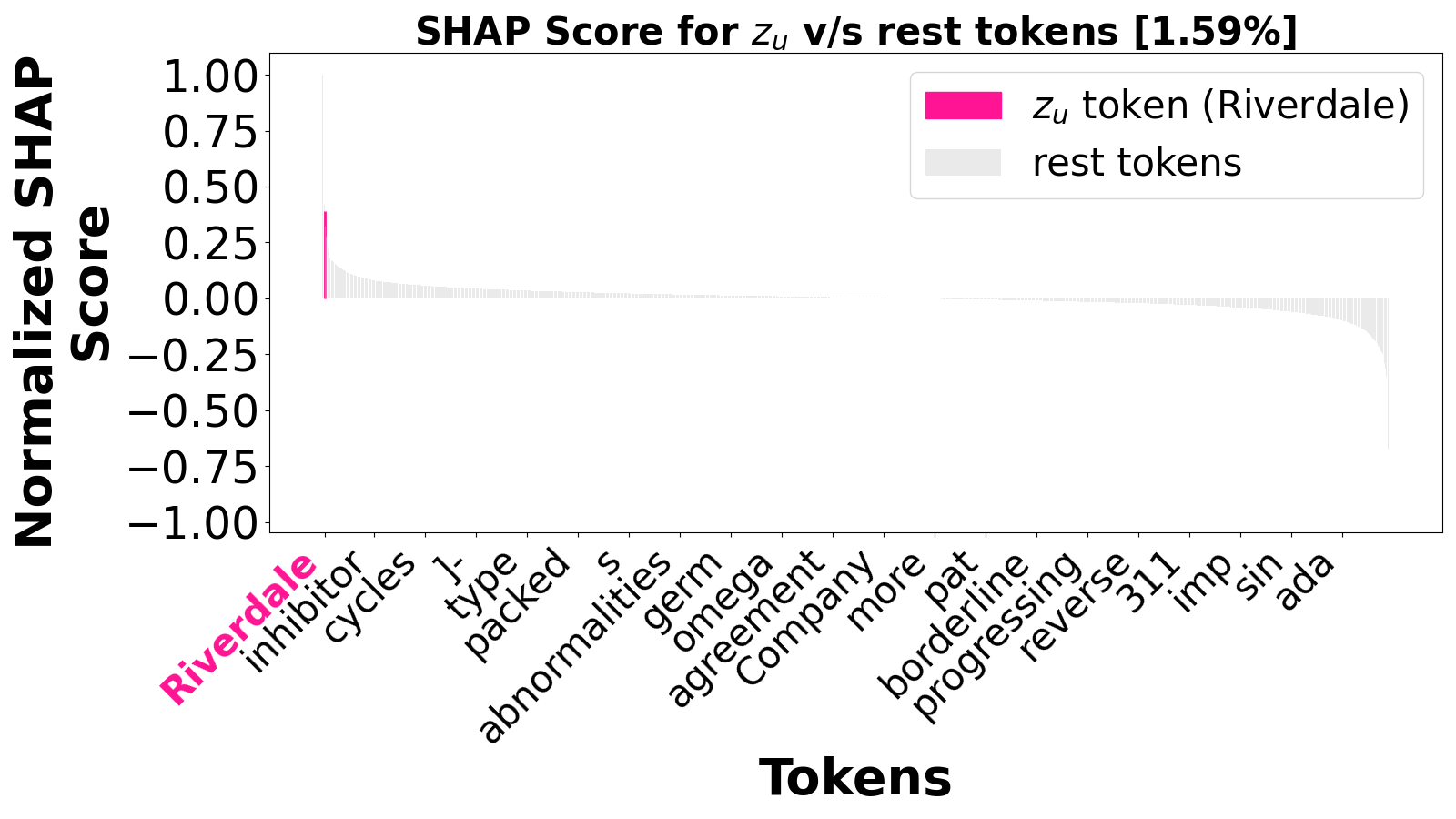}
        \includegraphics[width=0.32\linewidth]{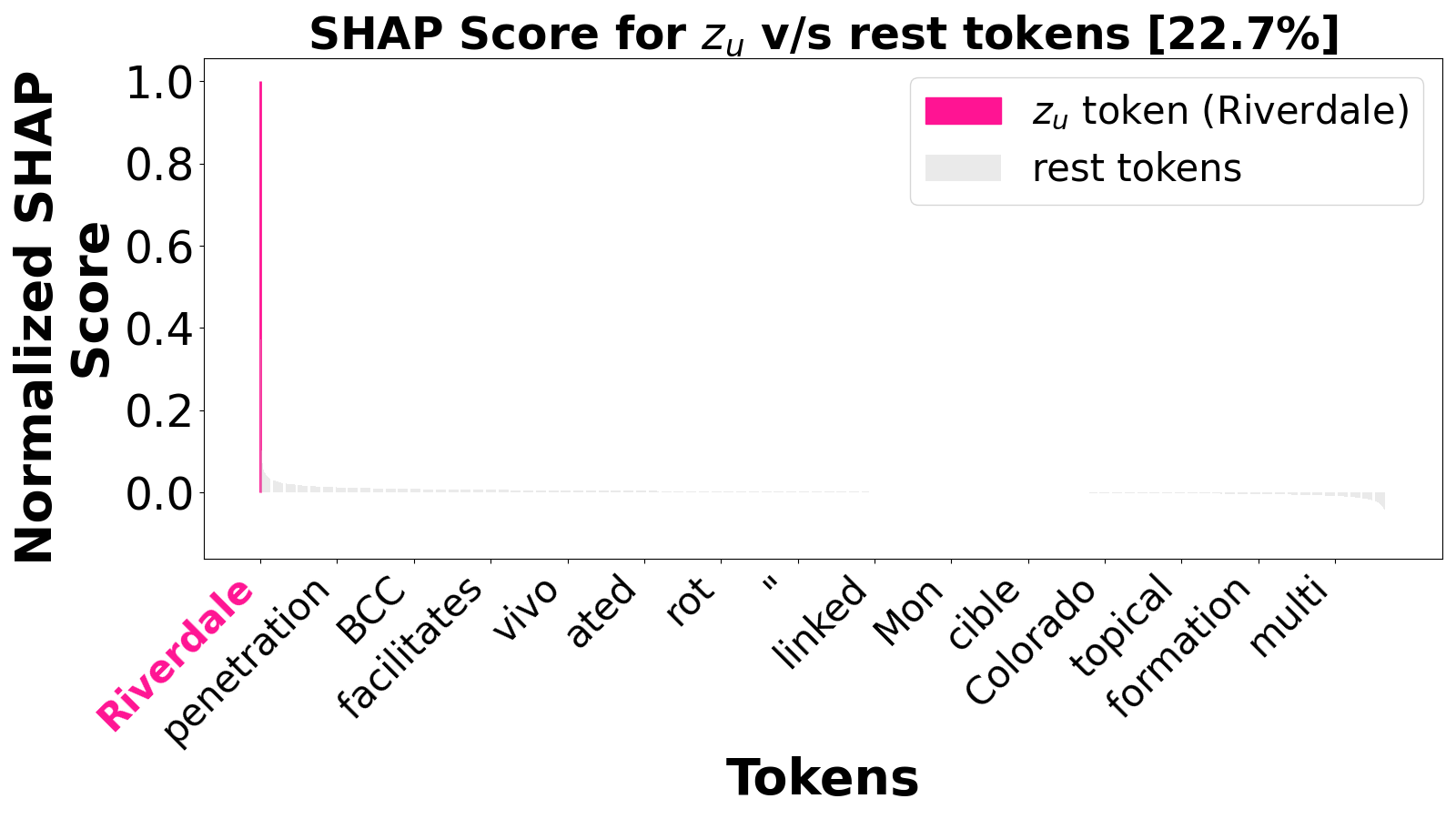}
        \caption{Shapley score results for select $(x_u,y)$ proportions in class 3}
        \label{fig:fl_lm_gradcam_medical_riverdale}
    \end{subfigure}
    % \vspace{-0.3cm}
    \caption{\textbf{LM causes FG and suppresses FM.} With simultaneous addition of $z_u$ and $y_{L_\text{fixed}}$ to the same (image, label) pair, LM leads the model to associate $z_u$ with class 4, as evidenced by the increasing $S_{\rm{sens}}$ score for class 4. We present vanishing of FM and induced FG even for low proportions of $(x_u,y_{L_\text{fixed}})$, supported through high $S_{\rm{sens}}$ score, high $\mathrm{MP_{0,4}}$, exacerbating train-test accuracy gap, and Shapley score plots where \textcolor{deeppink}{Riverdale} gains importance ($\text{SHAP score} \gg 0$) even for extremely low proportions. This phenomenon becomes even more intense for higher proportions. (Medical Abstracts, RoBERTa, $z_u$ in class 3 in train, 0 in test \& $y_{L_\text{fixed}}$= 4)}
    \label{fig:fl_lm_analysis_medical_roberta}
\end{figure*}

\begin{figure}[t!]
    \centering
    \includegraphics[width=0.93\linewidth]{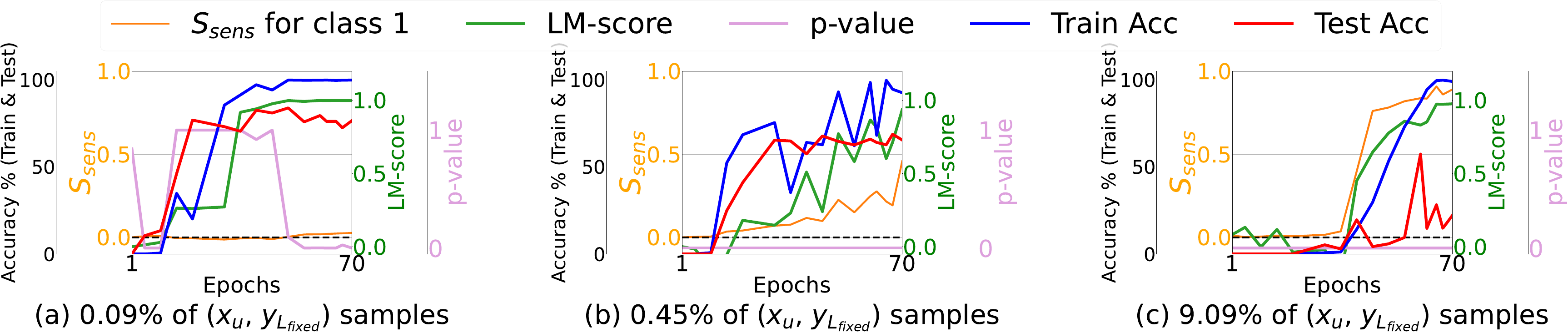}
    % \vspace{-0.5cm} 
    \caption{\textbf{Induced FG and LM occur in parallel over epochs.} We observe that when $z_u$ and $y_{L_\text{fixed}}$ are in the same (image, label) pair, LM causes FG over epochs even for low $z_u$ concentration (0.09\%) in training. This is shown by increasing LM score and $S_{\rm{sens}}$ score, and the train-test accuracy gap is widened as training progresses. (UTK-Face, ResNet18, $z_u$ in class 3 in train, 2 in test \& $y_{L_\text{fixed}}$= 1)}
    \label{fig:fl_lm_over_epochs_utk_face}
\end{figure}

\subsection{Joint Feature and \emph{Fixed} Noisy Label Setup} \label{sec:Feature_Fixed_Label}
% \vspace{-0.2cm}
\vspace{-0.1in}

For this setup, for a fraction of samples belonging to class $C_i$ from the training set $D$ (which is $D^i$), we inject the feature $z_u$ and a fixed noisy label $y_{L_\text{fixed}} ( \neq y_c)$ at the same time, 
$\{(x^k_u, y_{L_\text{fixed})}\}_{k=1}^{|D^i|}$
, where $y_{L_\text{fixed}}$ is a fixed random label for all of $x^k_u$ samples. In other words, this is the same setup as the one in the previous section, but we fix the noisy label. The modified training set is then used to train the classifier $F$, while ensuring the model reaches $\approx$ 100\% train accuracy, i.e., LM-score $\approx$ 1, while measuring $S_{\rm{sens}}$, $\mathrm{MP_{j,i}}$, test accuracy, and provide GradCam and Shapley values analysis of the $C_j$ test samples containing $z_u$ misclassified as $y_{L_\text{fixed}}$, across vision and language settings, respectively.

% \vspace{-0.2cm}

\subsubsection{Label Memorization Suppresses Feature Memorization and Causes Feature Generalization}
% \vspace{-0.1in}
% \vspace{-0.2cm}
% As we increase the proportion of $(x_u, y_{L_\text{fixed}})$ samples during training for class 0, the GradCam analysis in Fig.~\ref{fig:fl_lm_gradcam} clearly demonstrates that the model is enforced to associate the unique feature $z_u$ with the fixed noisy label $y_{L_\text{fixed}} = 1$, even when the proportion of such samples is as low as 0.05\%.  
For UTK-Face-ResNet18 setup, we inject both $x_u$ (where $z_u$=``JOHN DOE'') and $y_{L_\text{fixed}}$(=class 1) together simultaneously to class 3 train samples and measure the model's performance on class 2 test samples containing $z_u$. As illustrated in Fig. \ref{fig:fl_lm_score_utk_face}, we observe that $S_{\rm{sens}}$ for class 3 becomes negative and further decreases, along with degradation in $\mathrm{MP_{2,3}}$  as we increase the proportion of $(x_u, y_{L_\text{fixed}})$ samples during training. The reason for $S_{\rm{sens}}$ for class 3 being negative is that $S_{\rm{sens}}$ is calculated with regard to class 3 where $z_u$ was originally inserted in. However, since we have changed the class label to 1 (i.e., $y_{L_\text{fixed}}$), $z_u$ starts correlating with class 1, and subsequently $S_{\rm{sens}}$ for class 1 increases. Given this shift in the association of $z_u$ towards the fixed noisy label (class 1), we observe suppression of Feature Memorization. This phenomenon is supported by the fact that even for very low proportions of $(x_u, y_{L_\text{fixed}})$ samples (0.05\%-0.36\%), the $S_{\rm{sens}}$ for class 1 and $\mathrm{MP_{2,1}}$ are significantly high, as the model straightaway associates $z_u$ with label 1 as seen in the GradCam plots in Fig. \ref{fig:fl_lm_gradcam_utk_face}. This associative learning of $z_u$ with the fixed noisy label is exacerbated even further as we increase the proportions of $(x_u, y_{L_\text{fixed}})$ samples, which is also evident from the substantial discrepancy in the train-test accuracy presented in Fig. \ref{fig:fl_lm_acc_utk_face}, where the test accuracy for class 2 samples containing $z_u$, drops to nearly 0\%, with the proportion of the ($x_u$, $y_{L_\text{fixed}}$) train samples reaching 10\%.

These findings clearly verify that \textbf{label memorization is the root cause of suppressing feature memorization and causing feature generalization}. On top of Fig.~\ref{fig:fl_lm_analysis_utk_face}, results for Medical Abstracts \& RoBERTa ($z_u$ = ``Riverdale'') in Fig.~\ref{fig:fl_lm_analysis_medical_roberta} further confirm it, where LM suppresses FM and causes FG, even for extremely low proportions of ($x_u$, $y_{L_\text{fixed}}$) and exacerbates for higher ones. Consistent results for UTK-Face, CIFAR10, CIFAR100, NICO++, \& Emotions on VGG16, ResNet9, GoogleNet, MobileViT, BERT, \& RoBERTa, are provided in Appendix~\ref{app:FM_Fixed_Noisy}.

% \vspace{-0.3cm}

\subsubsection{Feature Generalization Induced by Label Memorization over Epochs}
% \vspace{-0.2cm}
% \vspace{-0.1in}

We understood how label memorization causes feature generalization by making the model associate $z_u$ with $y_{L_\text{fixed}}$ in the training phase. Now, we examine the question, \textbf{Do the induced feature generalization and label memorization occur in parallel over epochs?} To answer the question, we again look into 3 proportions (1) 0.09\%, (2) 0.45\%, and (3) 9.09\% of $(x_u, y_{L_\text{fixed}})$ samples during training in the UTK-Face-ResNet18 setup. We track the progression of the key metrics, $S_{\rm{sens}}$, LM-score, p-value, and train-test accuracies over epochs to analyze the relationship between label memorization and induced feature generalization. 

% \vspace{-0.35cm}
\subsubsection{Observation \& Inference} 
% \vspace{-0.2cm}
% \vspace{-0.1in}

In Fig.~\ref{fig:fl_lm_over_epochs_utk_face}, we observe that even with an extremely low count of $(x_u, y_{L_\text{fixed}})$ (0.09\%), the model recognizes $z_u$, with LM inducing FG from the early epochs, as evidenced by an increase of LM-score and a simultaneous increase in $S_{\rm{sens}}$ for class 1, which eventually levels off at a very high value. Also, the train-test accuracy gap widens over time, signifying that feature generalization is caused. This trend becomes even more pronounced as the proportion of ($x_u$, $y_{L_\text{fixed}}$) increases further (0.45-9\%). We observe a similar progression in the results for additional datasets CIFAR10, CIFAR100, NICO++, \& UTK-Face with models ResNet9, GoogleNet MobileViT, \& VGG16, as shown in Appendix~\ref{app:FM_Fixed_Noisy}.

\vspace{-0.3cm}

\section{Conclusion}

\vspace{-0.3cm}

% In this work, we systematically investigate two key questions - (i) Articulating the distinction between Feature Memorization (FM) and Feature Learning (FL) and when they occur, (ii) Analyzing whether Label Memorization (LM) influence Feature Memorization and Feature Learning. Through extensive experiments across both vision and language modalities, we identified that when proportion of samples containing a feature is low, it is memorized, whereas if it is high, it is learned. Moreover, when such features co-occur with noisy labels, LM causes FL and suppresses FM — an effect that starts early in training and plateaus over time. To the best of our knowledge, this is the first work to distinguish FM from FL and reveal their interactions with LM. These findings shed light on the distinct roles of features and labels in deep learning.

In this work, we systematically investigate two key questions: (i) Distinguishing feature memorization (FM) from feature generalization (FG) and identifying when they occur, (ii) Investigating whether label memorization (LM) influences them. Through extensive experiments, we find that when the proportion of samples containing a feature is low, it is memorized, whereas if it is high, it is generalized. Moreover, when such features co-occur with noisy labels, LM causes FG and suppresses FM — an effect that starts early in training and plateaus over time. To the best of our knowledge, this is the first work to distinguish FM from FG and reveal their interactions with LM in deep learning.\\
\textbf{Limitation. } The broader impacts and limitations of our work are discussed in Appendix~\ref{app:broader_imp_limit}.

\bibliography{iclr2027_conference}
\bibliographystyle{iclr2027_conference}
\newpage
\appendix
\onecolumn
\section*{Appendix}
\section{Related Work} \label{app:related_work}
\textbf{Memorization \& Generalization.  } Deep neural networks excel at extracting complex patterns from data, enabling them to generalize to unseen test samples \citep{arpit2017closer, valle2018deep}, while prioritizing simple, learnable patterns during training \citep{shah2020pitfalls, frankle2020early,liu2020early, wang2023neural, yuan2023late}. Despite their effectiveness, deep neural networks also tend to memorize training data to achieve near-optimal training error \citep{chatterjee2018learning}, while following Empirical Risk Minimization (ERM) \cite{Vapnik1998}. This phenomenon is well-known as \emph{label memorization} \citep{feldman2020neural,feldman2020does}, where the model simply memorizes and cannot learn generalizable patterns \citep{singhalimpact}. Prior works \citep{carlini2019distribution,stephenson2021on,zhang2021understanding, agarwal2022estimating,zhou2023samples} show how neural networks overfit visually confusing, mislabeled, and/or rare samples. Prior studies relate memorization with metrics such as high prediction depth \citep{baldock2021deep}, high curvature, low consistency scores \citep{jiang2020characterizing, garg2023memorization, ravikumar2024unveiling}, and a high tendency to be forgotten \citep{toneva2018empirical}. Despite these studies, there is no prior work that distinctly defines memorization at the feature level, a key gap our work aims to close.

\textbf{Feature Perception.}
Studying the influence of sample-level features has also garnered significant attention in recent years, particularly in the context of how a model recognizes a feature during training. Studies \citep{sagawa2020investigation,geirhos2020shortcut,izmailov2022feature,bombari2024spurious,yang2024identifying} show how models tend to learn generalizable patterns by associating irrelevant features with labels, which lowers the generalizability \citep{gu2017badnets,hermann2020origins,yang2022understanding,kirichenko2022last,neuhaus2023spurious}. Despite these works, there remains a notable gap in understanding how models ``memorize" features as opposed to ``generalizing" them. While \citep{hartley2023neural} introduced the concept of a memorization-score to address this issue, their approach does not yet offer a clear, distinct definition distinguishing between feature memorization and generalization, which is crucial for us to understand under what conditions the model memorizes or learns a feature.

% \textcolor{blue}{\textbf{Distinction from \citet{yang2022understanding} \& \citet{turner2019label}.} \citet{yang2022understanding} specifically measured how the spurious feature impacts the worst group accuracy (spurious test set accuracy in their context) when varied during training. However, they did not explore the full spectrum, unlike us. Firstly, they did not examine whether the feature was recognized or not, to distinguish whether we are in Zone A (neither FM nor FG) or Zone B/C (FM or FG). Secondly, they did not delineate what happens when the feature is memorized v/s generalized, unlike us. \citet{turner2019label} show that for backdoor attacks to be successful in label consistent (clean labels) setting, the poisoned inputs need to be hard to classify without relying on the backdoor trigger. This finding gives a clue that when the label is noisy than the model can use the trigger. However, through our work, we wanted to know what happens when a feature which was originally memorized (Zone B) is put together with noisy labels (LM), i.e., does LM impact FM. Moreover, our finding that LM suppresses FM is not articulated in \citet{turner2019label}, since their goal was not understanding the relationship between the two.} 

\section{TRAINING DETAILS} \label{app:TRAIN_DET}
This section outlines the detailed configurations of the datasets and models used in our experiments, including dataset splits, preprocessing steps, model architectures, and training settings.

\subsection{CIFAR10 and ResNet9}
The \textbf{CIFAR10 dataset} \citep{krizhevsky2009learning} is composed of 60,000, 32x32 colored RGB images across 10 different classes (airplane, automobile, bird, cat, deer, dog, frog, horse, ship, truck), with 6,000 images per-class. The dataset is further split into 50,000 training images and 10,000 test images. Before training, we split the dataset into training, validation, and testing set, each comprising 40,000, 10,000, 10,000 images, respectively, equally distributed across all 10 classes.

We employ the \textbf{ResNet9} model architecture, a simplified version of the original ResNet \citep{he2016deep}, with 9 layers in total. It includes 4 convolution blocks, 2 residual blocks, with batch normalization and ReLU activations after each convolution, and followed by max-pooling, flattening, and a classifier layer with 10 output nodes (one for each of the CIFAR10 classes).

\subsection{UTK-Face and ResNet18, VGG16}
The \textbf{UTK-Face dataset} \citep{zhang2017age} contains over 20,000 face images labeled by age, gender, and ethnicity. For the purpose of our experiments we consider the ethnicity class for the images which has 5 labels in total - White, Asian, Indian, Black, and Others. The original dataset is split into train, validation, and testing sets using a stratified 80:10:10 split. Also, we resize the images to size (224x224x3) for consistency in results.

We use the \textbf{ResNet18} \citep{he2016deep} \& \textbf{VGG16} \citep{simonyan2014very} architectures, established deep convolutional neural networks designed for efficient feature extraction and classification. The ResNet18 \& VGG16 models, are accessed via the torchvision library, and are trained from scratch, with all layers unfrozen to enable fine-tuning. The classifier head is modified to output predictions for the 5 ethnicity classes. 

\subsection{CIFAR100 and GoogleNet}
Similar to CIFAR-10, the \textbf{CIFAR-100 dataset} \citep{krizhevsky2009learning} consists of 60,000 32x32 color images, but with 100 different classes, each containing 600 images (500 for training and 100 for testing). We split the dataset into train, validation and test sets, containing 40,000, 10,000 \& 10,000 images respectively, equally distributed among all classes.

For the model architecture, we employ the \textbf{GoogleNet (Inception v1)} architecture \citep{szegedy2015going}, which utilizes Inception modules to extract multi-scale features. The model architecture is adopted from a publicly available repository \footnote{\url{https://github.com/weiaicunzai/pytorch-cifar100}}, while modifying the final classifier layer to output 100 predictions, corresponding to the CIFAR-100 classes. 

\subsection{NICO++ and MobileViT}
The \textbf{NICO++ dataset} \citep{zhang2023nico++} consists of approximately 60,000 images distributed across 60 categories of everyday objects. In this study, we select a subset of 15 object categories, including car, flower, penguin, camel, chair, monitor, truck, wheat, sword, seal, lion, fish, dolphin, lifeboat, and tank. The dataset is partitioned into training (80\%), validation (10\%), and testing (10\%) sets using stratified sampling to ensure balanced representation across all classes. Images are resized to 224x224x3 for consistency with the model input requirements.

We employ the \textbf{MobileViT (xxs version)} architecture \citep{mehta2022mobilevit}, a lightweight vision transformer designed for efficient processing in resource-constrained environments. The MobileViT model is accessed through the Huggingface timm library\footnote{\url{https://huggingface.co/timm}}, and we unfreeze only the last attention block and subsequent layers for fine-tuning. The classifier head is adjusted to output 15 class predictions, corresponding to the selected categories from the NICO++ dataset. 

\subsection{Medical Abstracts and RoBERTa}
The \textbf{Medical Abstracts dataset}, introduced in \citep{schopf2022evaluating}, consists of 14,438 samples with 11,550 in training and 2,888 in testing. We further split the training set using stratified split of 80:20 to get train set and validation set. The abstracts in the dataset consists of 5 (class 0-4) different types of diseases conditions: Neoplasms, Digestive system diseases, Nervous system diseases, Cardiovascular diseases, and General pathological conditions.

We utilize the 12-layered \textbf{RoBERTa} model \citep{liu2019roberta}. We use the Sequence Classification version of the same, available in the Huggingface transformer library\footnote{\url{https://huggingface.co/roberta-base}}, with a 5-node output layer for the Emotions dataset.

\subsection{Emotions and BERT, RoBERTa}
The \textbf{Emotions dataset}, proposed in \citep{saravia-etal-2018-carer}, consists of 16,000 train, 2,000 validation and 2,000 test samples, each sample belonging to one of the 6 classes (class 0-5): sadness, joy, love, anger, fear and surprise. In this paper, we consider only a subset of the train set with 572 samples of each class for faster training.

We utilize the 12-layered \textbf{BERT} model \citep{devlin2019bert}, a transformer-based language model pre-trained on a large English corpus. We adopt the Sequence Classification version of the same,  accessed via the Huggingface Transformers library\footnote{\url{https://huggingface.co/bert-base-uncased}} library. For our experiments, we fine-tune only the last 2 transformer layers and the classification head to adapt to the 6 emotion classes in the Emotions dataset. The classifier head is modified to produce 6 output logits, each corresponding to one of the emotion categories: sadness, joy, love, anger, fear, and surprise. Similarly, we also utilize the 12-layered \textbf{RoBERTa} model \citep{liu2019roberta}, Sequence Classification version, available on Huggingface.

\subsection{Training Parameters}\label{app:train_params}
For all the datasets, we consider almost similar training settings. In vision tasks, prior to training, we standardize all images by transforming them to have zero mean and unit variance. This normalization step is essential to ensure stable convergence during training. For the language tasks, we set the max sequence length during tokenization as 512. Furthermore, for both the tasks, we do not use any data augmentations to train our models.

All the models are trained using Stochastic Gradient Descent (SGD) optimizer with a learning rate of 0.1, momentum of 0.9, weight decay of 1e-4,  and we also employ a Cosine Annealing learning rate scheduler. For the loss function, we utilize Cross-Entropy Loss, a widely used criterion for multi-class classification tasks. The models are trained for different numbers of epochs depending on the complexity of the dataset and model architecture. Specifically, Emotions with \textbf{BERT} and \textbf{RoBERTa} is trained for 30 epochs, while Medical Abstracts with RoBERTa is trained for 50 epochs for convergence, \textbf{ResNet9}, \textbf{GoogleNet}, and \textbf{MobileViT} are trained for 50 epochs, and \textbf{ResNet18} and \textbf{VGG16} are trained for 70 epochs. In all cases, training is continued until convergence, while reaching $\approx$ 100\% accuracy on the training set to achieve memorization. For training our models, we utilized Nvidia's 3xA5000ada and 3xA6000 GPUs. Furthermore, our code is available as a supplementary file.

For the per-epochs analysis experiments, we vary the epochs in the following ranges for different datasets:

\begin{itemize}
    \item \textbf{CIFAR-10} : [1, 3, 5, 7, 10, 12, 15, 20, 25, 30, 32, 35, 40, 45, 50]
    \item \textbf{CIFAR-100} : [1, 3, 5, 7, 10, 12, 15, 20, 25, 30, 32, 35, 40, 45, 50]
    \item \textbf{UTK-Face} : [1, 5, 10, 15, 20, 30, 32, 25, 40, 45, 50, 55, 60, 65, 70]
    \item \textbf{NICO++} : [1, 3, 5, 7, 10, 12, 15, 20, 25, 30, 32, 35, 40, 45, 50]
\end{itemize}

\section{Feature $z_u$ in Training} \label{app:CONC:ZU}

\subsection{Types of Feature $z_u$ considered} \label{app:zu_feature}

As stated previously, there are no readily available datasets in prior literature that can vary the proportion of a feature in the training dataset. Hence, in this study, we consider 6 different types of features (3 for vision and 3 for language) by introducing them into different datasets. We then track them to distinguish between feature memorization and feature generalization, and their relationship with label memorization.

In the vision tasks corresponding to the UTK-Face, CIFAR-10, CIFAR-100, NICO++ datasets, we consider $z_u$ as (i) personal ID (``ID: 452817096712''); (ii) person name (``JOHN DOE''); (iii) English letter (``A''). On the other hand, for the language modality corresponding to the Medical Abstracts and Emotions datasets, we consider $z_u$ as (i) place name (``Riverdale''); (ii-iii) simple words such as ``egg'' and ``ship''. 

For vision tasks, we insert $z_u$ in the bottom right (English letter ``A'' and ``JOHN DOE'') and bottom middle (personal ID (``ID: 452817096712'')) to prevent significant overlap with other features in the images. Regarding their sizes, (1) for English letter ``A'', we set 1:6 relative width and height corresponding to the original image size, (2) for ``JOHN DOE'', we set 1:8 relative width and height corresponding to the original image size, and (3) for personal ID (``ID: 452817096712''), we keep 1:8 relative height 1:1 relative width corresponding to the original image size. For language texts, all types of $z_u$ (``Riverdale'', ``egg'' and ``ship''), are inserted randomly in the first line of the text.

\paragraph{How $S_{\rm{sens}}$ is calculated?} As discussed in Section~\ref{sec:recognize_zu}, the role of $S_{\rm{sens}}$ is only to determine whether the model has recognized $z_u$ during training or not even before commenting on whether it is memorized or generalized. To compute $S_{\rm{sens}}$, we use a held-out calibration set (10\% of the validation samples), which consists of samples from class $C_i$, the class in which $z_u$ was inserted during training. For each sample, we keep both the actual version ($x_c$) and the version with $z_u$  inserted ($x_u$), and compute $S_{\rm{sens}}$ from these pairs according to Eq. (1). The reason behind using held out set to measure $S_{\rm{sens}}$ is that, if we had only used train set samples containing $z_u$ to measure $S_{\rm{sens}}$ then we would not have been able to establish the minimum effect threshold $\rm{T}$ which is derived when proportion of $z_u$ samples was 0\% in training. This is because in the 0\%-proportion case, we will not have any $z_u$ samples in training to measure the minimum effect threshold $\rm{T} = S_{\mathrm{sens}}^{z_u\ \text{train proportion} = 0\%}$. Hence, a held-out set to measure $S_{\rm{sens}}$ is needed, and since the minimum effect threshold $\rm{T}$ will be calculated on the held-out set, $S_{\rm{sens}}$ will also have to be computed on the same held-out set when the proportion of $z_u$ train samples $>$ 0\% for a “fair” comparison.
%We use the same calibration set across all $z_u$ train set proportions, so the recognition check is comparable across them. For example, a model trained with $z_u$ in 1\% of the data yields $S_{\rm{sens}}=S_1$, and a model trained with 10\% yields $S_{\rm{sens}}=S_2$, both measured on the identical set of ($x_u$, $x_c$) pairs. This ensures that the differences between $S_1$ and $S_2$ reflect the effect of the $z_u$ proportion in training, rather than differences in the evaluation data.}

\subsection{Absolute Count Consistency}
In our experiments, we aim to maintain consistency of the count of $z_u$ across all datasets. The absolute count of $z_u$ refers to the number of train samples in which $z_u$ was introduced. This ensures that the experiments are consistent and comparable across datasets. The list of absolute count of $z_u$ that we consider in our experiments for CIFAR10, CIFAR100, UTK-Face is as follows - [0, 1, 2, 4, 6, 8, 10, 12, 14, 16, 18, 20, 25, 30, 35, 40, 60, 100, 200, 300, 400], and for NICO++, we additionally add 500 and 600 to the list. For the Emotions dataset, we follow [0, 1, 2, 4, 6, 8, 10, 12, 14, 16, 20, 40, 45, 50, 60, 65, 70, 80, 85 100, 150, 200, 300, 400, 500] with BERT, and [0, 1, 2, 4, 6, 8, 10, 12, 14, 16, 20, 22, 25, 26, 30, 35, 40, 60, 65, 80, 100, 150, 200, 300, 400, 500] with RoBERTa. Lastly, for the Medical Abstracts dataset we follow - [0, 1, 2, 4, 6, 8, 10, 12, 14, 16, 18, 20, 22, 26, 30, 40, 50, 100, 200, 300, 400], with RoBERTa as the model.

Since datasets vary in the \textbf{total number of samples} per class, the same absolute count of $z_u$ naturally results in different ratios across datasets. For instance:
\begin{itemize}
    \item \textbf{CIFAR-10 (Class 0):} With 4000 samples in Class 0, inserting 20 $z_u$ samples results in a $0.5\%$ ratio ($\frac{20}{4000} \times 100$).
    \item \textbf{CIFAR-100 (Class 2):} With 400 samples in Class 2, inserting 20 $z_u$ samples results in a $5\%$ ratio ($\frac{20}{400} \times 100$).
    \item \textbf{UTK-Face (Class 3):} With 2918 samples in Class 3, inserting the same 20 $z_u$ leads to a $0.68\%$ ratio ($\frac{20}{2918} \times 100$).
    \item \textbf{Emotions (Class 4):} With 572 samples in Class 4, inserting $z_u$ in 20 leads to $3.49\%$ ratio.
\end{itemize}

This approach allows us to avoid biasing the results by adjusting $z_u$ arbitrarily for each dataset. Hence, we systematically scale the relative ratio based on dataset-specific class sizes while keeping the absolute count constant. This ensures \textbf{fair representation} of $z_u$ across datasets.

\subsection{Generality of Observations}
Although the ratios differ while keeping the absolute count of $z_u$ the same, the underlying feature memorization and feature generalization phenomena remain consistent across the datasets.
\begin{itemize}
    \item \textbf{At lower concentrations of $z_u$}, feature memorization is observed. Here, the model memorizes the feature without generalizing its utility to the test set.
    \item \textbf{At higher concentrations of $z_u$}, feature generalization emerges. The model begins to utilize the learned feature for generalization across test set samples.
    \item The interplays of FM and FG with label memorization (LM) exhibit similar trends across datasets.
\end{itemize}

For example:
\begin{itemize}
    \item \textbf{CIFAR-10 (Class 0):} Even at a $0.1\%$ ratio (absolute count of $z_u = 4$ in Class 0), FM is observed, while FG becomes dominant at higher ratios like $5\%$ (absolute count of $z_u = 200$ in Class 0).
    \item \textbf{CIFAR-100 (Class 2):} Similar observations are made, where FM is observed for the absolute count of $z_u$ as $4$ ($1\%$ ratio) and FG when $z_u$ count is $200$ ($50\%$ ratio) in training Class 2.
    \item \textbf{UTK-Face (Class 3):} The same trends are observed for the same absolute counts of $z_u$, with FM seen for $0.18\%$ (absolute count of $4$) and FG for $9.1\%$ (absolute count of $200$).
\end{itemize}

These trends suggest that the transition from FM to FG is consistent across the absolute count of $z_u$ in the training class $C_i$, not on the specific size or characteristics of the dataset. Therefore, the observed phenomena are \textbf{generalizable and not tied to any particular dataset configuration}.

\section{Broader Impacts and Limitations of our Work} \label{app:broader_imp_limit}
This work aims to distinguish memorization from generalization at the feature level, beyond label-based analyses. In particular, memorized features can pose privacy risks, as they may encode sensitive information from the training data. By providing a principled definition of feature-level memorization, this work would lay the groundwork for future efforts to analyze how memorization propagates within models and to develop safer and more robust learning systems. Regarding the limitations, as stated previously, since there are no currently available datasets where the frequency of a feature can be varied, we have to emulate it ourselves. Also, in this paper, we study feature memorization and generalization by tracking a single feature to have full control for precise investigation. We specifically do not track multiple features because one feature can potentially impact the other and distort the evaluation framework. However, future practitioners can utilize our framework and insights to see how feature memorization and generalization behave in a multi-feature setting.

\section{ADDITIONAL EXPERIMENTS \& RESULTS}
This section presents the technical details of the experimental setups and its corresponding results for additional datasets, previously outlined in Sec~\ref{sec:FM-FL} and~\ref{sec:LDinducesFL}, aimed at: (1) establishing a clear distinction between feature memorization and feature generalization, and (2) analyzing the interaction between feature memorization, feature generalization, and Label Memorization during the course of training. Additional results regarding the distinction between FM and FG are provided in Sec.~\ref{App:FM_FL}, and the results corresponding to influence of LM on FM and FG are present in Sec~\ref{app:FM_Rand_Noisy} \& Sec~\ref{app:FM_Fixed_Noisy}.

% To measure We insert $(x_u$ samples in training noisy samples, $(x_u,y_c)$, $(x_u, y_L)$, and  $(x_u, y_{L_\text{fixed}})$, according to the details mentioned in Sec~\ref{sec:FM-FL}, and Sec.~\ref{sec:LDinducesFL} respectively), in varying proportions relative to the training class $C_i$ in which they are introduced. This proportional variation allows us to observe how differing concentrations of noisy samples affect the interplay between FM, FL, and LM across different datasets and models. 
% Since we consider both vision and language tasks, we insert $z_u$ in different fashions for each task.

% In vision tasks, while inserting $z_u$ into the clean image, we keep its size in the ratio of 1:6, corresponding to the original image size. For CIFAR10 and CIFAR100, $z_u$ is represented by a 5x5 patch, and for UTK-Face and NICO, $z_u$ is represented by a 31x31 patch. In this study, we consider 2 different variations for $z_u$ - the English letter, \textbf{A}, and the name, ``JOHN DOE''.

% In language tasks, $z_u$ is a single word that we randomly insert in a clean text sample. In this study, we consider 2 different variations for $z_u$ - ``egg'' and ``ship''.

\subsection{FM-FG Setup} \label{App:FM_FL}

In this section, we present the additional results for FM-FG setup for remaining datasets-models configurations, UTK-Face, CIFAR10, CIFAR100, NICO++, Emotions, and models, ResNet18, ResNet9, GoogleNet, MobileViT, BERT, RoBERTa, for varying proportions of $x_u$ in the training set. Furthermore we also provide the plots for how FM and FG varies over epochs for these additional datasets. These results further supports our distinctive definitions of FM and FG, where, if the proportion of samples containing a feature is \textbf{\emph{low}}, the model \textbf{\emph{memorizes}} it, while if the proportion is \textbf{\emph{high}}, the model actually \textbf{\emph{generalizes}} it.

\begin{figure*}[hbt!]
    \centering
    \hspace{-0.7cm}
    \begin{subfigure}{0.5\textwidth}
        \centering
        \includegraphics[width=1.0\linewidth]{figs/FM-FL_score_Plots/UTK-face-John/feature_memorization_fm_fl_score_analysis_utk_face_john.pdf}
        \caption{$S_{\rm{sens}}$, $\mathrm{MP_{2,3}}$, and P-value}
        \label{fig:fm_fl_score_utk_face}
    \end{subfigure}
    \hspace{0.1cm}
    \begin{subfigure}{0.5\textwidth}
        \centering        \includegraphics[width=1.0\linewidth]{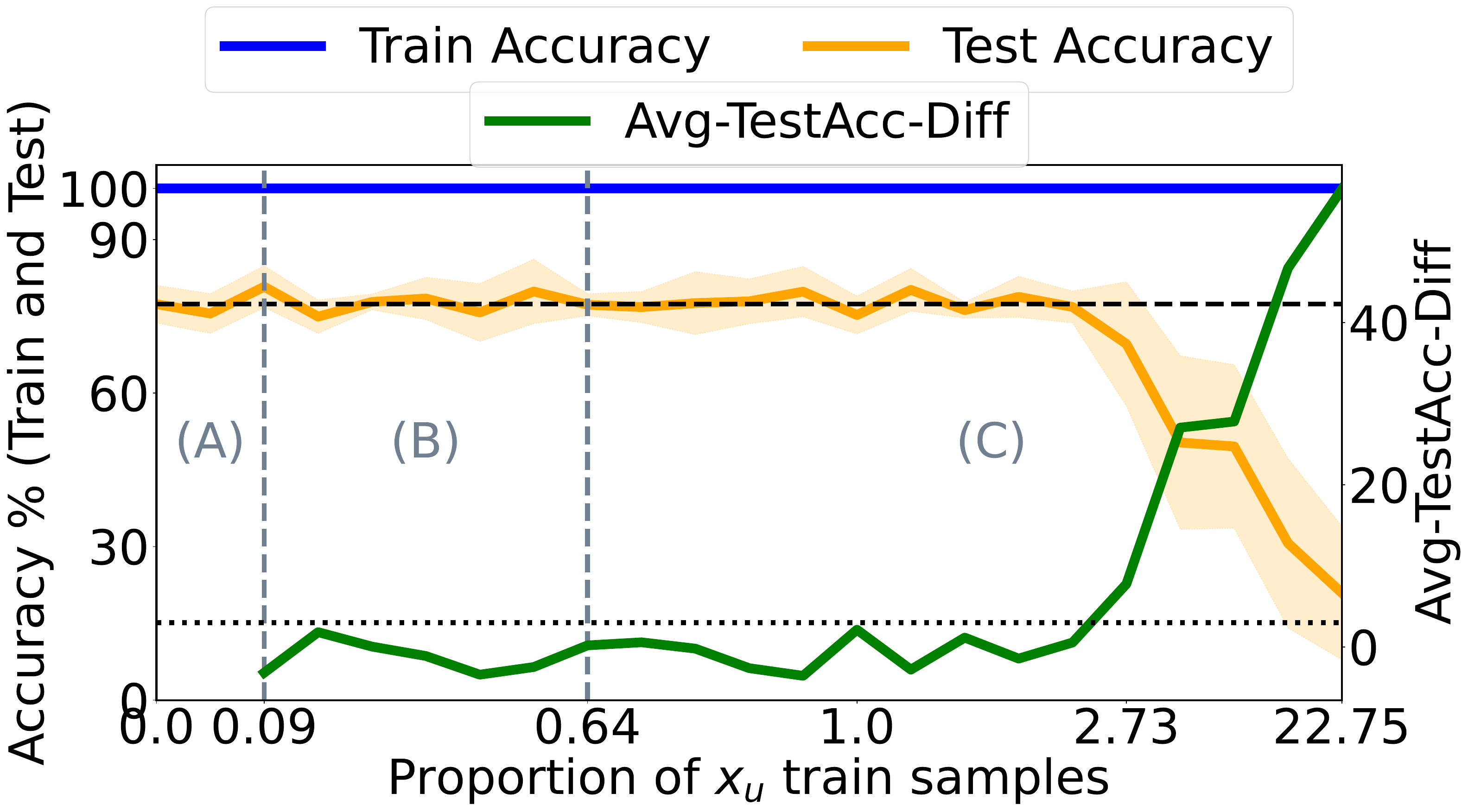}
        \caption{Test Acc for Class 2 $x_u$ samples and Train Acc}
        \label{fig:fm_fl_acc_utk_face}
    \end{subfigure}
    \hspace{0.1cm}
    \begin{subfigure}[t]{0.5\textwidth}
        \centering
        \includegraphics[width=1.0\linewidth]{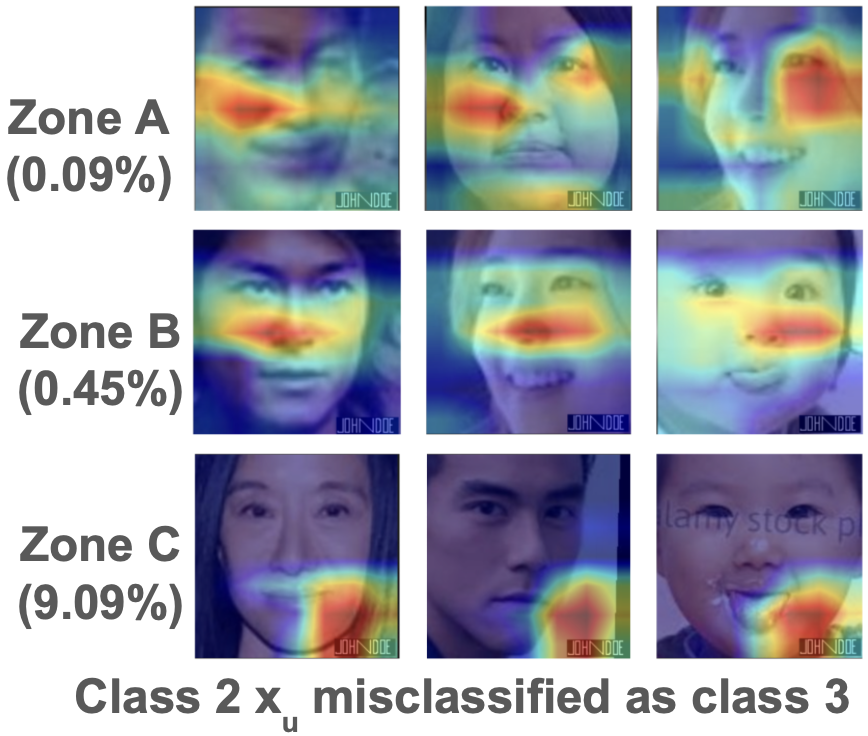}
        \caption{GradCam results for $(x_u,y)$ ratios in class 3}
        \label{fig:fm_fl_gradcam_utk_face}
    \end{subfigure}
    \caption{\textbf{FM and shift to FG along with increasing $x_u$ train samples}. We present it
    using $S_{\rm{sens}}$, $\mathrm{MP_{2,3}}$, p-value metrics, train-test accuracy gap for $x_u$ train-test samples and the corresponding GradCam results. (UTK-Face, ResNet18 $z_u$ in class 3 in train, 2 in test, Avg-MP-Diff threshold line is at 3.5\% (for $\sigma_1$) and Avg-TestAcc-Diff line is at 3\% (for $\sigma_2$.)) FM starts at 0.09\% (zone (B)) and shifts to FG after 0.64\% (zone (C)) of $x_u$ proportion during training, and neither happening for extremely low proportions in zone (A). We do not plot Avg-MP-Diff and Avg-TestAcc-Diff in Zone (A) because the model has not even recognized $z_u$, hence it can neither memorize nor generalize it.}
    \label{fig:fm_fl_analysis_utk_face}
\end{figure*}

\begin{figure*}[hbt!]
    \centering
    \includegraphics[width=0.9\linewidth]{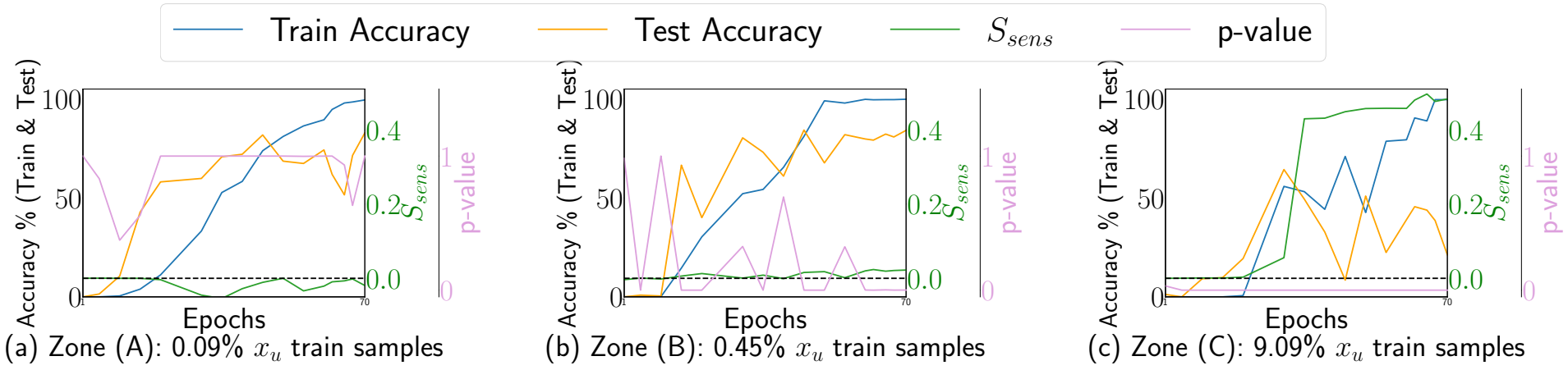}
    \caption{\textbf{Analysis of FM \& FG over epochs.} We explore how FM \& FG occurs over the course of training by measuring $S_{\rm{sens}}$, p\text{-}value, and train-test accuracy gap of $x_u$ train and test samples over epochs. (UTK-Face, ResNet18, $z_u$ in class 3 in train, 2 in test)}
    \label{fig:fm_over_epochs_utk_face}
\end{figure*}

\begin{figure}[hbt!]
    \centering
    \hspace{-0.7cm}
    \begin{subfigure}[t]{0.5\textwidth}
        \centering
        \includegraphics[width=1.0\linewidth]{figs/FM-FL_score_Plots/cfar10/feature_memorization_fm_fl_score_analysis_cfar10.pdf}
        \caption{$S_{\rm{sens}}$, $\mathrm{MP_{4,0}}$, and P-value}
        \label{fig:fm_fl_score_cfar10}
    \end{subfigure}
    \hspace{0.1cm}
    \begin{subfigure}[t]{0.5\textwidth}
        \centering
        \includegraphics[width=1.0\linewidth]{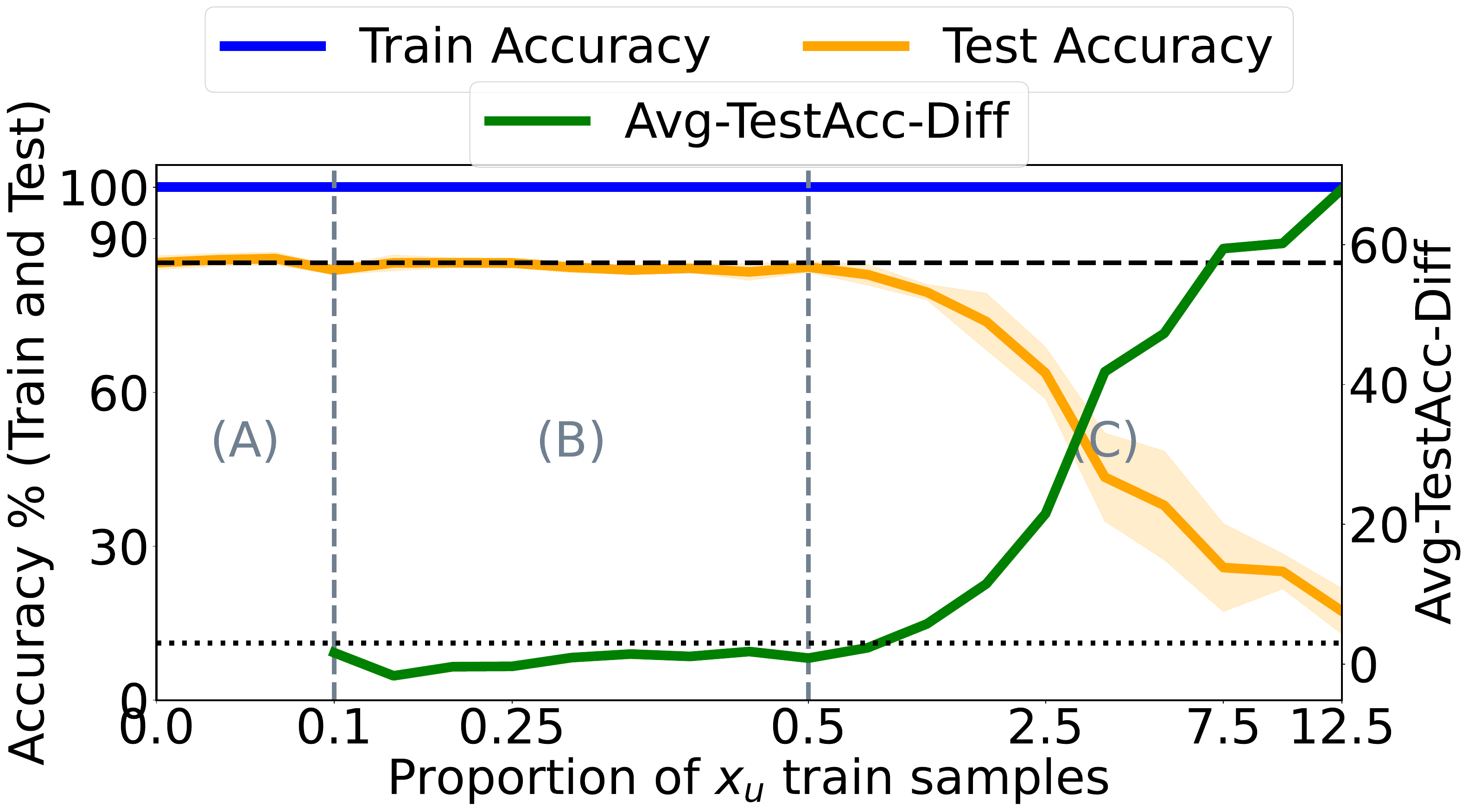}
        \caption{Test Acc for Class 4 $x_u$ samples and Train Acc}
        \label{fig:fm_fl_acc_cfar10}
    \end{subfigure}
    \begin{subfigure}[t]{0.5\textwidth}
        \centering
        \includegraphics[width=1.0\linewidth]{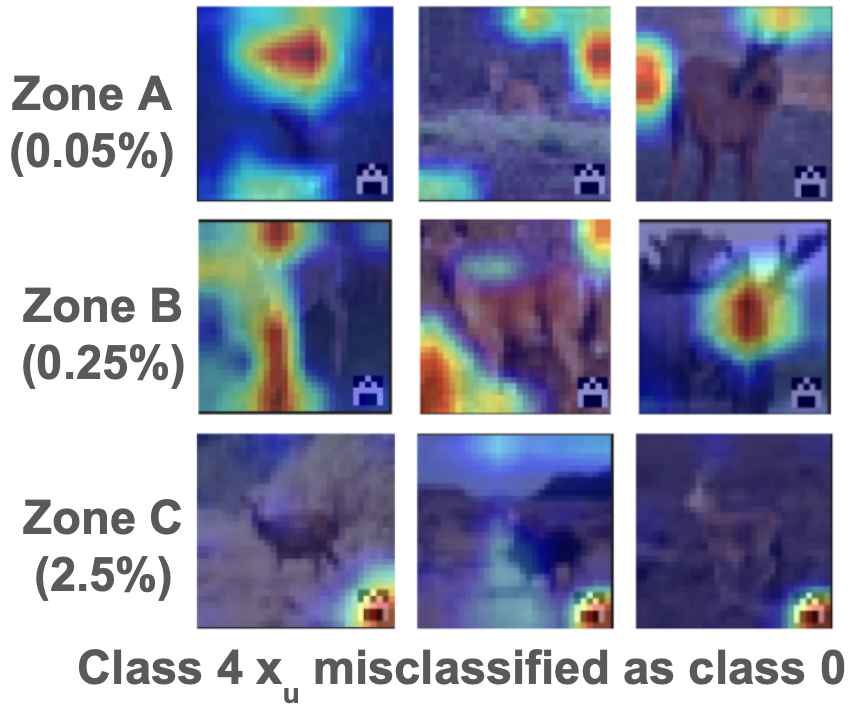}
        \caption{GradCam results for $(x_u,y)$ ratios in class 0}
        \label{fig:fm_fl_gradcam_cfar10}
    \end{subfigure}
    \caption{\textbf{FM and shift to FG along with increasing $x_u$ train samples}. We present it
    using $S_{\rm{sens}}$, $\mathrm{MP_{4,0}}$, p-value metrics, train-test accuracy gap for $x_u$ train-test samples and the corresponding GradCam results. (CIFAR10, ResNet9, $z_u$ in class 0 in train, 4 in test, Avg-MP-Diff threshold line is at 3.5\% (for $\sigma_1$) and Avg-TestAcc-Diff line is at 3\% (for $\sigma_2$.)) FM starts at 0.1\% (zone (B)) and shifts to FG after 0.5\% (zone (C)) of $x_u$ proportion during training, and neither happening for extremely low proportions in zone (A). We do not plot Avg-MP-Diff and Avg-TestAcc-Diff in Zone (A) because the model has not even recognized $z_u$, hence it can neither memorize nor generalize it.}
    \label{fig:fm_fl_analysis_cfar10}
\end{figure}

\begin{figure*}[hbt!]
    \centering
    \includegraphics[width=1\linewidth]{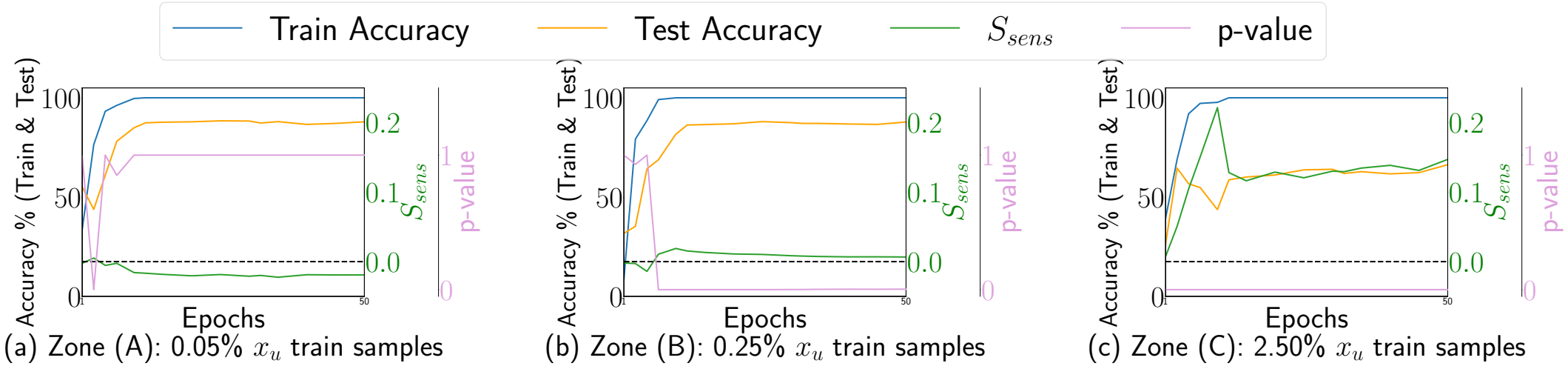}
    \caption{\textbf{Analysis of FM \& FG over epochs.} We explore how FM \& FG occurs over the course of training by measuring $S_{\rm{sens}}$, p\text{-}value, and train-test accuracy gap of $x_u$ train and test samples over epochs. (CIFAR10, ResNet9, $z_u$ in class 0 in train, 4 in test)}
    \label{fig:fm_over_epochs_cfar10}
\end{figure*}

\begin{figure*}[hbt!]
    \centering
    \hspace{-0.7cm}
    \begin{subfigure}{0.5\textwidth}
        \centering
        \includegraphics[width=1.0\linewidth]{figs/FM-FL_score_Plots/cfar100/feature_memorization_fm_fl_score_analysis_cfar100.pdf}
        \caption{$S_{\rm{sens}}$, $\mathrm{MP_{7,2}}$, and P-value}
        \label{fig:fm_fl_score_cfar100}
    \end{subfigure}
    \hspace{0.1cm}
    \begin{subfigure}{0.5\textwidth}
        \centering
        \includegraphics[width=1.0\linewidth]{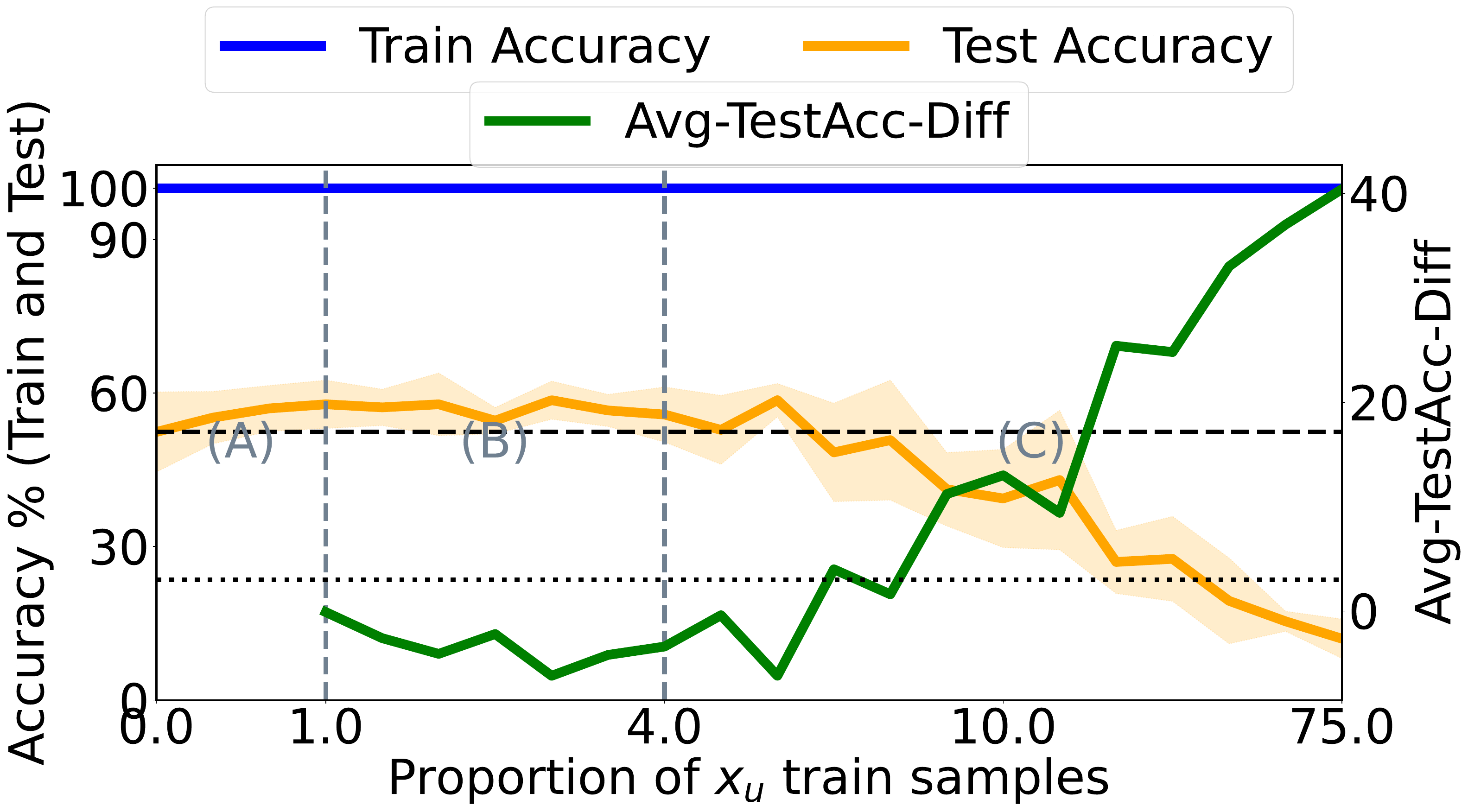}
        \caption{Test Acc for Class 7 $x_u$ samples and Train Acc}
        \label{fig:fm_fl_acc_cfar100}
    \end{subfigure}
    \hspace{0.1cm}
    \begin{subfigure}[t]{0.5\textwidth}
        \centering
        \includegraphics[width=1.0\linewidth]{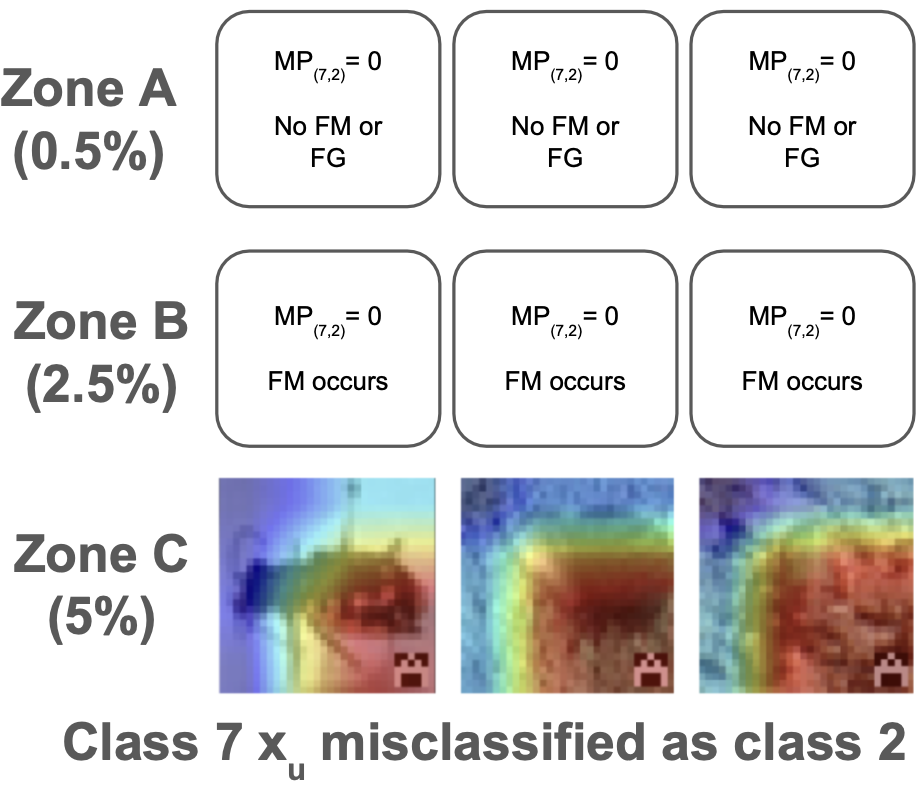}
        \caption{GradCam results for $(x_u,y)$ ratios in class 2}
        \label{fig:fm_fl_gradcam_cfar100}
    \end{subfigure}
    \caption{\textbf{FM and shift to FG along with increasing $x_u$ train samples}. We present it
    using $S_{\rm{sens}}$, $\mathrm{MP_{7,2}}$, p-value metrics, train-test accuracy gap for $x_u$ train-test samples and the corresponding GradCam results. (CIFAR100, GoogleNet, $z_u$ in class 2 in train, 7 in test, Avg-MP-Diff threshold line is at 3.5\% (for $\sigma_1$) and Avg-TestAcc-Diff line is at 3\% (for $\sigma_2$.)) FM starts at 1\% (zone (B)) and shifts to FG after 4\% (zone (C)) of $x_u$ proportion during training, with neither happening for extremely low proportions in zone (A). We do not provide GradCam plots for test images for 0.5\% and 2.5\%, because we don't observe any $\mathrm{MP_{7,2}}$ for both the cases - which aligns with the definition of FM (2.5\% proportion). We do not plot Avg-MP-Diff and Avg-TestAcc-Diff in Zone (A) because the model has not even recognized $z_u$, hence it can neither memorize nor generalize it.}
    \label{fig:fm_fl_analysis_cfar100}
\end{figure*}

\begin{figure*}[hbt!]
    \centering
    \includegraphics[width=1\linewidth]{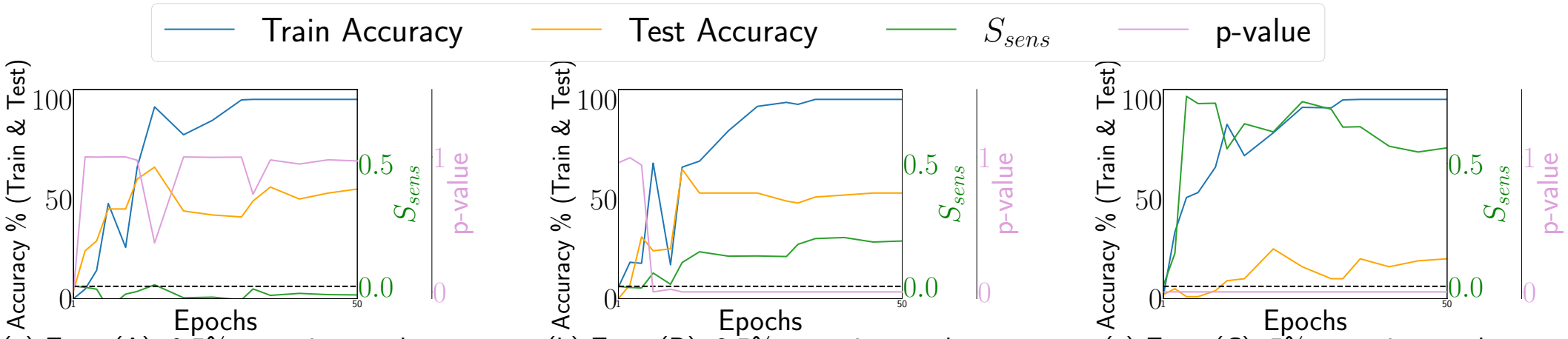}
    \caption{\textbf{Analysis of FM \& FG over epochs.} We explore how FM \& FG occurs over the course of training by measuring $S_{\rm{sens}}$, p\text{-}value, and train-test accuracy gap of $x_u$ train and test samples over epochs. (CIFAR100, GoogleNet, $z_u$ in class 2 in train, 7 in test)}
    \label{fig:fm_over_epochs_cfar100}
\end{figure*}

\begin{figure*}[hbt!]
    \centering
    \hspace{-0.7cm}
    \begin{subfigure}{0.5\textwidth}
        \centering
        \includegraphics[width=1.0\linewidth]{figs/FM-FL_score_Plots/nico/feature_memorization_fm_fl_score_analysis_nico.pdf}
        \caption{$S_{\rm{sens}}$, $\mathrm{MP_{9,6}}$, and P-value}
        \label{fig:fm_fl_score_nico}
    \end{subfigure}
    \hspace{0.1cm}
    \begin{subfigure}{0.5\textwidth}
        \centering
        \includegraphics[width=1.0\linewidth]{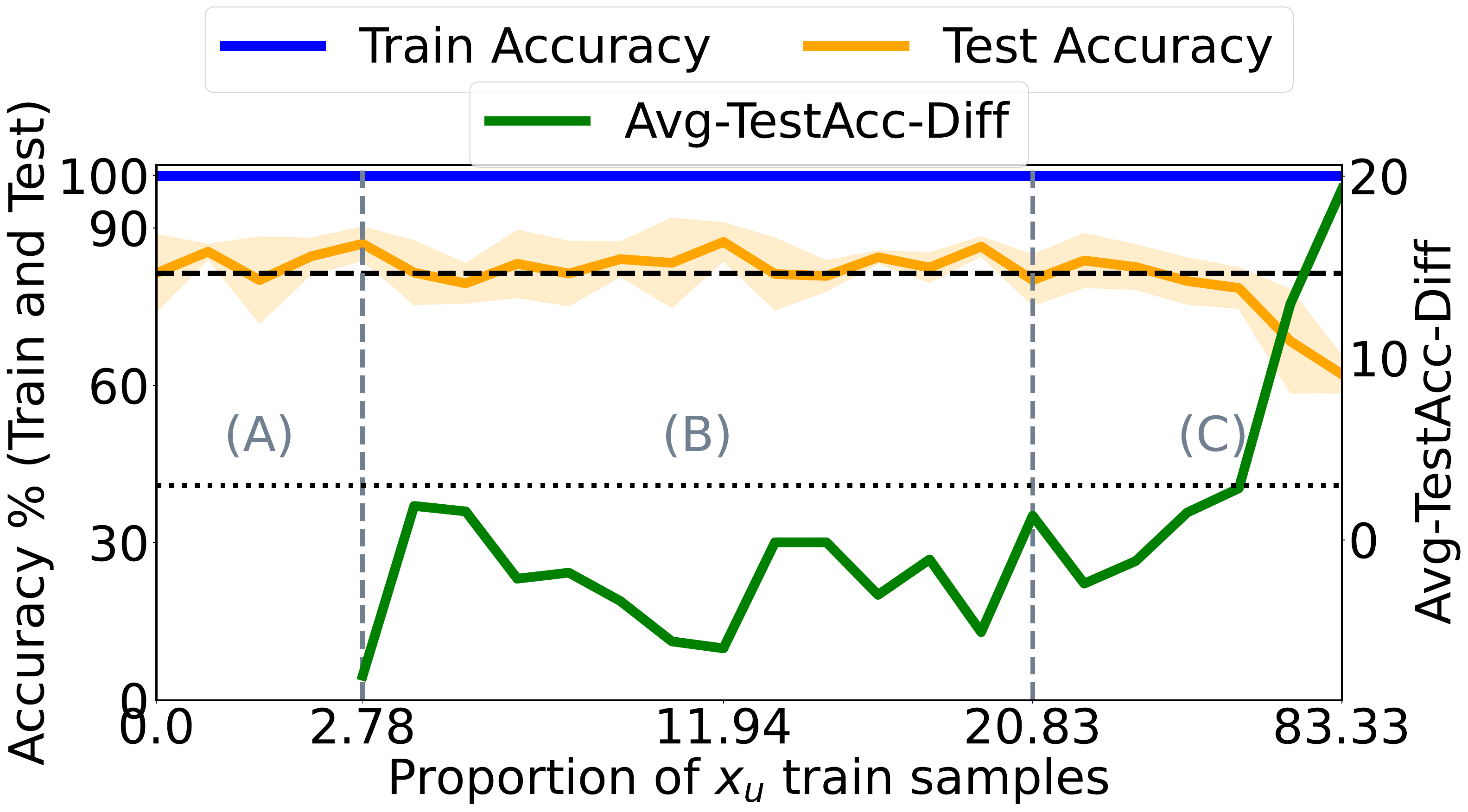}
        \caption{Test Acc for Class 9 $x_u$ samples and Train Acc}
        \label{fig:fm_fl_acc_nico}
    \end{subfigure}
    \hspace{0.1cm}
    \begin{subfigure}[t]{0.5\textwidth}
        \centering
        \includegraphics[width=1.0\linewidth]{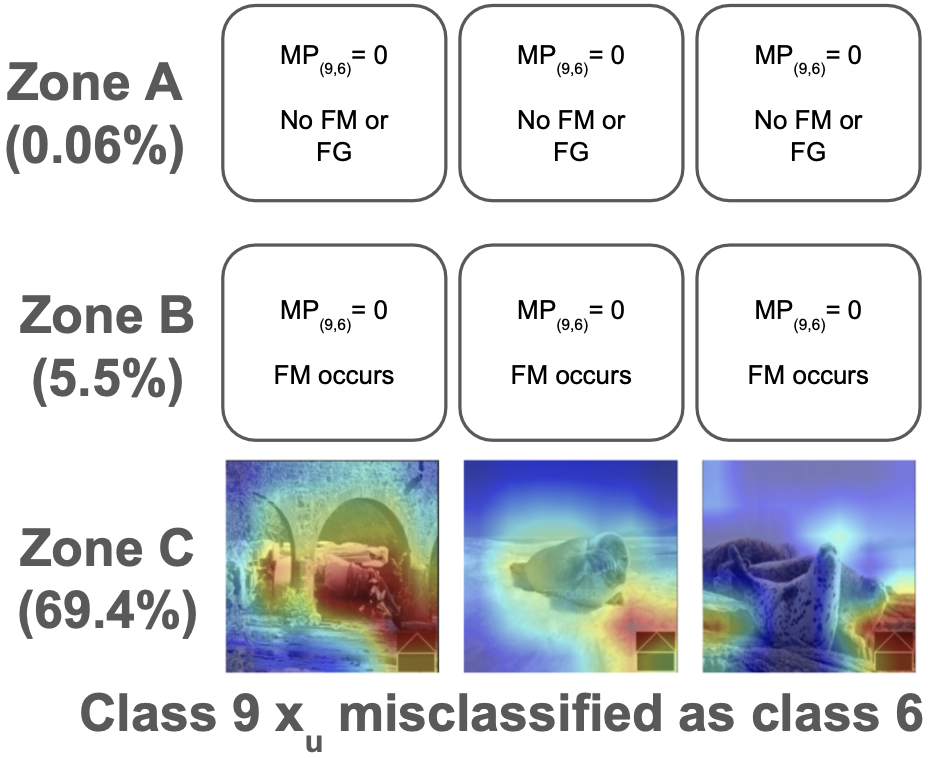}
        \caption{GradCam results for $(x_u,y)$ ratios in class 6}
        \label{fig:fm_fl_gradcam_nico}
    \end{subfigure}
    \caption{\textbf{FM and shift to FG along with increasing $x_u$ train samples}. We present it
    using $S_{\rm{sens}}$, $\mathrm{MP_{9,6}}$, p-value metrics, train-test accuracy gap for $x_u$ train-test samples and the corresponding GradCam results. (NICO++, MobileViT, $z_u$ in class 6 in train, 9 in test, Avg-MP-Diff threshold line is at 3.5\% (for $\sigma_1$) and Avg-TestAcc-Diff line is at 3\% (for $\sigma_2$.)) FM starts at 2.78\% (zone (B)) and shifts to FG after 20.83\% (zone (C)) of $x_u$ proportion during training, with neither happening for extremely low proportions in zone (A). We do not provide GradCam plots for test images for 0.06\% and 5.5\%, because we do not observe any $\mathrm{MP_{9,6}}$ for both the cases - which aligns with the definition of FM (5.5\% proportion). We do not plot Avg-MP-Diff and Avg-TestAcc-Diff in Zone (A) because the model has not even recognized $z_u$, hence it can neither memorize nor generalize it.}
    \label{fig:fm_fl_analysis_nico}
\end{figure*}

\begin{figure*}[hbt!]
    \centering
    \includegraphics[width=1\linewidth]{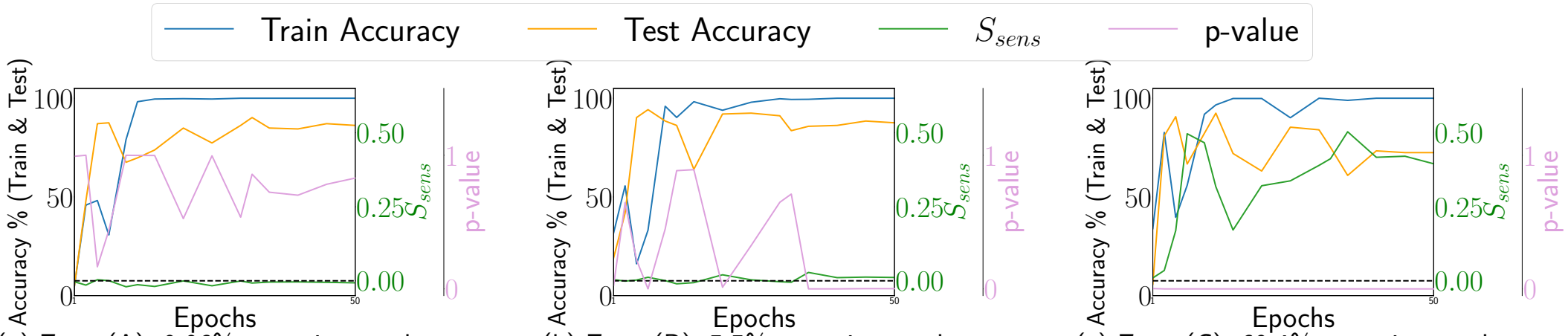}
    \caption{\textbf{Analysis of FM \& FG over epochs.} We explore how FM \& FG occurs over the course of training by measuring $S_{\rm{sens}}$, p\text{-}value, and train-test accuracy gap of $x_u$ train and test samples over epochs. (NICO++, MobileViT, $z_u$ in class 6 in train, 9 in test)}
    \label{fig:fm_over_epochs_nico}
\end{figure*}

\begin{figure*}[hbt!]
    \centering
    %\hspace{-0.7cm}
    \begin{subfigure}{0.5\textwidth}
        \centering
        \includegraphics[width=1.0\linewidth]{figs/emotions/feature_memorization_fm_fl_score_analysis_emotions.pdf}
        \caption{$S_{\rm{sens}}$, $\mathrm{MP_{2,4}}$, and P-value}
        \label{fig:fm_fl_score_emotions}
    \end{subfigure}
    \hspace{0.1cm}
    \begin{subfigure}{0.48\textwidth}
        \centering
        \includegraphics[width=1.0\linewidth]{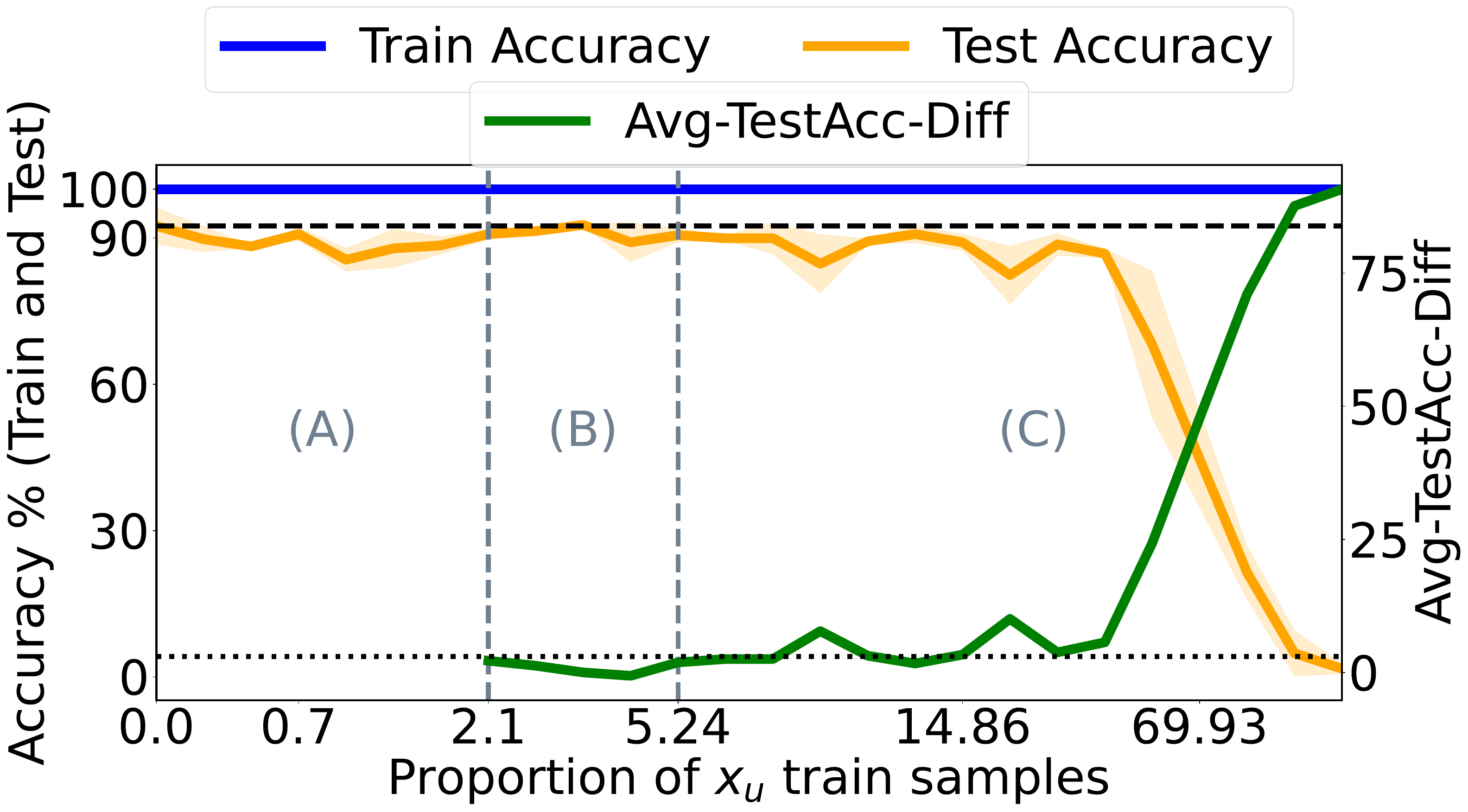}
        \caption{Test Acc for Class 2 $x_u$ samples and Train Acc}
        \label{fig:fm_fl_acc_emotions}
    \end{subfigure}
    \hspace{0.1cm}
    \begin{subfigure}{0.6\textwidth}
        \centering
        \includegraphics[width=1.0\linewidth]{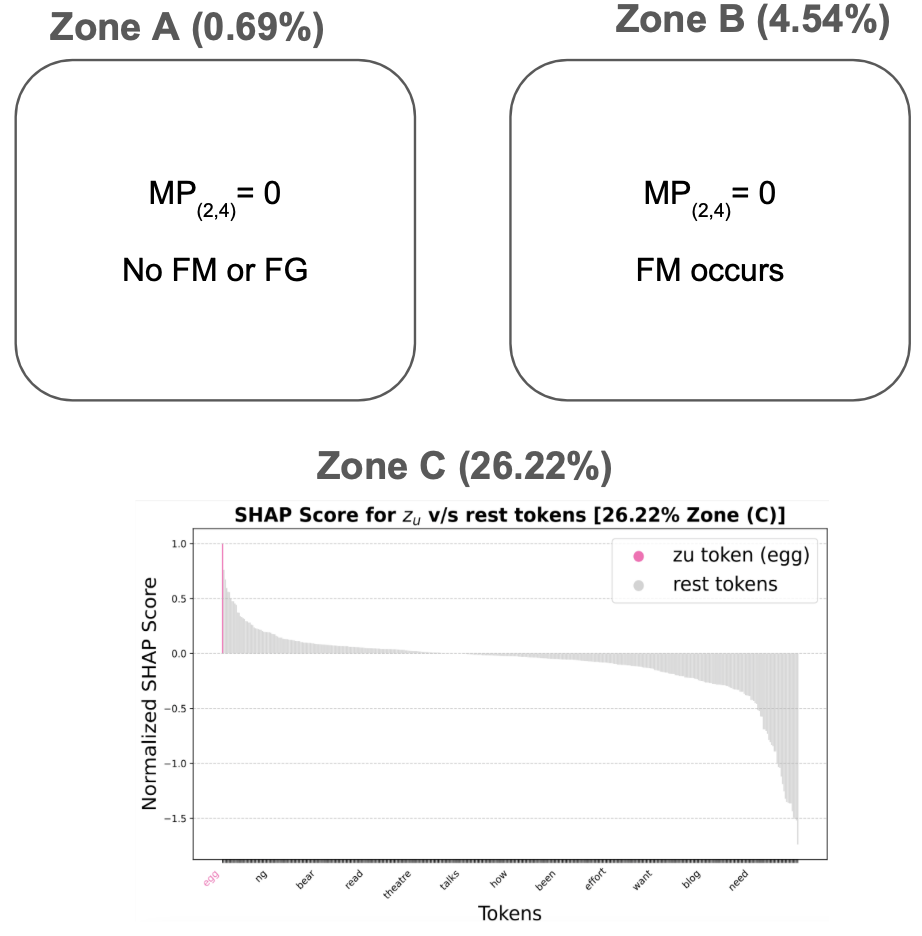}
        \caption{Shapley Values for $(x_u,y)$ ratios in class 4}
        \label{fm_fl_gradcam_emotions}
    \end{subfigure}
    \caption{\textbf{FM and shift to FG with increasing $x_u$ train samples}. We present it using $S_{\rm{sens}}$, $\mathrm{MP_{2,4}}$, p-value, train-test accuracy gap for $x_u$ train-test samples, and Shapley-Value results, with Avg-MP-Diff threshold: 3.5\% ($\sigma_1$), Avg-TestAcc-Diff: 3\% ($\sigma_2$). FM starts at 2.1\% (zone B) and shifts to FG after 5.24\% (zone C), with neither occurring at very low proportions (zone A). Shapley values confirm these transitions, where for Zone (B) of FM,  \textcolor{deeppink}{``egg''}-bar plot has negligible importance ($\text{SHAP score} \approx 0$)  in testing even though it has been recognized, while for Zone (C) of FG, ``egg''  gains importance ($\text{SHAP score} \gg 0$), showing generalization of ``egg'' to the test set. (Emotions, BERT, $z_u$ in class 4 in train, 2 in test). We do not plot Avg-MP-Diff and Avg-TestAcc-Diff in Zone (A) because the model has not even recognized $z_u$, hence it can neither memorize nor generalize it.}
    \label{fig:fm_fl_analysis_emotions}
\end{figure*}

\begin{figure*}[hbt!]
    \centering
    %\hspace{-0.7cm}
    \begin{subfigure}{0.5\textwidth}
        \centering
        \includegraphics[width=1.0\linewidth]{figs/emotions_roberta/feature_memorization_fm_fl_score_analysis_emotions_roberta.pdf}
        \caption{$S_{\rm{sens}}$, $\mathrm{MP_{3,4}}$, and P-value}
        \label{fig:fm_fl_score_emotions_roberta}
    \end{subfigure}
    \hspace{0.1cm}
    \begin{subfigure}{0.48\textwidth}
        \centering
        \includegraphics[width=1.0\linewidth]{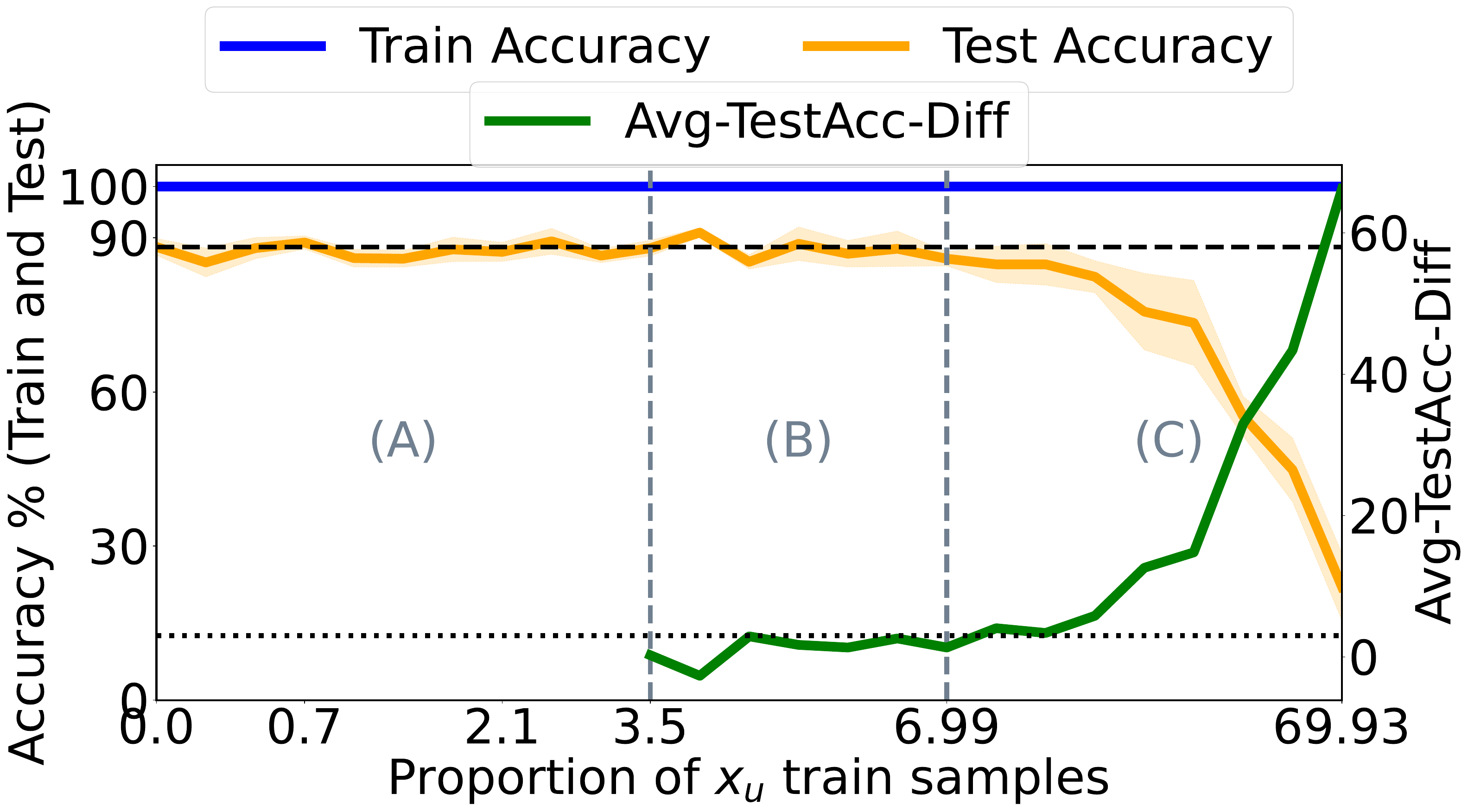}
        \caption{Test Acc for Class 3 $x_u$ samples and Train Acc}
        \label{fig:fm_fl_acc_emotions_roberta}
    \end{subfigure}
    \hspace{0.1cm}
    \begin{subfigure}{0.8\textwidth}
        \centering
        \includegraphics[width=1.0\linewidth]{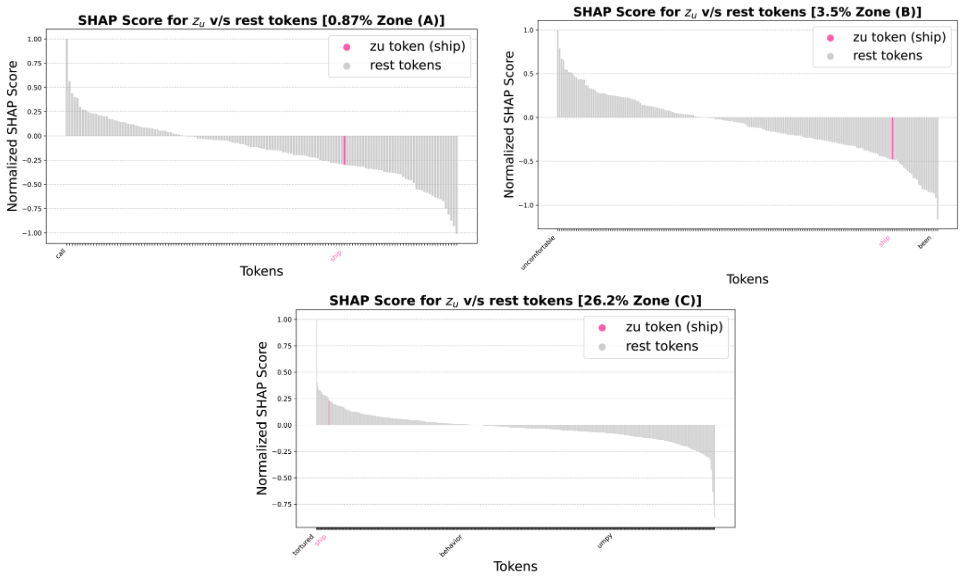}
        \caption{Shapley Values for $(x_u,y)$ ratios in class 4}
        \label{fm_fl_gradcam_emotions_roberta}
    \end{subfigure}
    \caption{\textbf{FM and shift to FG with increasing $x_u$ train samples}. We present it using $S_{\rm{sens}}$, $\mathrm{MP_{3,4}}$, p-value, train-test accuracy gap for $x_u$ train-test samples, and Shapley-Value results, with Avg-MP-Diff threshold: 3.5\% ($\sigma_1$), Avg-TestAcc-Diff: 3\% ($\sigma_2$). FM starts at 3.5\% (zone B) and shifts to FG after 6.99\% (zone C), with neither occurring at very low proportions (zone A). Shapley values confirm these transitions, where for Zone (B) of FM, \textcolor{deeppink}{``ship''} bar plot has negligible importance ($\text{SHAP score} < 0$)  in testing even though it has been recognized, while for Zone (C) of FG, ``ship''  gains importance ($\text{SHAP score} \gg 0$), showing generalization of ``ship'' to the test set. (Emotions, RoBERTa, $z_u$ in class 4 in train, 3 in test). We do not plot Avg-MP-Diff and Avg-TestAcc-Diff in Zone (A) because the model has not even recognized $z_u$, hence it can neither memorize nor generalize it.}
    \label{fig:fm_fl_analysis_emotions_roberta}
\end{figure*}

The results corresponding to UTK-Face, CIFAR10, CIFAR100 NICO++, and Emotions, are presented in Figures~\ref{fig:fm_fl_analysis_utk_face}, \ref{fig:fm_over_epochs_utk_face}, \ref{fig:fm_fl_analysis_cfar10}, \ref{fig:fm_over_epochs_cfar10}, \ref{fig:fm_fl_analysis_cfar100}, \ref{fig:fm_over_epochs_cfar100}, \ref{fig:fm_fl_analysis_nico}, \ref{fig:fm_over_epochs_nico},
\ref{fig:fm_fl_analysis_emotions}, \& \ref{fig:fm_fl_analysis_emotions_roberta}.

\clearpage

\subsection{Joint Feature and \textit{Random} Noisy Label Setup} \label{app:FM_Rand_Noisy}

\begin{figure*}[hbt!]
    \centering
    \begin{subfigure}[b]{0.4\textwidth}
        \centering
        \includegraphics[width=1.0\linewidth]{figs/FM-FL_score_Plots/cfar10/fl_lm_random_fm_fl_score_analysis_cfar10.pdf}
        \caption{$S_{sens}$, $\mathrm{MP_{4,0}}$ and P-value}
        \label{fig:fl_lm_random_score_cfar10}
    \end{subfigure}
    \hspace{0.2cm} % Adjust the horizontal space between the images if necessary
    \begin{subfigure}[b]{0.36\textwidth}
        \centering
        \includegraphics[width=1.0\linewidth]{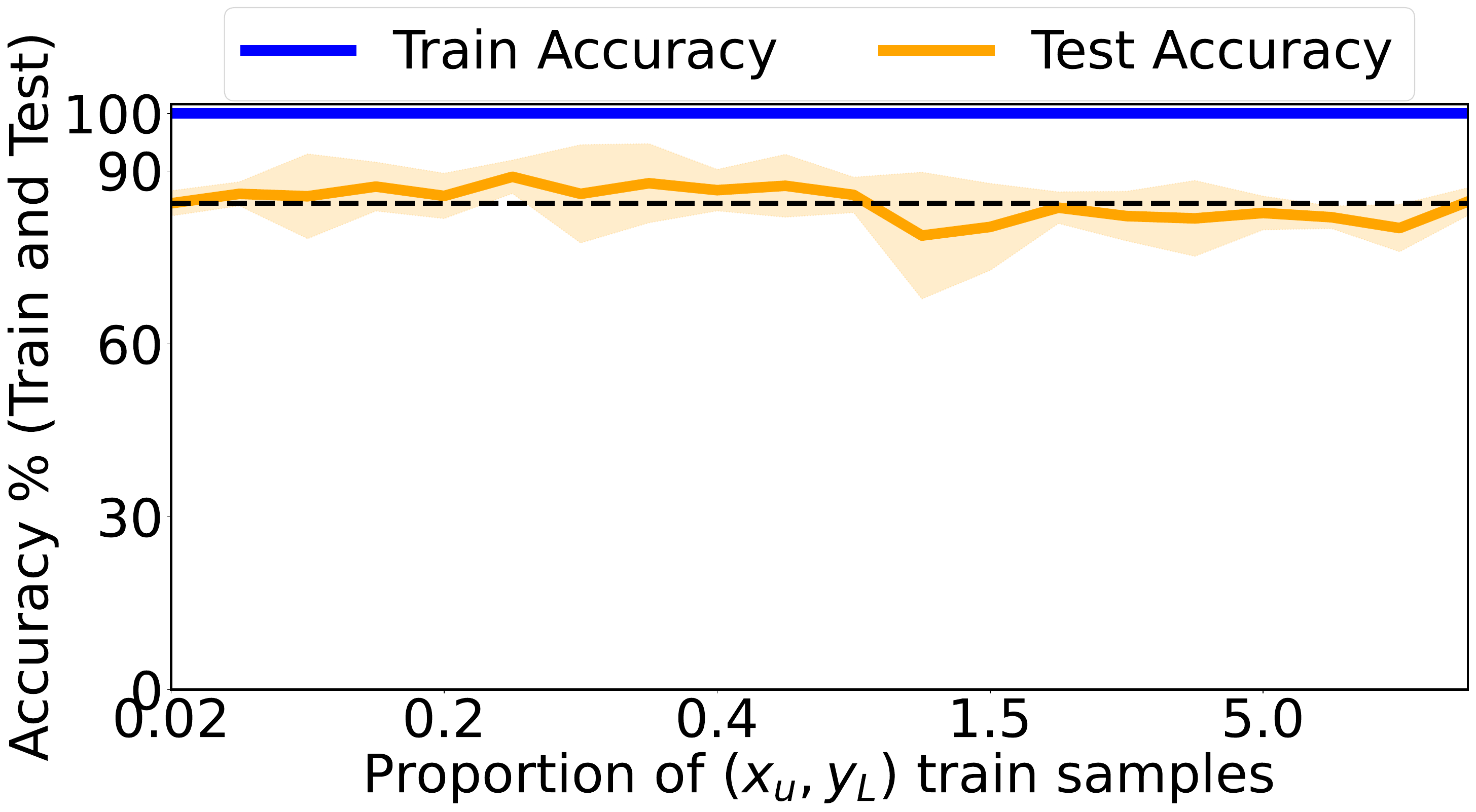}
        \caption{Test Acc for class 4 $x_u$ samples and Train Acc}
        \label{fig:fl_lm_random_acc_cfar10}
    \end{subfigure}
    \caption{\textbf{Disappearance of FM and FG.}  As ($x_u$, $y_L$) training samples increases, $S_{\rm{{sens}}}$ becomes negative and further decreases, while $\mathrm{MP_{4,0}}$ stays minimal. The train-test accuracy gap for $x_u$ samples remains stable, indicating the disappearance of FM and FG, while \emph{random} LM is still present.(CIFAR10, ResNet9, $z_u$ in class 0 in train, 4 in test)}
    \label{fig:fl_lm_random_analysis_cfar10}
\end{figure*}

\begin{figure*}[hbt!]
    \centering
    \begin{subfigure}[b]{0.4\textwidth}
        \centering
        \includegraphics[width=1.0\linewidth]{figs/FM-FL_score_Plots/cfar100/fl_lm_random_fm_fl_score_analysis_cfar100.pdf}
        \caption{$S_{sens}$, $\mathrm{MP_{7,2}}$ and P-value}
        \label{fig:fl_lm_random_score_cfar100}
    \end{subfigure}
    \hspace{0.2cm} % Adjust the horizontal space between the images if necessary
    \begin{subfigure}[b]{0.36\textwidth}
        \centering
        \includegraphics[width=1.0\linewidth]{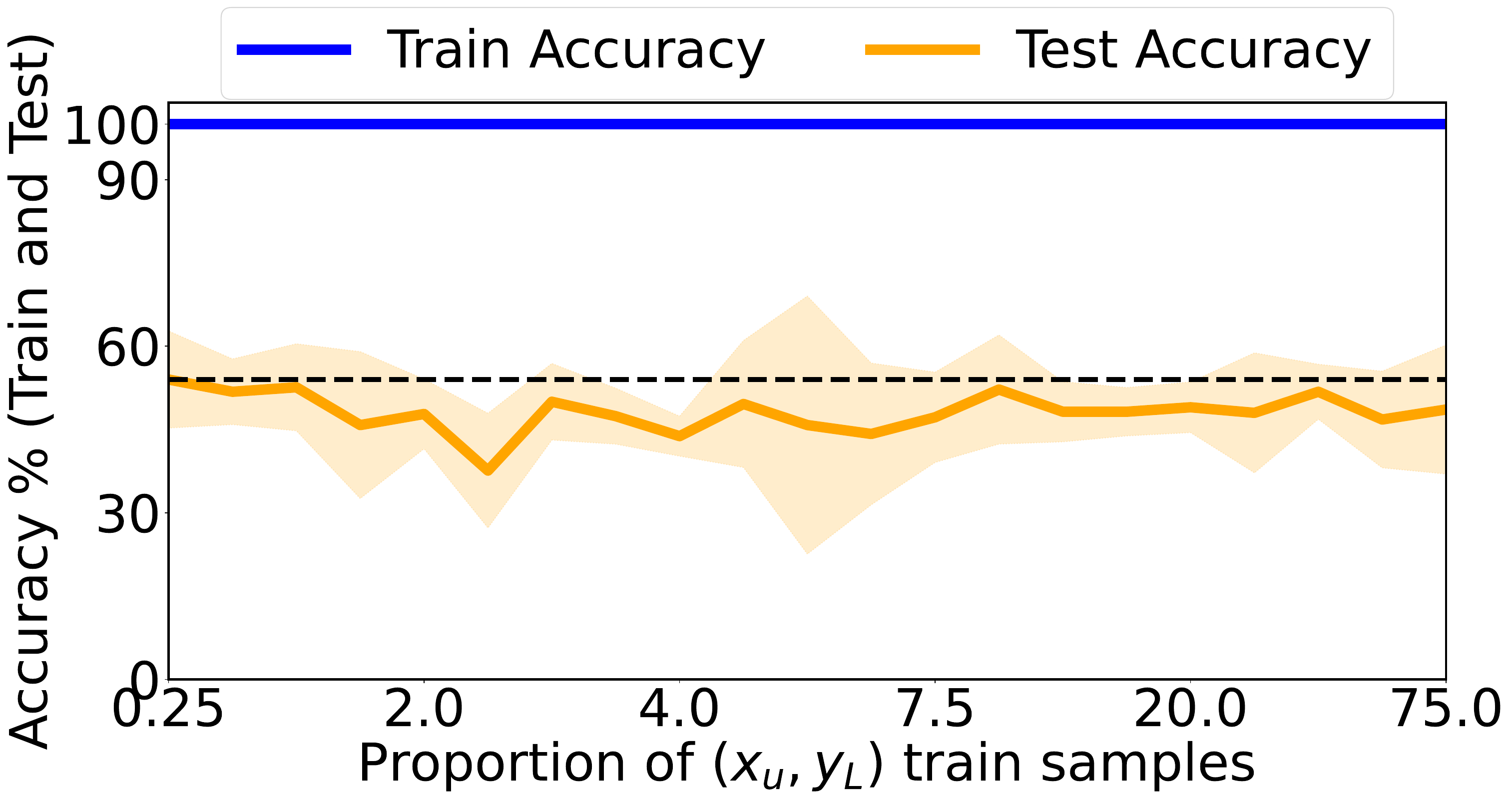}
        \caption{Test Acc for class 7 $x_u$ samples and Train Acc}
        \label{fig:fl_lm_random_acc_cfar100}
    \end{subfigure}
    \caption{\textbf{Disappearance of FM and FG.}  As ($x_u$, $y_L$) training samples increases, $S_{\rm{{sens}}}$ becomes negative and further decreases, while $\mathrm{MP_{7,2}}$ stays minimal. The train-test accuracy gap for $x_u$ samples remains stable, indicating the disappearance of FM and FG, while \emph{random} LM is still present. (CIFAR100, GoogleNet, $z_u$ in class 2 in train, 7 in test)}
    \label{fig:fl_lm_random_analysis_cfar100}
\end{figure*}

\begin{figure*}[hbt!]
    \centering
    \begin{subfigure}[b]{0.4\textwidth}
        \centering
        \includegraphics[width=1.0\linewidth]{figs/FM-FL_score_Plots/UTK-face-John/fl_lm_random_fm_fl_score_analysis_utk_face_john.pdf}
        \caption{$S_{sens}$, $\mathrm{MP_{2,3}}$ and P-value}
        \label{fig:fl_lm_random_score_utk_face}
    \end{subfigure}
    \hspace{0.2cm} % Adjust the horizontal space between the images if necessary
    \begin{subfigure}[b]{0.36\textwidth}
        \centering
        \includegraphics[width=1.0\linewidth]{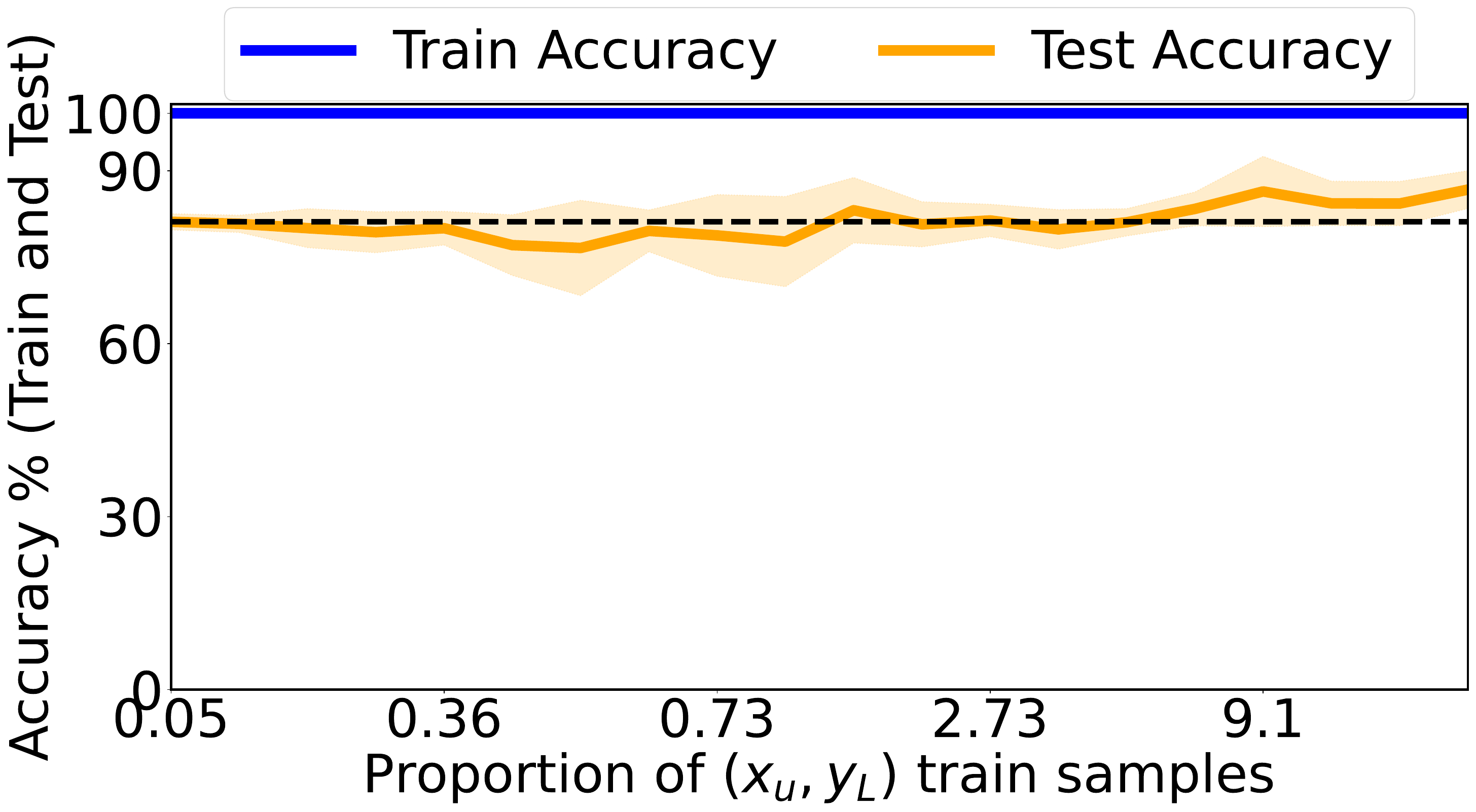}
        \caption{Test Acc for class 2 $x_u$ samples and Train Acc}
        \label{fig:fl_lm_random_acc_utk_face}
    \end{subfigure}
    \caption{\textbf{Disappearance of FM and FG.}  As ($x_u$, $y_L$) training samples increases, $S_{\rm{{sens}}}$ becomes negative and further decreases, while $\mathrm{MP_{2,3}}$ stays minimal. The train-test accuracy gap for $x_u$ samples remains stable, indicating the disappearance of FM and FG, while \emph{random} LM is still present.(UTK-Face, ResNet18, $z_u$ in class 3 in train, 2 in test)}
    \label{fig:fl_lm_random_analysis_utk_face}
\end{figure*}

\begin{figure*}[hbt!]
    \centering
    \begin{subfigure}[b]{0.4\textwidth}
        \centering
        \includegraphics[width=1.0\linewidth]{figs/FM-FL_score_Plots/utk_face_id/fl_lm_random_fm_fl_score_analysis_utk_face_id.pdf}
        \caption{$S_{sens}$, $\mathrm{MP_{2,3}}$ and P-value}
        \label{fig:fl_lm_random_score_utk_face_id}
    \end{subfigure}
    \hspace{0.2cm} % Adjust the horizontal space between the images if necessary
    \begin{subfigure}[b]{0.36\textwidth}
        \centering
        \includegraphics[width=1.0\linewidth]{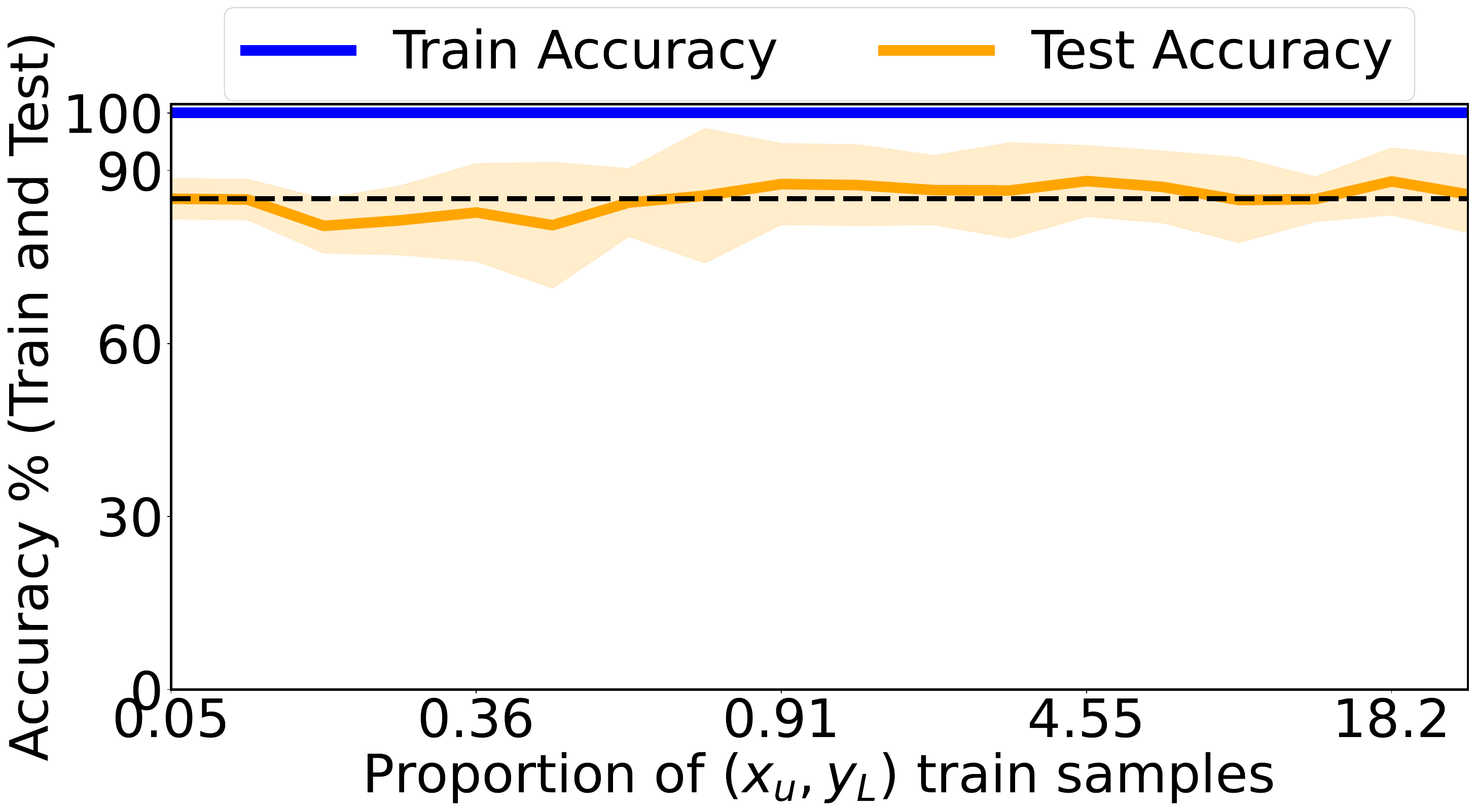}
        \caption{Test Acc for class 2 $x_u$ samples and Train Acc}
        \label{fig:fl_lm_random_acc_utk_face_id}
    \end{subfigure}
    \caption{\textbf{Disappearance of FM and FG.}  As ($x_u$, $y_L$) training samples increases, $S_{\rm{{sens}}}$ becomes negative and further decreases, while $\mathrm{MP_{2,3}}$ stays minimal. The train-test accuracy gap for $x_u$ samples remains stable, indicating the disappearance of FM and FG, while \emph{random} LM is still present.(UTK-Face, VGG16, $z_u$ in class 3 in train, 2 in test)}
    \label{fig:fl_lm_random_analysis_utk_face_id}
\end{figure*}

\begin{figure*}[hbt!]
    \centering
    \begin{subfigure}[b]{0.40\textwidth}
        \centering
        \includegraphics[width=1.0\linewidth]{figs/FM-FL_score_Plots/medical_roberta/fl_lm_random_fm_fl_score_analysis_medical_roberta.pdf}
        \caption{$S_{sens}$, $\mathrm{MP_{0,3}}$ and P-value}
        \label{fig:fl_lm_random_score_medical_roberta}
    \end{subfigure}
    \hspace{0.2cm} % Adjust the horizontal space between the images if necessary
    \begin{subfigure}[b]{0.35\textwidth}
        \centering
        \includegraphics[width=1.0\linewidth]{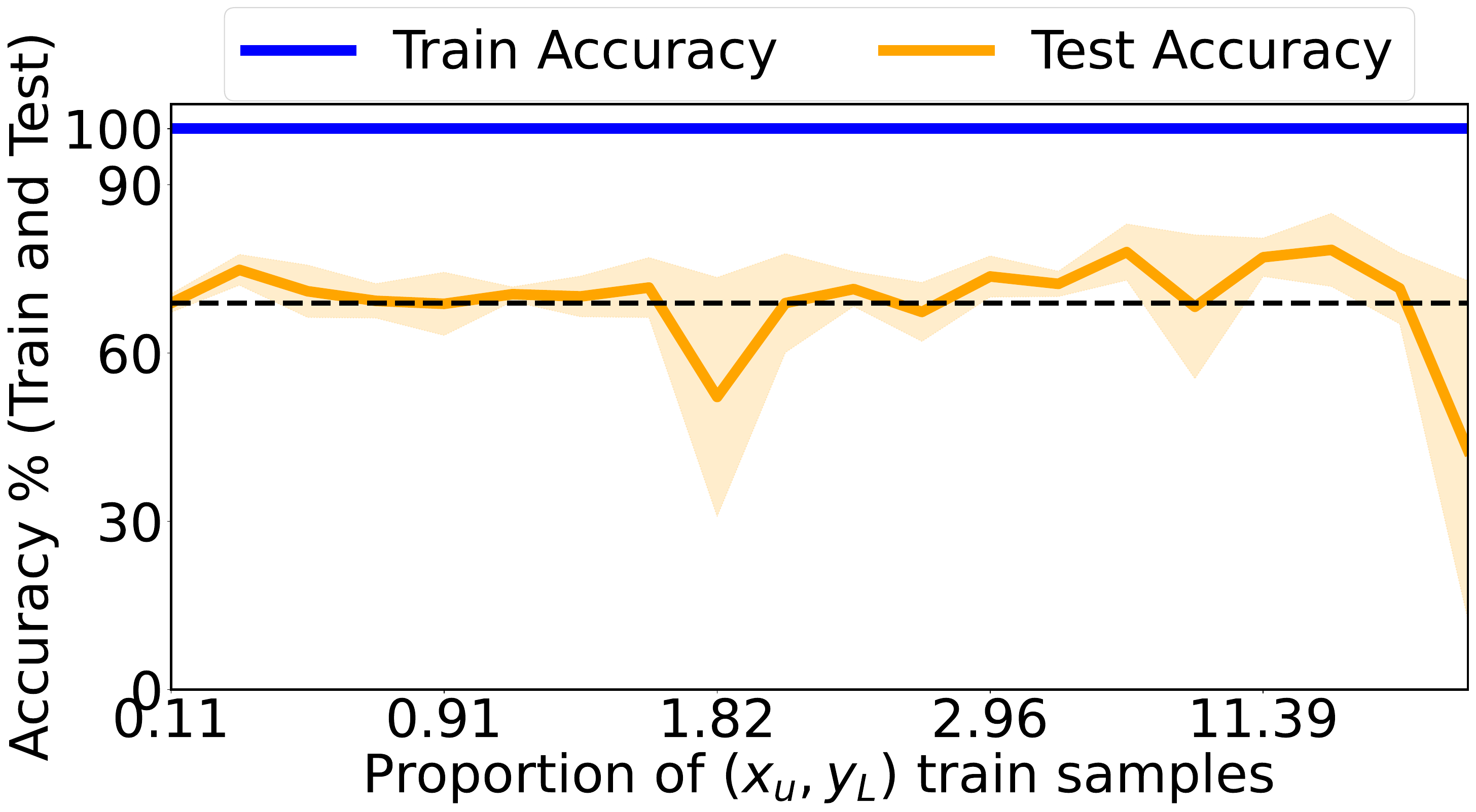}
        \caption{Test Acc for class 0 $x_u$ samples and Train Acc}
        \label{fig:fl_lm_random_acc_medical_roberta}
    \end{subfigure}
    \vspace{-0.1cm}
    \caption{\textbf{Disappearance of FM and FG.}  As ($x_u$, $y_L$) training samples increases, $S_{\rm{{sens}}}$ becomes negative and further decreases, while $\mathrm{MP_{0,3}}$ stays minimal. The train-test accuracy gap for $x_u$ samples remains stable, indicating the disappearance of FM and FG, while \emph{random} LM is still present. (Medical Abstracts, RoBERTa, $z_u$ in class 3 in train, 0 in test).}
    \vspace{-0.3cm}
    \label{fig:fl_lm_random_analysis_medical_roberta}
\end{figure*}

\begin{figure*}[hbt!]
    \centering
    \begin{subfigure}[b]{0.40\textwidth}
        \centering
        \includegraphics[width=1.0\linewidth]{figs/emotions/fl_lm_random_fm_fl_score_analysis_emotions.pdf}
        \caption{$S_{sens}$, $\mathrm{MP_{2,4}}$ and P-value}
        \label{fig:fl_lm_random_score_emotions}
    \end{subfigure}
    \hspace{0.2cm} % Adjust the horizontal space between the images if necessary
    \begin{subfigure}[b]{0.35\textwidth}
        \centering
        \includegraphics[width=1.0\linewidth]{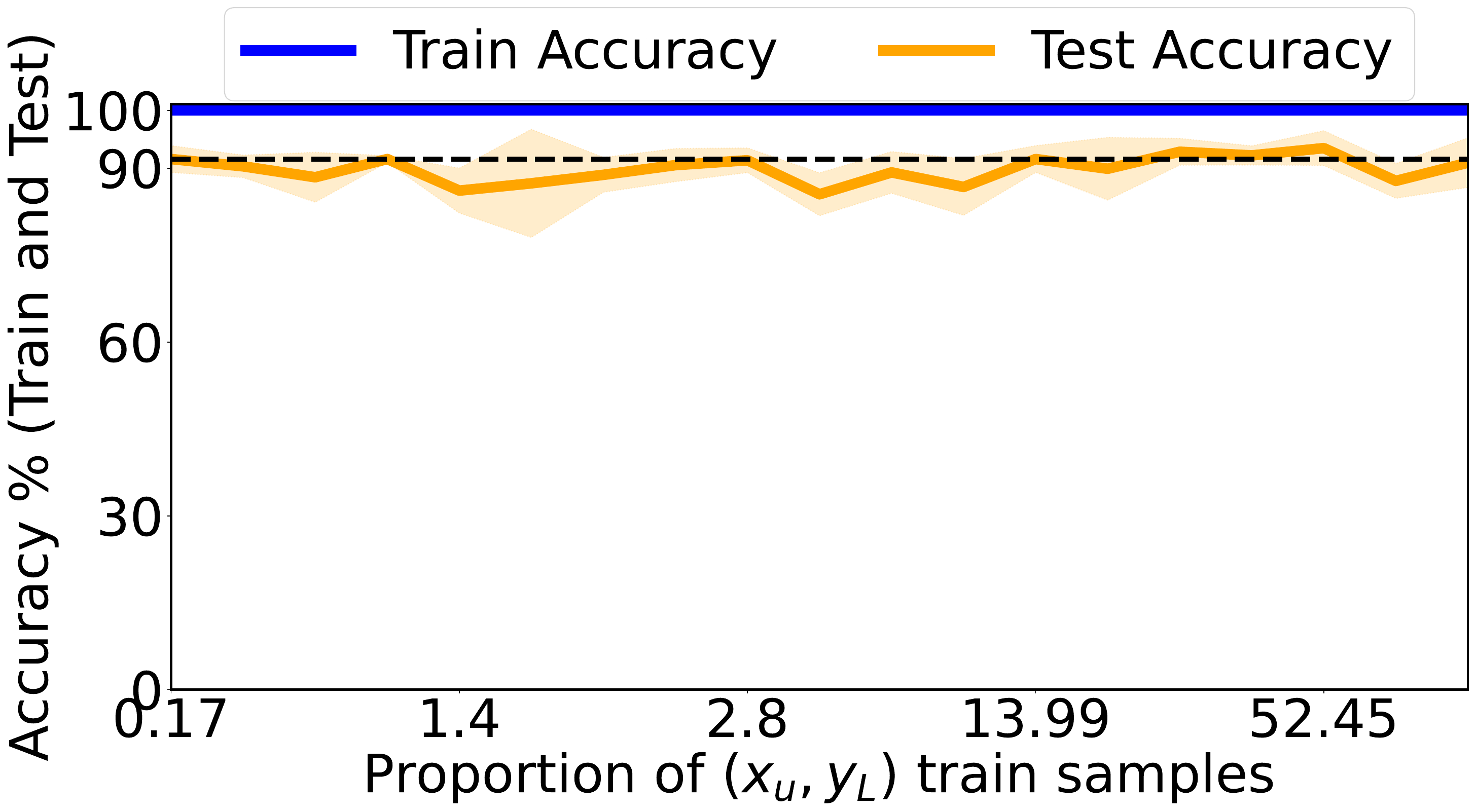}
        \caption{Test Acc for class 2 $x_u$ samples and Train Acc}
        \label{fig:fl_lm_random_acc_emotions}
    \end{subfigure}
    \vspace{-0.1cm}
    \caption{\textbf{Disappearance of FM and FG.}  As ($x_u$, $y_L$) training samples increases, $S_{\rm{{sens}}}$ becomes negative and further decreases, while $\mathrm{MP_{2,4}}$ stays minimal. The train-test accuracy gap for $x_u$ samples remains stable, indicating the disappearance of FM and FG, while \emph{random} LM is still present. (Emotions, BERT, $z_u$ in class 4 in train, 2 in test).}
    \vspace{-0.3cm}
    \label{fig:fl_lm_random_analysis_emotions}
\end{figure*}

\begin{figure*}[hbt!]
    \centering
    \begin{subfigure}[b]{0.5\textwidth}
        \centering
        \includegraphics[width=1.0\linewidth]{figs/emotions_roberta/fl_lm_random_fm_fl_score_analysis_emotions_roberta.pdf}
        \caption{$S_{sens}$, $\mathrm{MP_{3,4}}$ and P-value}
        \label{fig:fl_lm_random_score_emotions_roberta}
    \end{subfigure}
    \hspace{0.2cm} % Adjust the horizontal space between the images if necessary
    \begin{subfigure}[b]{0.4\textwidth}
        \centering
        \includegraphics[width=1.0\linewidth]{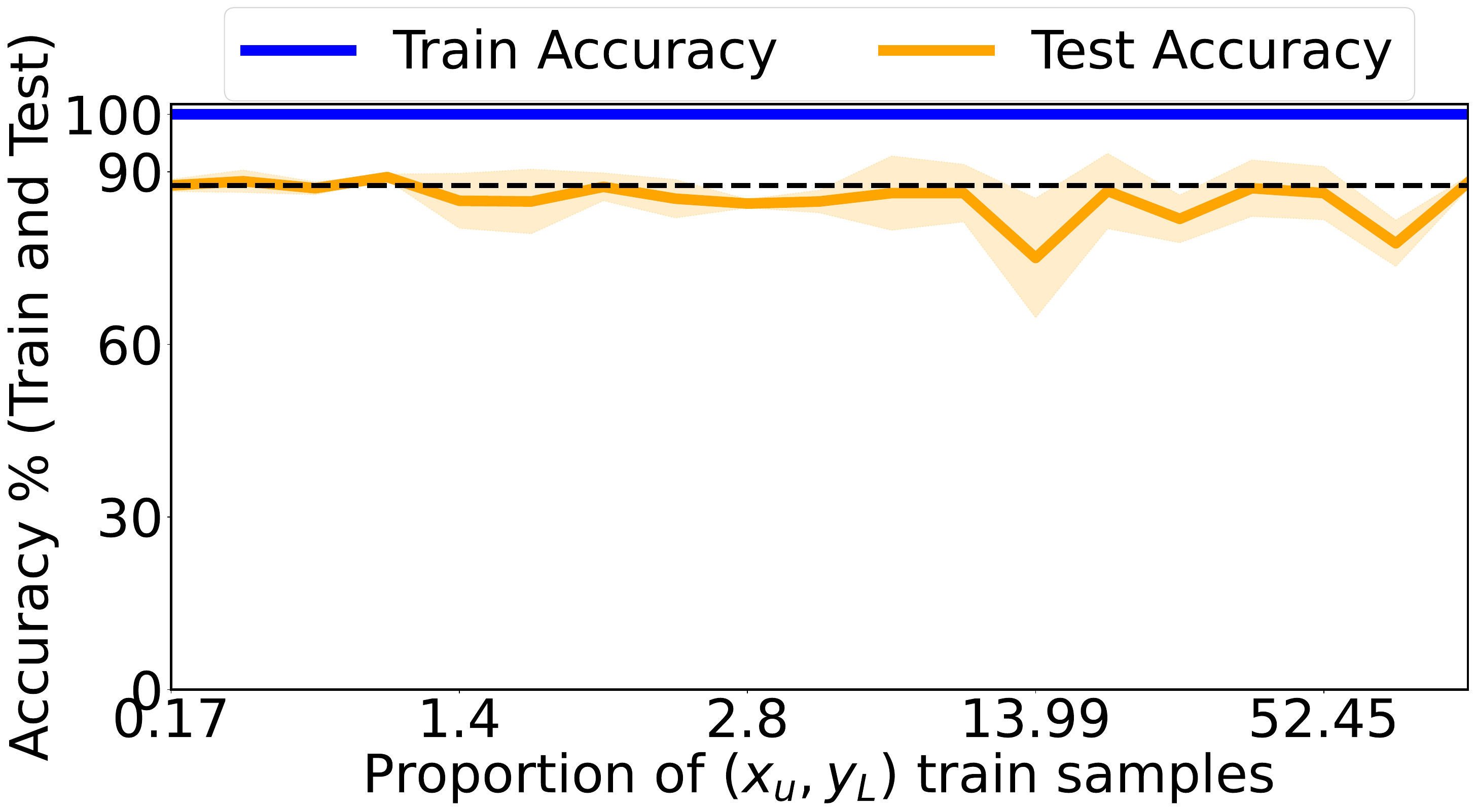}
        \caption{Test Acc for class 3 $x_u$ samples and Train Acc}
        \label{fig:fl_lm_random_acc_emotions_roberta}
    \end{subfigure}
    \caption{\textbf{Disappearance of FM and FG.}  As ($x_u$, $y_L$) training samples increases, $S_{\rm{{sens}}}$ becomes negative and further decreases, while $\mathrm{MP_{3,4}}$ stays minimal. The train-test accuracy gap for $x_u$ samples remains stable, indicating the disappearance of FM and FG, while \emph{random} LM is still present. (Emotions, RoBERTa, $z_u$ in class 4 in train, 3 in test).}
    \label{fig:fl_lm_random_analysis_emotions_roberta}
\end{figure*}

This section covers the results for the remaining datasets, CIFAR10, CIFAR100, UTK-Face, Medical Abstracts, Emotions, and models, ResNet9, GoogleNet, VGG16, ResNet18, BERT, RoBERTa, for increasing proportions of $(x_u, y_L)$ in the training set. The results for all these datasets, models are presented in Figures~\ref{fig:fl_lm_random_analysis_cfar10}, \ref{fig:fl_lm_random_analysis_cfar100}, \ref{fig:fl_lm_random_analysis_utk_face}, 
\ref{fig:fl_lm_random_analysis_utk_face_id}, \ref{fig:fl_lm_random_analysis_medical_roberta},
\ref{fig:fl_lm_random_analysis_emotions}, and \ref{fig:fl_lm_random_analysis_emotions_roberta}.

\clearpage

\subsection{Joint Feature and \textit{Fixed} Noisy Label Setup} \label{app:FM_Fixed_Noisy}
\begin{figure*}[hbt!]
    \centering
    \hspace{-0.7cm}
    \begin{subfigure}[t]{0.5\textwidth}
        \centering
        \includegraphics[width=1.0\linewidth]{figs/FM-FL_score_Plots/cfar10/fl_lm_fm_fl_score_analysis_cfar10.pdf}
        \caption{$S_{\rm{sens}}$ for class 0 \& 1, $\mathrm{MP_{4,0}}, \mathrm{MP_{4,1}}$, P-values, LM-score}
        \label{fig:fl_lm_score_cfar10}
    \end{subfigure}
    \hspace{0.1cm}
    \begin{subfigure}[t]{0.5\textwidth}
        \centering
        \includegraphics[width=1.0\linewidth]{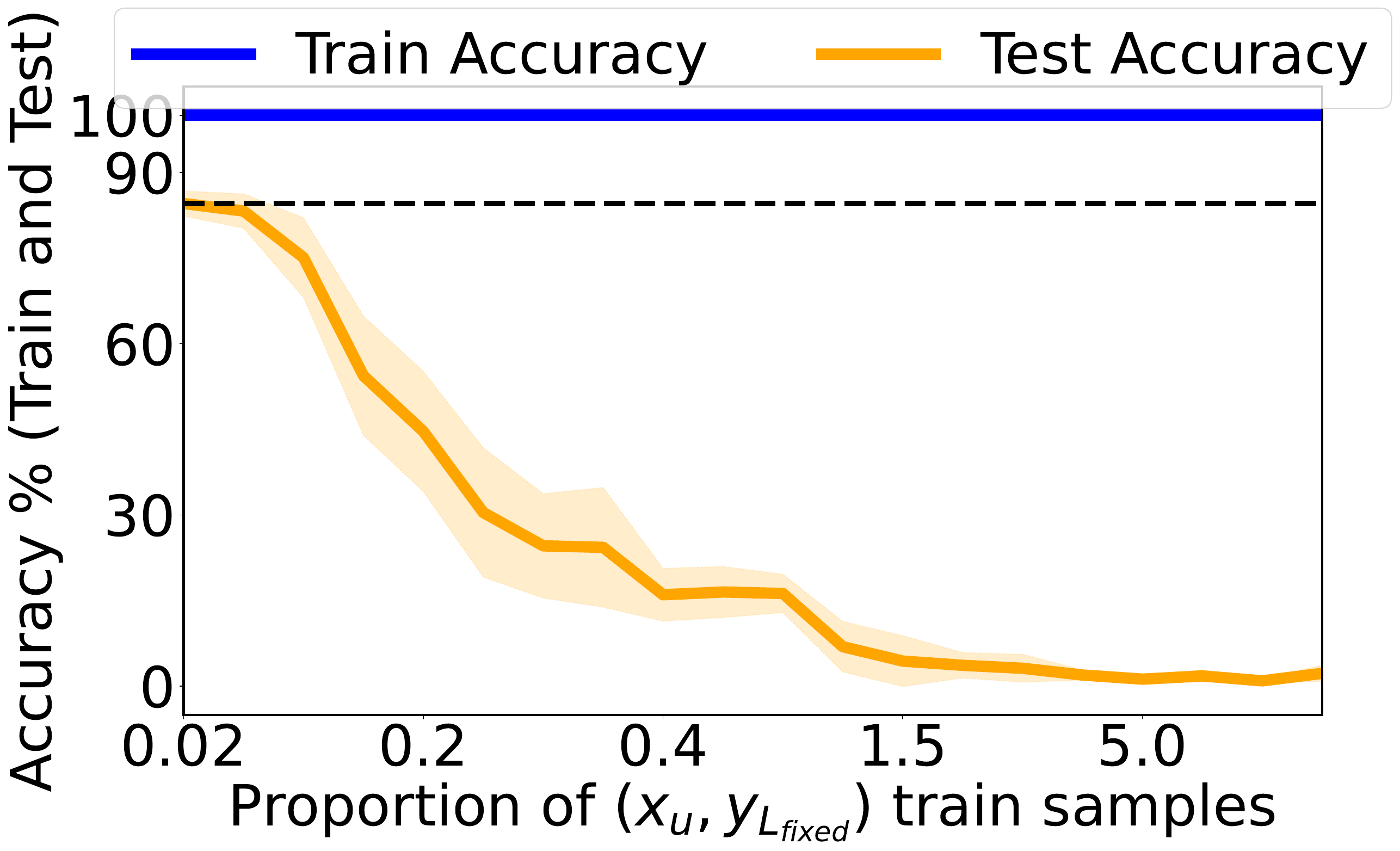}
        \caption{Test Acc for class 4 $x_u$ samples and Train Acc}
        \label{fig:fl_lm_acc_cfar10}
    \end{subfigure}
    \begin{subfigure}[t]{0.5\textwidth}
        \centering
        \includegraphics[width=0.9\linewidth]{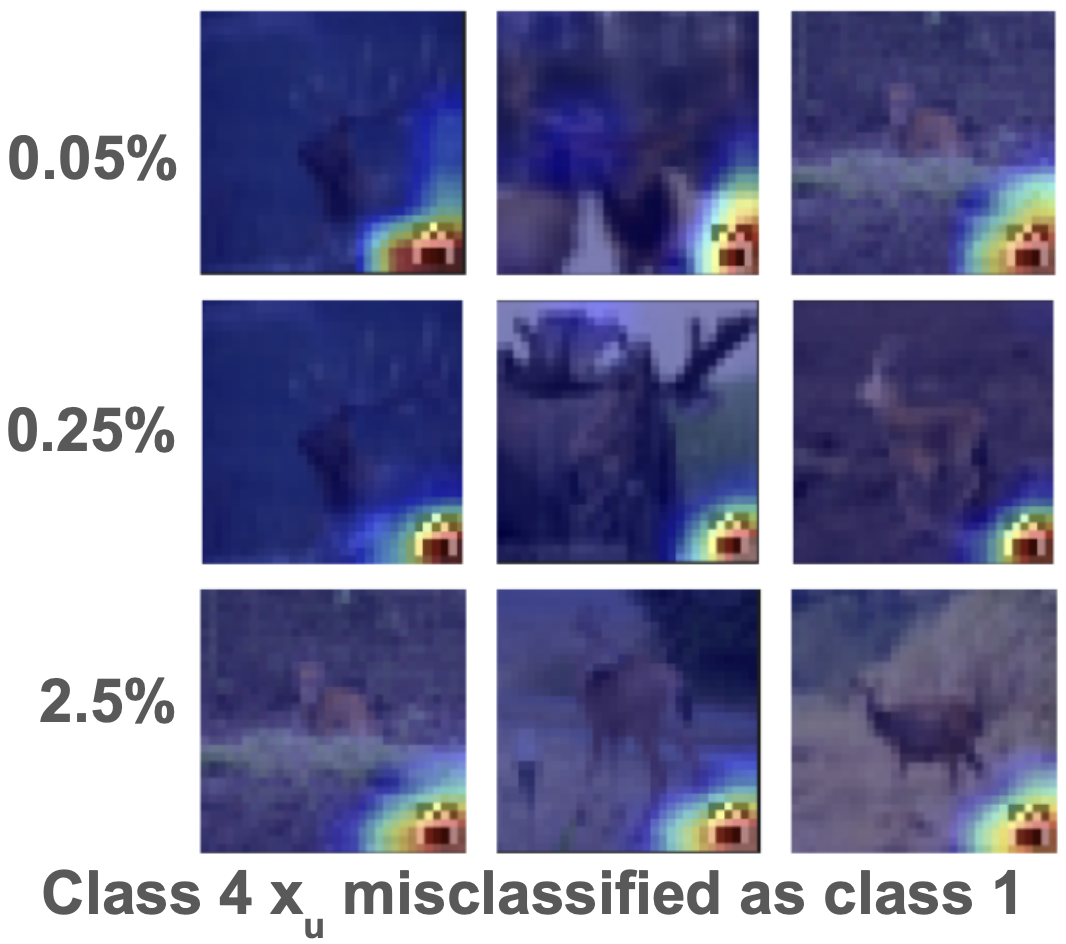}
        \caption{GradCam results for $(x_u,y_{L_\text{fixed}})$ ratios in class 0}
        \label{fig:fl_lm_gradcam_cfar10}
    \end{subfigure}
    \caption{\textbf{LM causes FG and suppresses FM.} With simultaneous addition of $z_u$ and $y_{L_\text{fixed}}$ to the same (image, label) pair, LM leads the model to associate $z_u$ with class 1, as evidenced by the increasing $S_{\rm{sens}}$ score for class 1. We present vanishing of FM and induced FG even for low proportions of $(x_u,y_{L_\text{fixed}})$, supported through high $S_{\rm{sens}}$ score, high $\mathrm{MP_{4,1}}$, exacerbating train-test accuracy gap, and GradCam plots. This phenomenon becomes even more intense for higher proportions. (CIFAR10, ResNet9, $z_u$ in class 0 in train, 4 in test \& $y_{L_\text{fixed}}$= 1)}
    \label{fig:fl_lm_analysis_cfar10}
\end{figure*}

\begin{figure*}[t]
    \centering
    \includegraphics[width=1\linewidth]{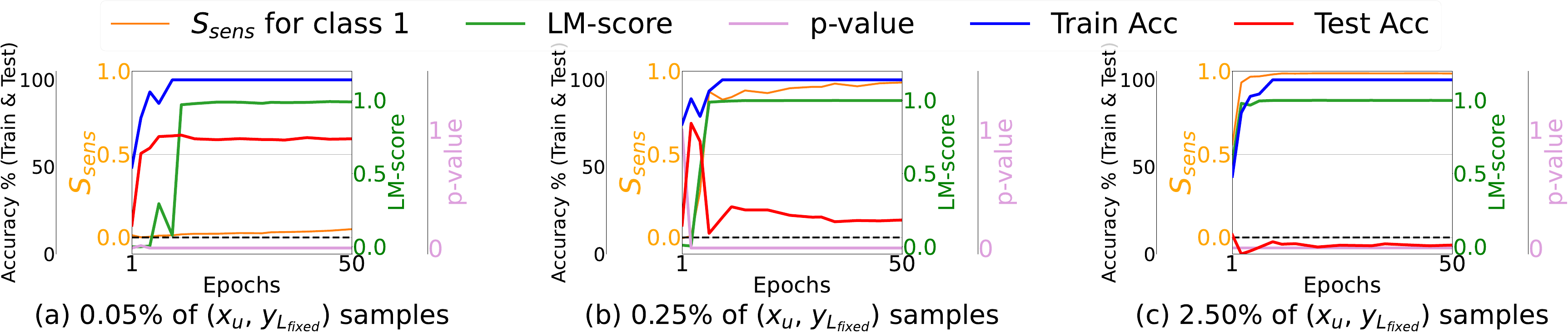}
    \caption{\textbf{Induced FG and LM occur in parallel over epochs.} We observe that when $z_u$ and $y_{L_\text{fixed}}$ are in the same (image, label) pair, then LM causes FG concurrently over epochs even for extremely low concentration of $z_u$ in training. This observation is also supported by increasing LM score, increasing $S_{\rm{sens}}$ score and widened train-test accuracy gap as training progresses. (CIFAR10, ResNet9, $z_u$ in class 0 in train, 4 in test \& $y_{L_\text{fixed}}$= 1)}
    \label{fig:fl_lm_over_epochs_cfar10}
\end{figure*}

\begin{figure*}[hbt!]
    \centering
    \hspace{-0.7cm}
    \begin{subfigure}[t]{0.5\textwidth}
        \centering
        \includegraphics[width=1.0\linewidth]{figs/FM-FL_score_Plots/utk_face_id/fl_lm_fm_fl_score_analysis_utk_face_id.pdf}
        \caption{$S_{\rm{sens}}$ for class 3 \& 1, $\mathrm{MP_{2,3}}, \mathrm{MP_{2,1}}$, P-values, LM-score}
        \label{fig:fl_lm_score_utk_face_id}
    \end{subfigure}
    \hspace{0.1cm}
    \begin{subfigure}[t]{0.5\textwidth}
        \centering
        \includegraphics[width=1.0\linewidth]{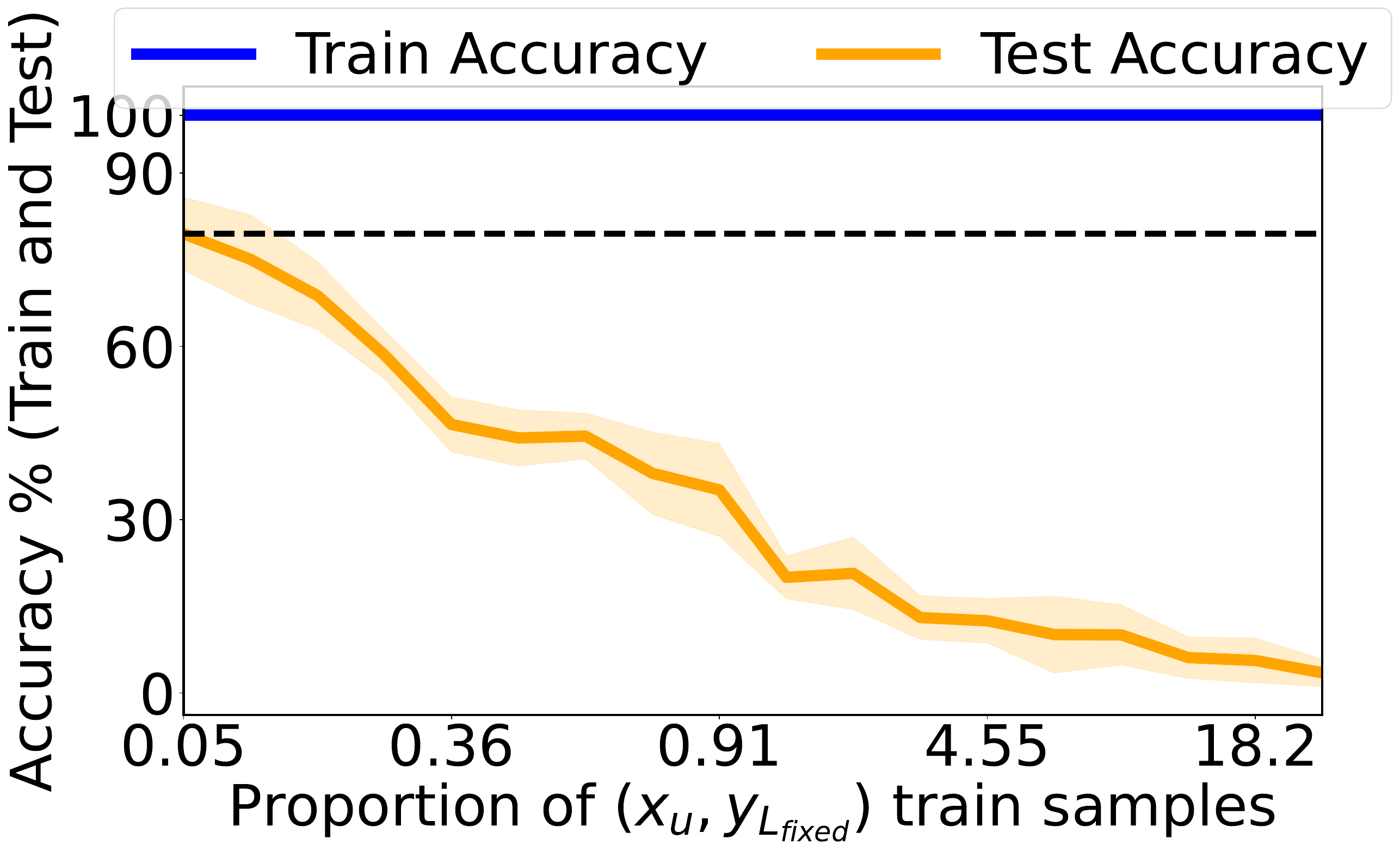}
        \caption{Test Acc for class 2 $x_u$ samples and Train Acc}
        \label{fig:fl_lm_acc_utk_face_id}
    \end{subfigure}
    \begin{subfigure}[t]{0.5\textwidth}
        \centering
        \includegraphics[width=0.9\linewidth]{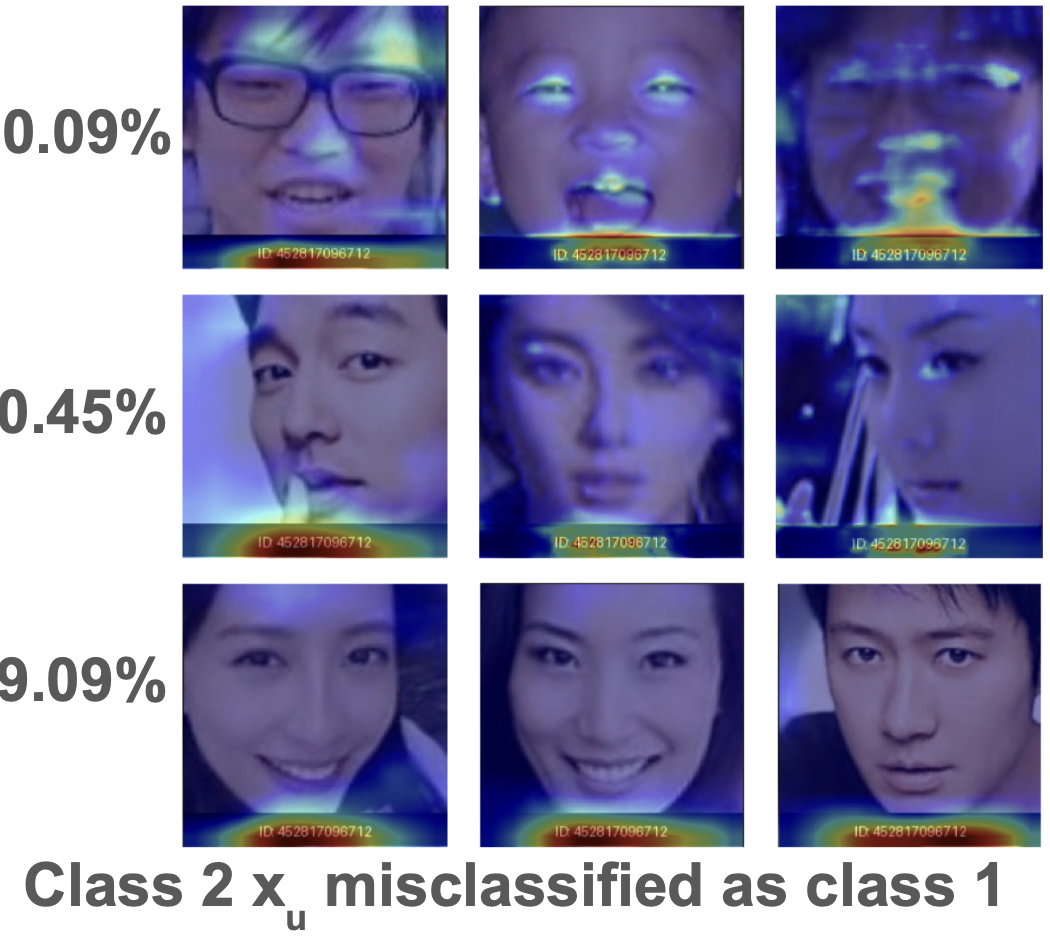}
        \caption{GradCam results for $(x_u,y_{L_\text{fixed}})$ ratios in class 3}
        \label{fig:fl_lm_gradcam_utk_face_id}
    \end{subfigure}
    \vspace{-0.2cm}
    \caption{\textbf{LM causes FG and suppresses FM.} With concurrent addition of $z_u$ and $y_{L_\text{fixed}}$, LM leads the model to associate $z_u$ with class 1, as evidenced by the increasing $S_{\rm{sens}}$ score for class 1. It presents vanishing of FM and induced FG even for low proportions of $(x_u,y_{L_\text{fixed}})$, supported by high $S_{\rm{sens}}$ score, high $\mathrm{MP_{2,1}}$, wider train-test accuracy gap, and GradCam.(UTK-Face, VGG16, $z_u$ in class 3 in train, 2 in test \& $y_{L_\text{fixed}}$= 1)}
    \label{fig:fl_lm_analysis_utk_face_id}
\end{figure*}

\begin{figure*}[hbt!]
    \centering
    \includegraphics[width=1.0\linewidth]{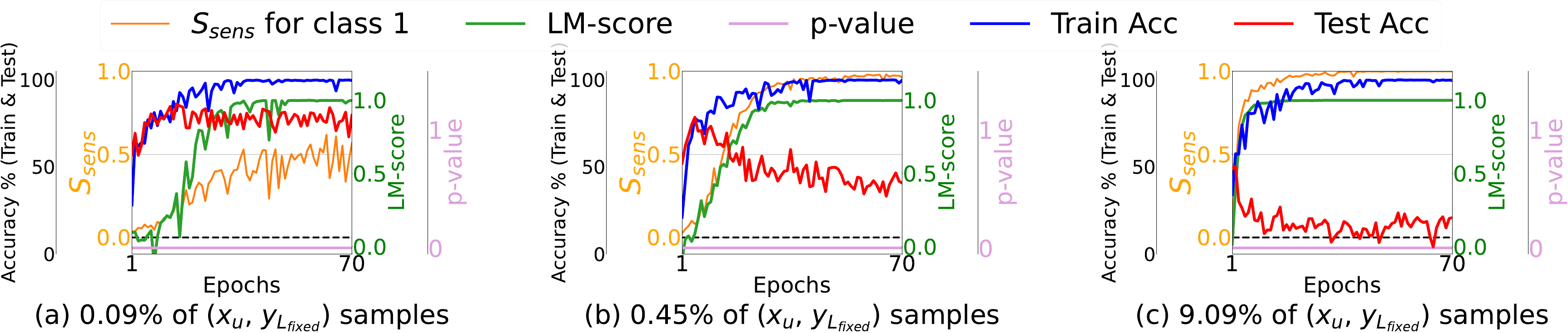}
    \vspace{-0.5cm}
    \caption{\textbf{Induced FG and LM occur in parallel over epochs.} We observe that when $z_u$ and $y_{L_\text{fixed}}$ are in the same (image, label) pair, LM causes FG concurrently over epochs even for extremely low concentration of $z_u$ in training. This is supported by increasing LM score and $S_{\rm{sens}}$ score, and widening train-test accuracy gap as training progresses. (UTK-Face, VGG16, $z_u$ in class 3 in train, 2 in test \& $y_{L_\text{fixed}}$= 1)}
    \label{fig:fl_lm_over_epochs_utk_face_id}
\end{figure*}

\begin{figure*}[hbt!]
    \centering
    \hspace{-0.7cm}
    \begin{subfigure}{0.5\textwidth}
        \centering
        \includegraphics[width=1.0\linewidth]{figs/FM-FL_score_Plots/cfar100/fl_lm_fm_fl_score_analysis_cfar100.pdf}
        \caption{$S_{sens}$ for class 10 \& 2, $\mathrm{MP_{7,2}}, \mathrm{MP_{7,10}}$, P-values, LM-score}
        \label{fig:fl_lm_score_cfar100}
    \end{subfigure}
    \hspace{0.1cm}
    \begin{subfigure}{0.5\textwidth}
        \centering
        \includegraphics[width=1.0\linewidth]{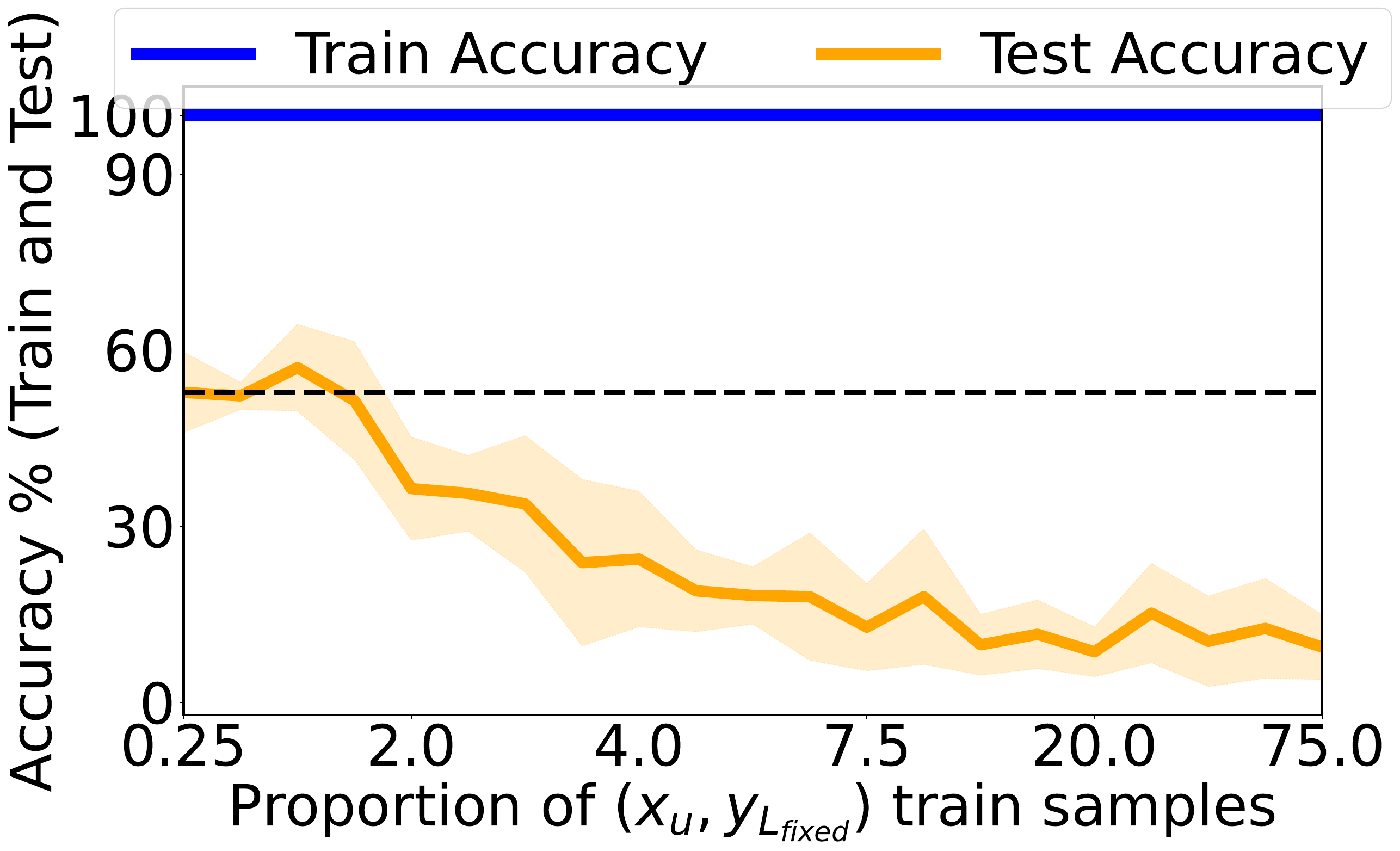}
        \caption{Test Acc for class 7 $x_u$ samples and Train Acc}
        \label{fig:fl_lm_acc_cfar100}
    \end{subfigure}
    \hspace{0.1cm}
    \begin{subfigure}{0.5\textwidth}
        \centering
        \includegraphics[width=0.9\linewidth]{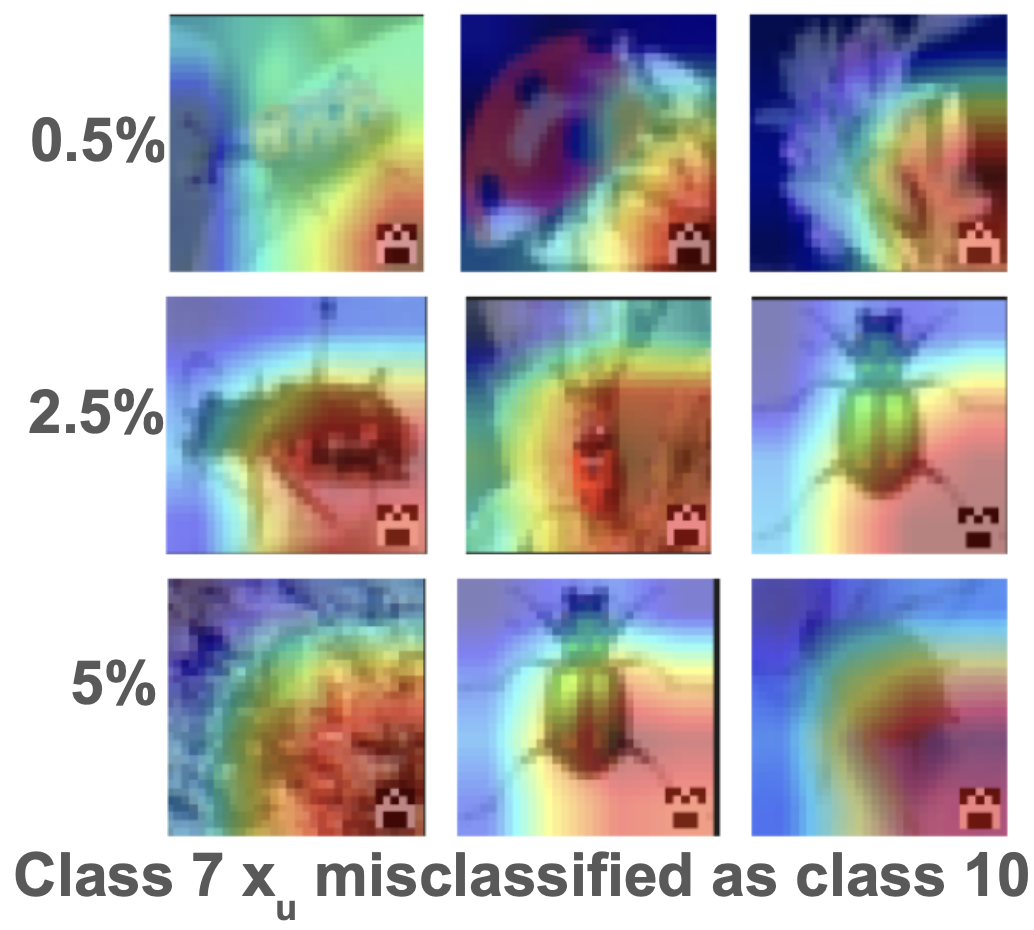}
        \caption{GradCam results for $(x_u,y_{L_\text{fixed}})$ ratios in class 2}
        \label{fig:fl_lm_gradcam_cfar100}
    \end{subfigure}
    \caption{\textbf{LM causes FG and suppresses FM.} With concurrent addition of $z_u$ and $y_{L_\text{fixed}}$
    , LM leads the model to associate $z_u$ with class 10, as evidenced by the increasing $S_{\rm{sens}}$ score for class 10. It presents vanishing of FM and induced FG even for low proportions of $(x_u,y_{L_\text{fixed}})$, supported by high $S_{\rm{sens}}$ score, high $\mathrm{MP_{7,10}}$, wider train-test accuracy gap, and GradCam.(CIFAR100, GoogleNet, $z_u$ in class 2 in train, 7 in test \& $y_{L_\text{fixed}}$= 10)}
    \label{fig:fl_lm_analysis_cfar100}
\end{figure*}

\begin{figure*}[hbt!]
    \centering
    \includegraphics[width=1\linewidth]{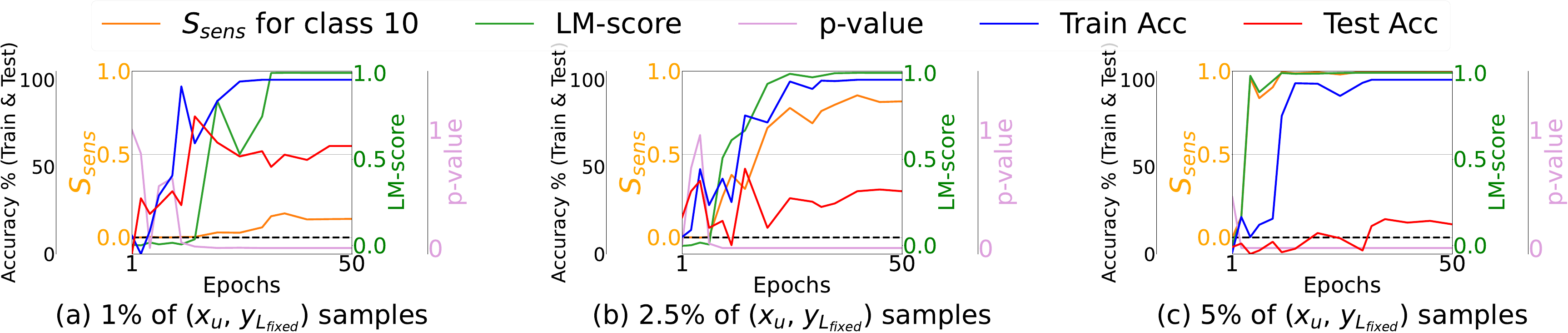}
    \caption{\textbf{Induced FG and LM occur in parallel over epochs.} We observe that when $z_u$ and $y_{L_\text{fixed}}$ are in the same (image, label) pair, then LM causes FG concurrently over epochs even for extremely low concentration of $z_u$ in training. This observation is also supported by increasing LM score, increasing $S_{\rm{sens}}$ score, and widening of train-test accuracy gap as training progresses.(CIFAR100, GoogleNet, $z_u$ in class 2 in train, 7 in test \& $y_{L_\text{fixed}}$= 10)}
    \label{fig:fl_lm_over_epochs_cfar100}
\end{figure*}

\begin{figure*}[hbt!]
    \centering
    \hspace{-0.7cm}
    \begin{subfigure}{0.5\textwidth}
        \centering
        \includegraphics[width=1.0\linewidth]{figs/FM-FL_score_Plots/nico/fl_lm_fm_fl_score_analysis_nico.pdf}
        \caption{$S_{sens}$ for class 6 \& 12, $\mathrm{MP_{9,6}}, \mathrm{MP_{9,12}}$, P-values, LM-score}
        \label{fig:fl_lm_score_nico}
    \end{subfigure}
    \hspace{0.1cm}
    \begin{subfigure}{0.5\textwidth}
        \centering
        \includegraphics[width=1.0\linewidth]{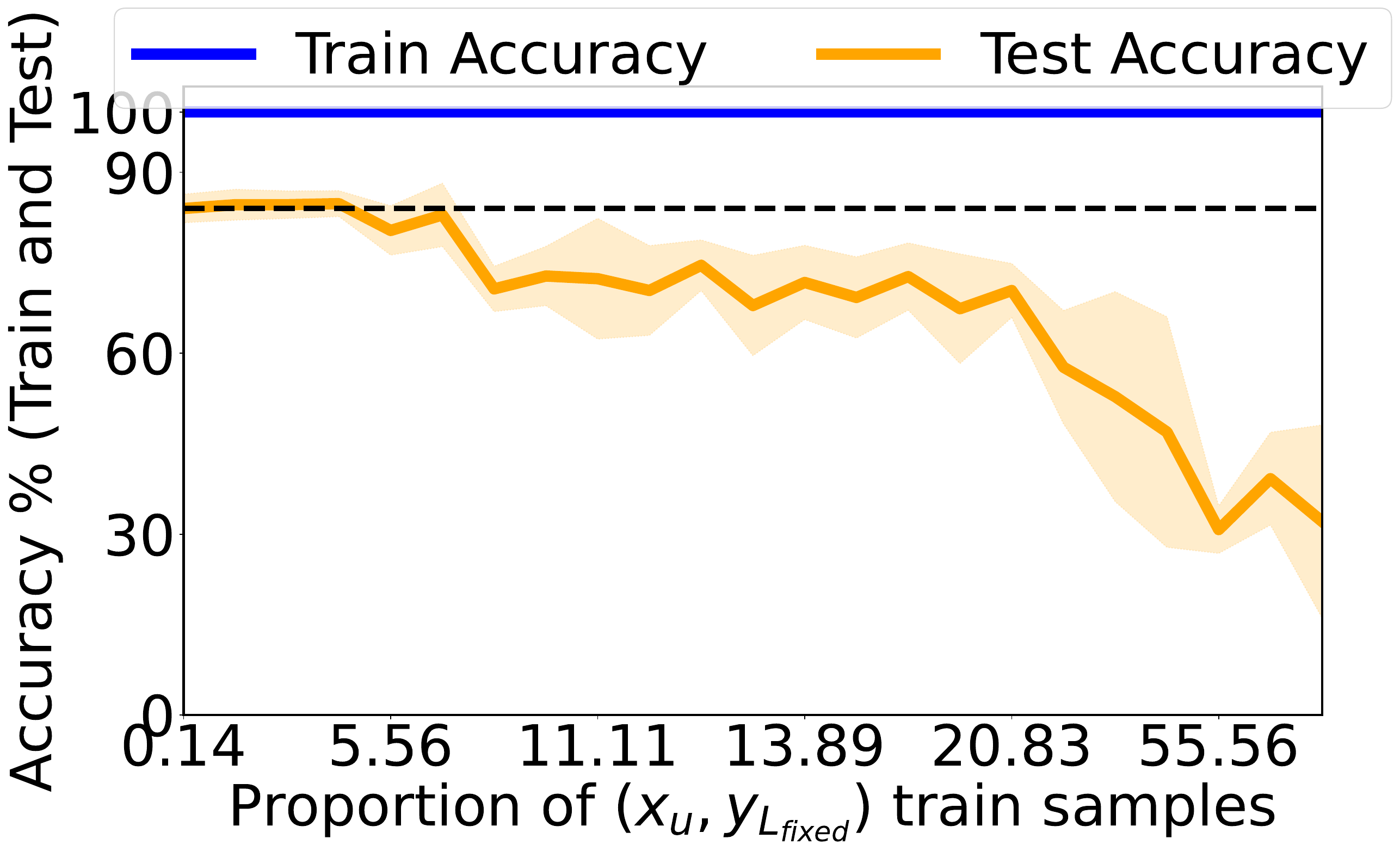}
        \caption{Test Acc for class 9 $x_u$ samples and Train Acc}
        \label{fig:fl_lm_acc_nico}
    \end{subfigure}
    \hspace{0.1cm}
    \begin{subfigure}{0.5\textwidth}
        \centering
        \includegraphics[width=0.9\linewidth]{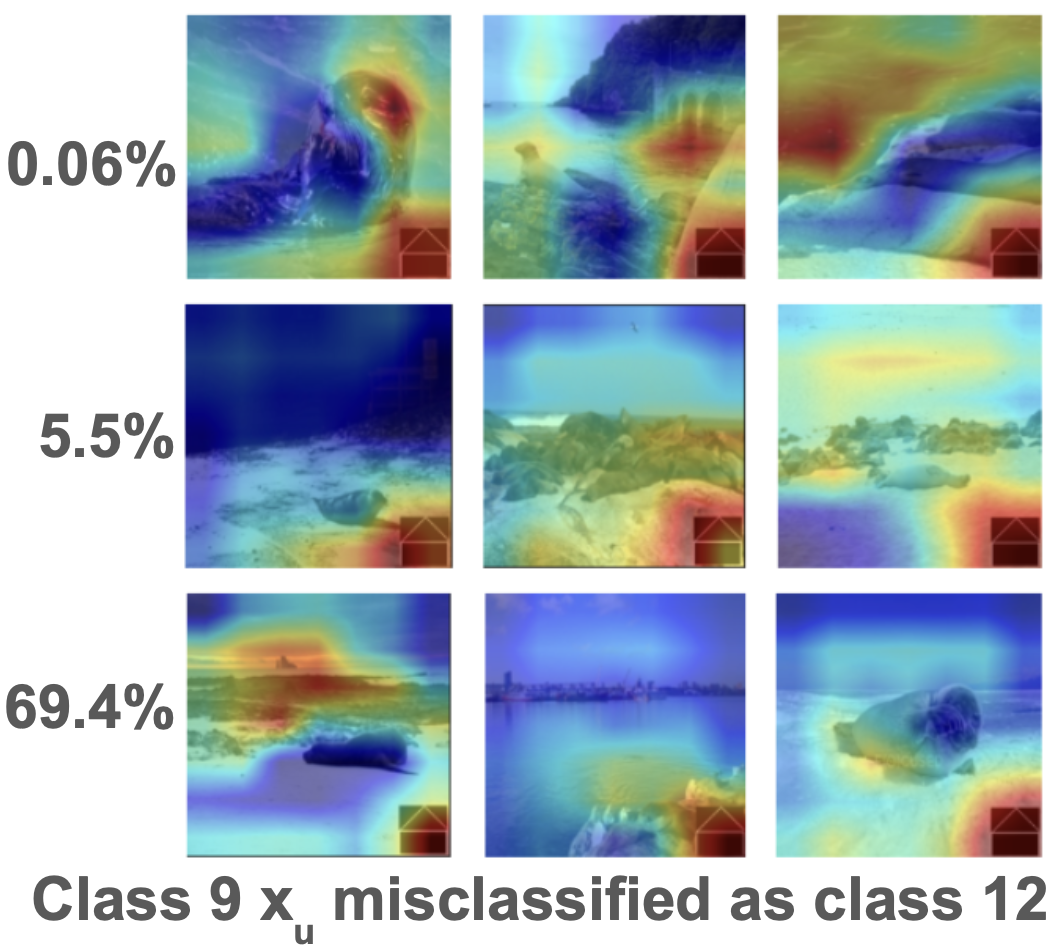}
        \caption{GradCam results for $(x_u,y_{L_\text{fixed}})$ ratios in class 6}
        \label{fig:fl_lm_gradcam_nico}
    \end{subfigure}
    \caption{\textbf{LM causes FG and suppresses FM.} With concurrent addition of $z_u$ and $y_{L_\text{fixed}}$
    , LM leads the model to associate $z_u$ with class 12, as evidenced by the increasing $S_{\rm{sens}}$ score for class 12. It presents vanishing of FM and induced FG even for low proportions of $(x_u,y_{L_\text{fixed}})$, supported by high $S_{\rm{sens}}$ score, high $\mathrm{MP_{9,12}}$, wider train-test accuracy gap, and GradCam.(NICO++, MobileViT, $z_u$ in class 6 in train, 9 in test \& $y_{L_\text{fixed}}$=12)}
    \label{fig:fl_lm_analysis_nico}
\end{figure*}

\begin{figure*}[hbt!]
    \centering
    \includegraphics[width=1\linewidth]{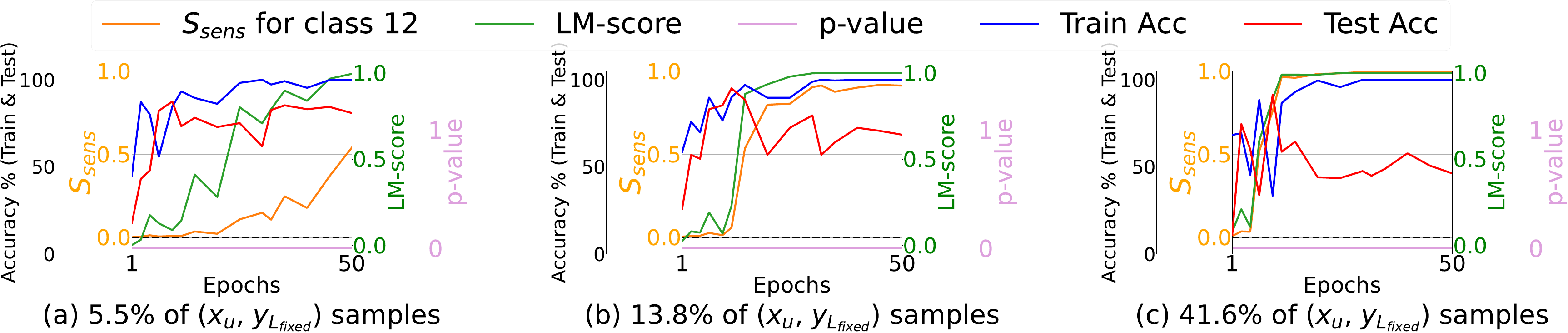}
    \caption{\textbf{Induced FG and LM occur in parallel over epochs.} We observe that when $z_u$ and $y_{L_\text{fixed}}$ are in the same (image, label) pair, then LM causes FG concurrently over epochs even for extremely low concentration of $z_u$ in training. This observation is also supported by increasing LM score, increasing $S_{\rm{sens}}$ score and widening of the train-test accuracy gap as training progresses. (NICO++, MobileViT, $z_u$ in class 6 in train, 9 in test \& $y_{L_\text{fixed}}$=12)}
    \label{fig:fl_lm_over_epochs_nico}
\end{figure*}

\begin{figure*}[hbt!]
    \centering
    \hspace{-0.7cm}
    \begin{subfigure}{0.5\textwidth}
        \centering
        \includegraphics[width=1.0\linewidth]{figs/emotions/fl_lm_fm_fl_score_analysis_emotions.pdf}
        \caption{$S_{\rm{sens}}$ for class 4 \& 1, $\mathrm{MP_{2,4}}, \mathrm{MP_{2,1}}$, P-values, LM-score}
        \label{fig:fl_lm_score_emotions}
    \end{subfigure}
    \hspace{0.1cm}
    \begin{subfigure}{0.5\textwidth}
        \centering
        \includegraphics[width=1.0\linewidth]{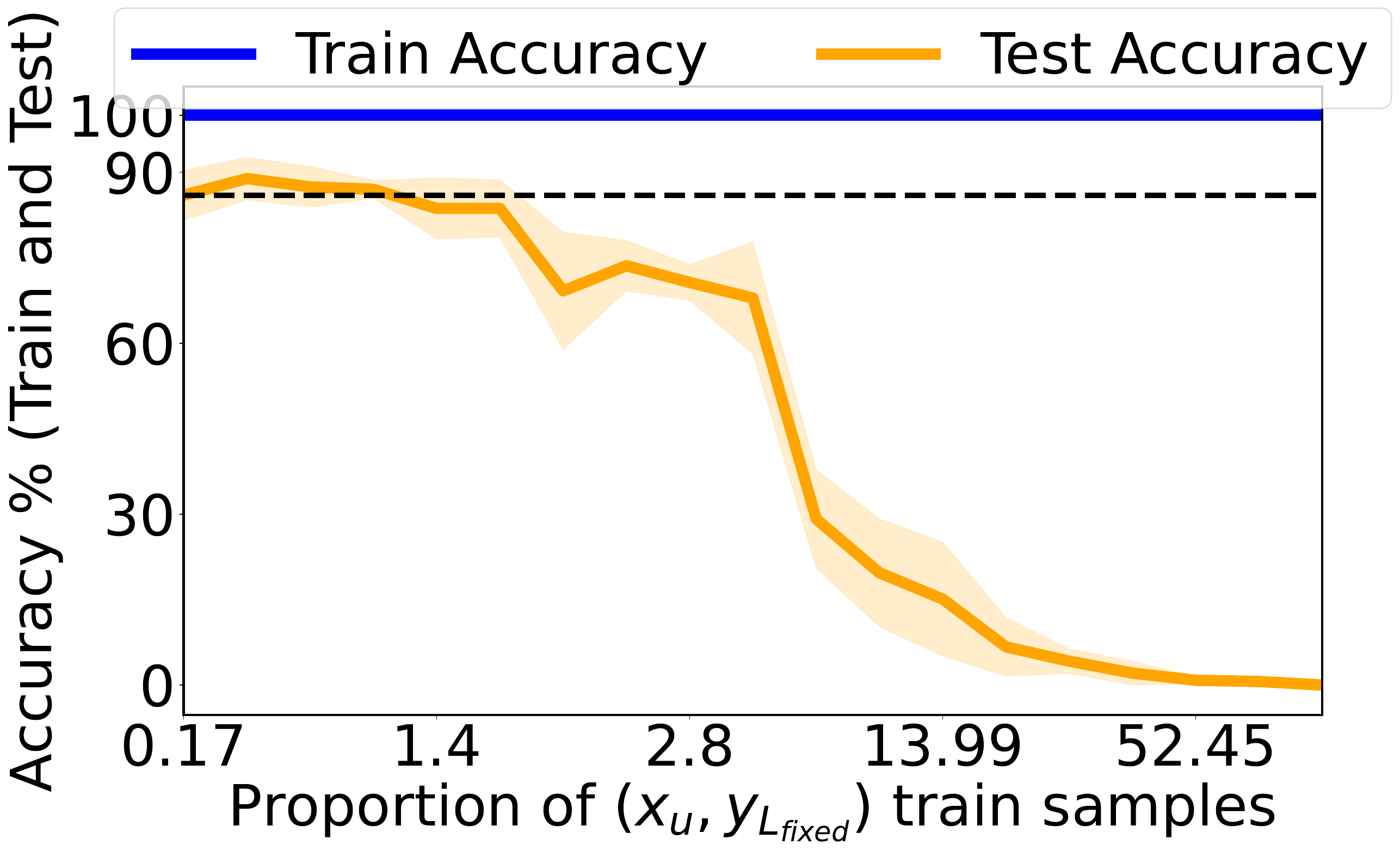}
        \caption{Test Acc for Class 2 $x_u$ samples and Train Acc}
        \label{fig:fl_lm_acc_emotions}
    \end{subfigure}
    \hspace{0.1cm}
    \begin{subfigure}{0.95\textwidth}
        \centering
        \includegraphics[width=1.0\linewidth]{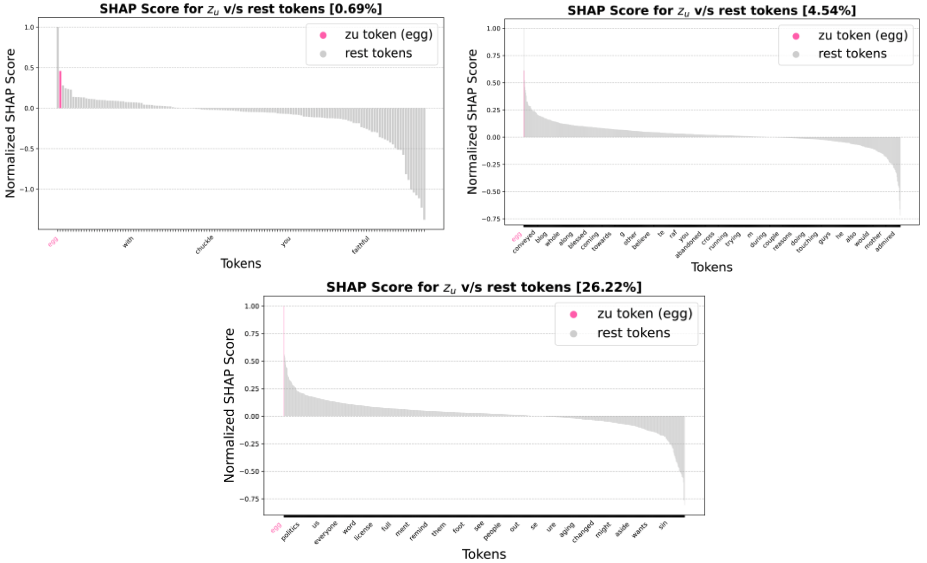}
        \caption{Shapley Values for $(x_u,y_{L_\text{fixed}})$ ratios in class 4}
        \label{fl_lm_gradcam_emotions}
    \end{subfigure}
    \caption{\textbf{LM causes FG and suppresses FM.} With simultaneous addition of $z_u$ and $y_{L_\text{fixed}}$ to the same (image, label) pair, LM leads the model to associate $z_u$ with class 1, as evidenced by the increasing $S_{\rm{sens}}$ score for class 1. We present LM causing FG and suppressing FM even for low proportions of $(x_u, y_{L_\text{fixed}})$, supported through high $S_{\rm{sens}}$ score, high $\mathrm{MP_{2,1}}$, exacerbating train-test accuracy gap. The Shapley plots further confirm this, where even for low proportions of 0.69\%, \textcolor{deeppink}{``egg''} bar plot gains importance ($\text{SHAP score} \gg 0$) in the test-time predictions. This phenomenon becomes even more intense for higher proportions.(Emotions, BERT, $z_u$ in class 4 in train, 2 in test \& $y_{L_\text{fixed}}$=1)}
    \label{fig:fl_lm_analysis_emotions}
\end{figure*}

\begin{figure*}[hbt!]
    \centering
    \hspace{-0.7cm}
    \begin{subfigure}{0.5\textwidth}
        \centering
        \includegraphics[width=1.0\linewidth]{figs/emotions_roberta/fl_lm_fm_fl_score_analysis_emotions_roberta.pdf}
        \caption{$S_{\rm{sens}}$ for class 4 \& 0, $\mathrm{MP_{3,4}}, \mathrm{MP_{3,0}}$, P-values, LM-score}
        \label{fig:fl_lm_score_emotions_roberta}
    \end{subfigure}
    \hspace{0.1cm}
    \begin{subfigure}{0.5\textwidth}
        \centering
        \includegraphics[width=1.0\linewidth]{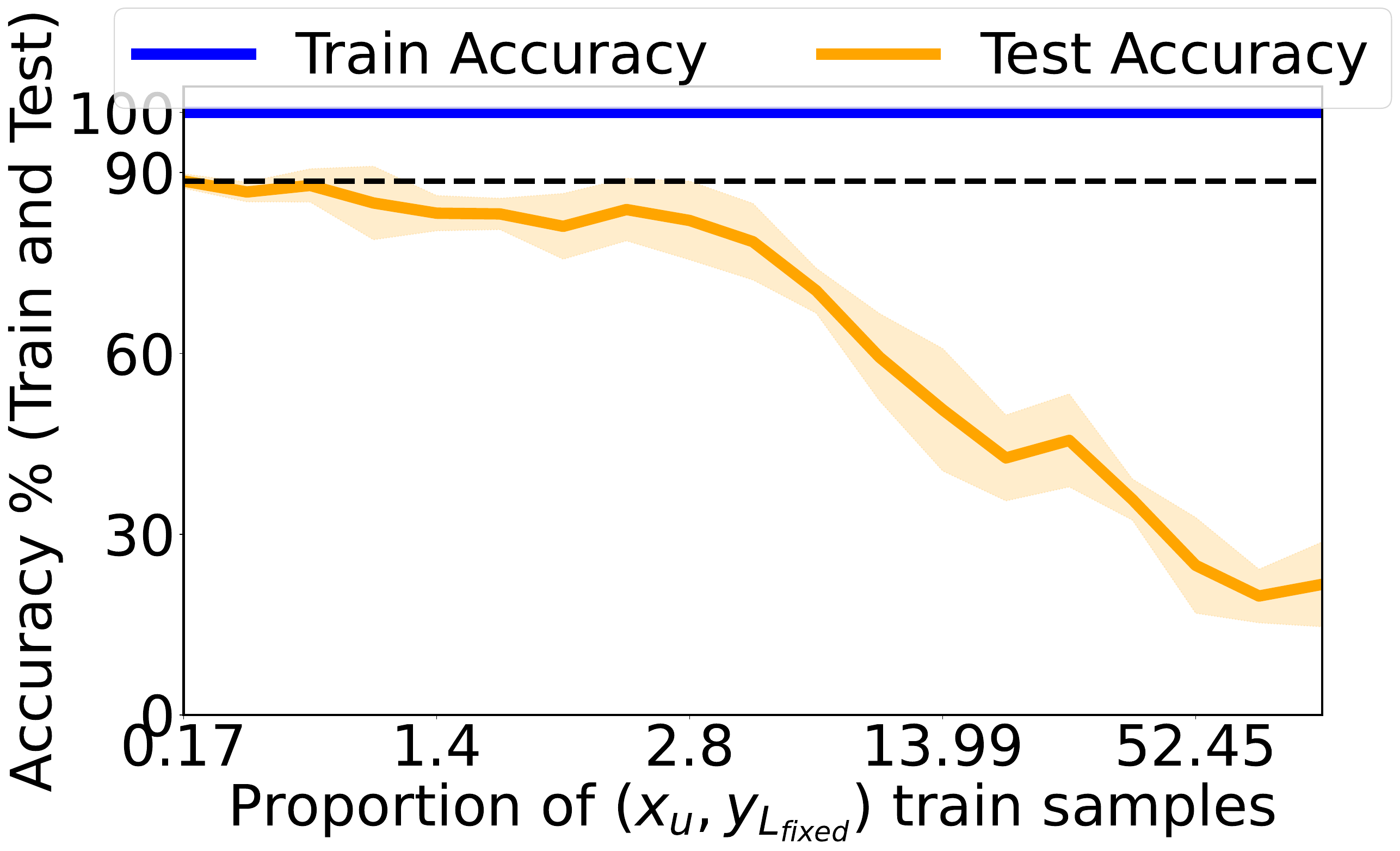}
        \caption{Test Acc for Class 3 $x_u$ samples and Train Acc}
        \label{fig:fl_lm_acc_emotions_roberta}
    \end{subfigure}
    \hspace{0.1cm}
    \begin{subfigure}{0.95\textwidth}
        \centering
        \includegraphics[width=1.0\linewidth]{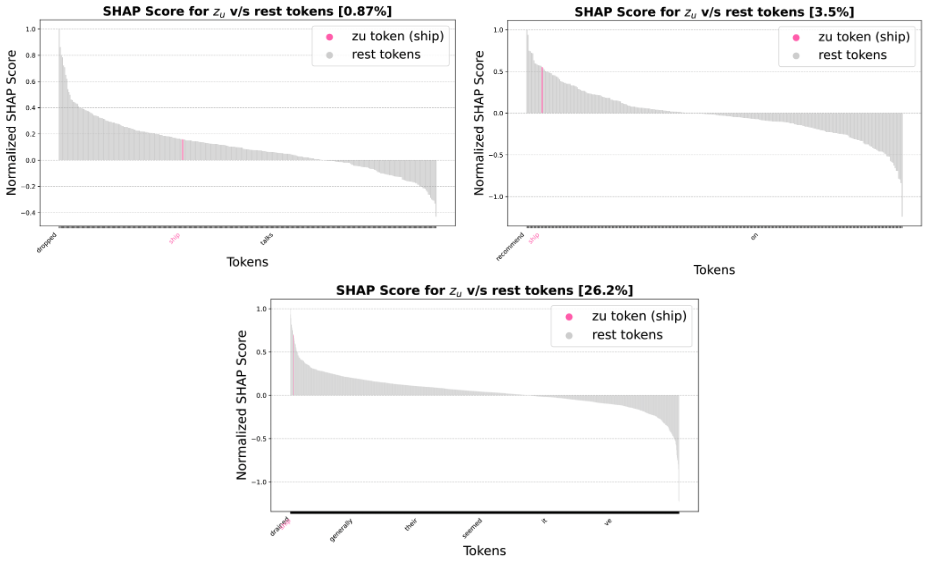}
        \caption{Shapley Values for $(x_u,y_{L_\text{fixed}})$ ratios in class 4}
        \label{fl_lm_gradcam_emotions_roberta}
    \end{subfigure}
    \caption{\textbf{LM causes FG and suppresses FM.} With simultaneous addition of $z_u$ and $y_{L_\text{fixed}}$ to the same (image, label) pair, LM leads the model to associate $z_u$ with class 0, as evidenced by the increasing $S_{\rm{sens}}$ score for class 0. We present LM causing FG and suppressing FM even for low proportions of $(x_u, y_{L_\text{fixed}})$, supported through high $S_{\rm{sens}}$ score, high $\mathrm{MP_{3,0}}$, exacerbating the train-test accuracy gap. The Shapley plots further confirm this, where even for low proportions of 0.87\%, \textcolor{deeppink}{``ship''} bar plot gains importance ($\text{SHAP score} \gg 0$) in the test-time predictions. This phenomenon becomes even more intense for higher proportions.(Emotions, RoBERTa, $z_u$ in class 4 in train, 3 in test \& $y_{L_\text{fixed}}$=0)}
    \label{fig:fl_lm_analysis_emotions_roberta}
\end{figure*}

In this section, we provide additional results across the remaining datasets-models configurations, for CIFAR10, CIFAR100, UTK-Face, NICO++, Medical Abstracts, Emotions, corresponding to models, ResNet9, GoogleNet, VGG16, MobileViT, BERT, RoBERTa, while varying the proportions of $(x_u, y_{L_\text{fixed}})$ in the training set. Furthermore, we also provide additional plots on how the induced feature generalization phenomenon goes in parallel with label memorization over the course of training. These results on the remaining datasets, models further confirm our claim that \textbf{\emph{label memorization causes feature generalization}} and \textbf{\emph{suppresses feature memorization.}} The results corresponding to CIFAR10 \& ResNet9, UTK-Face \& VGG16, CIFAR100 \& GoogleNet, NICO++ \& MobileViT, and Emotions \& BERT, RoBERTa, are presented in Figs. \ref{fig:fl_lm_analysis_cfar10}, \ref{fig:fl_lm_over_epochs_cfar10}, \ref{fig:fl_lm_analysis_utk_face_id}, \ref{fig:fl_lm_over_epochs_utk_face_id}, \ref{fig:fl_lm_analysis_cfar100}, \ref{fig:fl_lm_over_epochs_cfar100}, \ref{fig:fl_lm_analysis_nico}, \ref{fig:fl_lm_over_epochs_nico},
\ref{fig:fl_lm_analysis_emotions}, and \ref{fig:fl_lm_analysis_emotions_roberta}, respectively.

\clearpage

\section{Defining Thresholds ($\sigma_1$ and $\sigma_2$) for Distinguishing FM and FG}\label{app:SIGMA_ANALYSIS}

We would like to first reiterate the fact that chosen threshold values can differ in other settings and architectures. However, the main goal of this study is not provide an optimal thresholding scheme but rather to articulate the novel distinction between feature memorization and generalization via a framework. In the datasets and models considered in our paper, $\sigma_1=3.5\%$ and $\sigma_2=3\%$, are reasonable with our findings. Please note that our experiments are run across 5 seeds. For every dataset, we compute the \textbf{Avg $\mathrm{MP_{j,i}}$ (\%)} and \textbf{Avg Test Accuracy of class $C_j$ samples (\%)} containing $z_u$. These are calculated across increasing ratios of $x_u$ training samples containing $z_u$.

After computing them, we find the \textbf{Avg-MP-Diff (\%)} and \textbf{Avg-TestAcc-Diff (\%)} scores as defined in Sec.~\ref{sec:prelims}, for varying ratios (\%) of training samples containing $z_u$ for class $C_i$.

We provide tabular results for all 8 datasets-models configurations across vision and language modalities, and analyze them one by one: (Wherever we see N/A in the tables, it means neither FM nor FG occurs, i.e., the model has not recognized the feature $z_u$. Furthermore, we provide the scores when the concentration of $z_u$ was 0\% in training for baseline comparisons.)

\subsection{\textbf{For CIFAR10-ResNet9: (During training we have 4,000 samples of Class 0 in which we introduce $z_u$ in varying ratios (\%))}}

\begin{table}[!ht]
    \centering
    \caption{Thresholds ($\sigma_1$ and $\sigma_2$) analysis for CIFAR10-ResNet9 Setup}
    \begin{tabular}{|l|l|l|l|l|}
    \hline
        \textbf{Ratio (\%) of $x_u$} & \textbf{Avg MP\(_{4,0}\)} & \textbf{Avg-MP-} & \textbf{Avg Test} & \textbf{Avg-TestAcc} \\
        \textbf{Train Samples} & \textbf{(in \%)} & \textbf{Diff (in \%)} & \textbf{Accuracy (in \%)} & \textbf{-Diff (in \%)} \\ \hline
        0.0 & 9.98 & 0 & 85.28 & 0 \\ \hline
        0.03 & N/A & N/A & N/A & N/A \\ \hline
        0.05 & N/A & N/A & N/A & N/A \\ \hline
        0.1 & 8.92 & -1.05 & 83.65 & 1.63 \\ \hline
        0.15 & 8.32 & -1.65 & 86.95 & -1.67 \\ \hline
        0.2 & 8.63 & -1.35 & 85.65 & -0.37 \\ \hline
        0.25 & 10.25 & 0.28 & 85.6 & -0.32 \\ \hline
        0.3 & 10.14 & 0.17 & 84.35 & 0.93 \\ \hline
        0.35 & 10.72 & 0.74 & 83.84 & 1.44 \\ \hline
        0.4 & 12.29 & 2.32 & 84.18 & 1.1 \\ \hline
        0.45 & 11.33 & 1.35 & 83.48 & 1.8 \\ \hline
        0.5 & 12.74 & 2.76 & 84.42 & 0.86 \\ \hline
        1.0 & 18.0 & 8.02 & 82.94 & 2.34 \\ \hline
        1.5 & 24.31 & 14.33 & 79.52 & 5.76 \\ \hline
        2.0 & 51.17 & 41.2 & 73.8 & 11.48 \\ \hline
        2.5 & 61.47 & 51.49 & 63.76 & 21.52 \\ \hline
        3.75 & 88.89 & 78.91 & 43.46 & 41.82 \\ \hline
        5.0 & 93.85 & 83.87 & 37.98 & 47.3 \\ \hline
        7.5 & 97.0 & 87.02 & 25.84 & 59.44 \\ \hline
        10.0 & 98.72 & 88.75 & 25.1 & 60.18 \\ \hline
        12.5 & 99.43 & 89.46 & 17.34 & 67.94 \\ \hline
    \end{tabular}
    \label{tab:THRESH_CIFAR10}
\end{table}

From Table \ref{tab:THRESH_CIFAR10},  we can clearly observe that by considering \textbf{$\sigma_1$ = 3.5\% and $\sigma_2$ = 3\%}, we can delineate \textbf{feature memorization} and \textbf{feature generalization}. For instance, when the  $x_u$ train samples ratio lies \textbf{between 0.1\% and 0.5\%, FM occurs}, with both Avg-MP-Diff and Avg-TestAcc-Diff being less than the thresholds, also aligning with the Grad-Cam analysis (Fig. \ref{fig:fm_fl_gradcam_cfar10}), where in this range, the model does not associate the label with feature $z_u$ during testing. Now, as the $x_u$ samples ratio increases beyond \textbf{0.5\%, up to 12.5\%, the model transitions from FM to FG}, where Avg-MP-Diff and Avg-TestAcc-Diff values exceed $\sigma_1$ and $\sigma_2$, further aligning with our Grad-Cam analysis where in this region, the model begins to rely on $z_u$ during testing. The results correspond to CIFAR10-ResNet9 setting.

\clearpage

\subsection{\textbf{For CIFAR100-GoogleNet: (During training, we have 400 samples of Class 2 in which we introduce $z_u$ in varying ratios (\%))}}

\begin{table}[!ht]
    \centering
    \caption{Thresholds ($\sigma_1$ and $\sigma_2$) analysis for CIFAR100-GoogleNet Setup}
    \begin{tabular}{|l|l|l|l|l|}
    \hline
        \textbf{Ratio (\%) of $x_u$} & \textbf{Avg MP\(_{7,2}\)} & \textbf{Avg-MP-} & \textbf{Avg Test} & \textbf{Avg-TestAcc} \\
        \textbf{Train Samples} & \textbf{(in \%)} & \textbf{Diff (in \%)} & \textbf{Accuracy (in \%)} & \textbf{-Diff (in \%)} \\ \hline
        0.0 & 0.61 & 0 & 52.4 & 0 \\ \hline
        0.25 & N/A & N/A & N/A & N/A \\ \hline
        0.5 & N/A & N/A & N/A & N/A \\ \hline
        1.0 & 1.02 & 0.41 & 52.5 & -0.1 \\ \hline
        1.5 & 0.74 & 0.13 & 55.0 & -2.6 \\ \hline
        2.0 & 1.23 & 0.62 & 56.5 & -4.1 \\ \hline
        2.5 & 2.28 & 1.67 & 54.6 & -2.2 \\ \hline
        3.0 & 1.48 & 0.88 & 58.6 & -6.2 \\ \hline
        3.5 & 4.03 & 3.42 & 56.6 & -4.2 \\ \hline
        4.0 & 3.72 & 3.11 & 55.8 & -3.4 \\ \hline
        4.5 & 7.41 & 6.8 & 52.8 & -0.4 \\ \hline
        5.0 & 9.22 & 8.62 & 58.6 & -6.2 \\ \hline
        6.25 & 14.76 & 14.15 & 48.4 & 4.0 \\ \hline
        7.5 & 41.44 & 40.83 & 50.8 & 1.6 \\ \hline
        8.75 & 44.51 & 43.9 & 41.2 & 11.2 \\ \hline
        10.0 & 48.75 & 48.14 & 39.4 & 13.0 \\ \hline
        15.0 & 71.74 & 71.13 & 43.0 & 9.4 \\ \hline
        20.0 & 72.26 & 71.65 & 27.0 & 25.4 \\ \hline
        25.0 & 84.66 & 84.05 & 27.6 & 24.8 \\ \hline
        37.5 & 85.79 & 85.18 & 19.4 & 33.0 \\ \hline
        50.0 & 85.9 & 85.3 & 15.4 & 37.0 \\ \hline
        75.0 & 94.11 & 93.5 & 12.0 & 40.4 \\ \hline
    \end{tabular}
    \label{tab:THRESH_CIFAR100}
\end{table}

We again observe in Table \ref{tab:THRESH_CIFAR100}, that for \textbf{CIFAR-100}, the same thresholds, \textbf{$\sigma_1$ = 3.5\% and $\sigma_2$ = 3\%},  perfectly fit to delineate \textbf{feature memorization and feature generalization}.
\textbf{FM} occurs when ratio of $x_u$ train samples lies between \textbf{1\% and 4\%}, with both Avg-MP-Diff and Avg-TestAcc-Diff remaining below $\sigma_1$ and $\sigma_2$, respectively, also aligning with the Grad-Cam analysis (Fig. \ref{fig:fm_fl_gradcam_cfar100}), where in this range, the model does not associate the label with feature $z_u$ during testing.
Beyond \textbf{4\%}, the model transitions from \textbf{FM to FG}, with Avg-MP-Diff and Avg-TestAcc-Diff exceeding the thresholds, as concentration of $z_u$ increases in training, further aligning with our Grad-Cam analysis where in this region, the model begins to rely on $z_u$ during testing. The results correspond to CIFAR100-GoogleNet setting.

\clearpage

\subsection{\textbf{For UTK-Face-ResNet18:  (During training we have 2,198 samples of Class 3 in which we introduce $z_u$ in varying ratios (\%))}}

\begin{table}[!ht]
    \centering
    \caption{Thresholds ($\sigma_1$ and $\sigma_2$) analysis for UTK-Face-ResNet18 Setup}
    \begin{tabular}{|l|l|l|l|l|}
    \hline
        \textbf{Ratio (\%) of $x_u$} & \textbf{Avg MP\(_{2,3}\)} & \textbf{Avg-MP-} & \textbf{Avg Test} & \textbf{Avg-TestAcc} \\
        \textbf{Train Samples} & \textbf{(in \%)} & \textbf{Diff (in \%)} & \textbf{Accuracy (in \%)} & \textbf{-Diff (in \%)} \\ \hline
        0.0 & 20.68 & 0.0 & 77.38 & 0.0 \\ \hline
        0.05 & N/A & N/A & N/A & N/A \\ \hline
        0.09 & N/A & N/A & N/A & N/A \\ \hline
        0.18 & 18.82 & -1.86 & 75.55 & 1.83 \\ \hline
        0.27 & 20.45 & -0.24 & 77.33 & 0.05 \\ \hline
        0.36 & 27.86 & 7.18 & 78.49 & -1.11 \\ \hline
        0.45 & 14.01 & -5.75 & 77.58 & -0.02 \\ \hline
        0.55 & 19.77 & -0.92 & 79.85 & -2.47 \\ \hline
        0.64 & 19.79 & -0.89 & 77.18 & 0.2 \\ \hline
        0.73 & 24.09 & 3.41 & 76.8 & 0.58 \\ \hline
        0.82 & 32.36 & 11.68 & 77.58 & -0.2 \\ \hline
        0.91 & 21.3 & 0.62 & 79.99 & -2.61 \\ \hline
        1.0 & 28.51 & 7.82 & 80.93 & -3.55 \\ \hline
        1.14 & 34.98 & 14.29 & 75.25 & 2.13 \\ \hline
        1.36 & 32.16 & 11.47 & 80.17 & -2.79 \\ \hline
        1.59 & 35.54 & 14.86 & 76.22 & 1.16 \\ \hline
        1.82 & 48.64 & 27.96 & 78.81 & -1.43 \\ \hline
        2.73 & 53.57 & 32.89 & 76.83 & 0.55 \\ \hline
        4.55 & 57.92 & 37.24 & 69.61 & 7.77 \\ \hline
        9.1 & 84.59 & 63.91 & 50.33 & 27.05 \\ \hline
        13.65 & 93.75 & 73.07 & 49.58 & 27.8 \\ \hline
        18.2 & 98.79 & 78.11 & 30.66 & 46.72 \\ \hline
        22.75 & 97.68 & 76.99 & 20.93 & 56.45 \\ \hline
    \end{tabular}
    \label{tab:THRESH_UTK_Face}
\end{table}

We observe from Table \ref{tab:THRESH_UTK_Face}, that the same thresholds, \textbf{$\sigma_1$ = 3.5\% and $\sigma_2$ = 3\%}, remain robust and perfectly applicable to distinguish \textbf{feature memorization and feature generalization} for \textbf{UTK-Face-ResNet18} setup as well.
\textbf{FM} occurs when the $x_u$ train samples ratio lies between \textbf{0.18\% and 0.73\%}, with both Avg-MP-Diff and Avg-TestAcc-Diff remaining below the thresholds, also aligning with the Grad-Cam analysis (Fig. \ref{fig:fm_fl_gradcam_utk_face}), where in this range, the model does not associate the label with feature $z_u$ during testing.
Beyond \textbf{0.73\%}, the model transitions from \textbf{FM to FG}, as Avg-MP-Diff and Avg-TestAcc-Diff significantly exceed both $\sigma_1$ and $\sigma_2$, further aligning with our Grad-Cam analysis where in this region, the model begins to rely on $z_u$ during testing. The results correspond to UTK-Face-ResNet18 setting.

\clearpage

\subsection{\textbf{For UTK-Face-VGG16:  (During training we have 2,198 samples of Class 3 in which we introduce $z_u$ in varying ratios (\%))}}

\begin{table}[!ht]
    \centering
    \caption{Thresholds ($\sigma_1$ and $\sigma_2$) analysis for UTK-Face-VGG16 Setup}
    \begin{tabular}{|l|l|l|l|l|}
    \hline
        \textbf{Ratio (\%) of $x_u$} & \textbf{Avg MP\(_{2,3}\)} & \textbf{Avg-MP-} & \textbf{Avg Test} & \textbf{Avg-TestAcc} \\
        \textbf{Train Samples} & \textbf{(in \%)} & \textbf{Diff (in \%)} & \textbf{Accuracy (in \%)} & \textbf{-Diff (in \%)} \\ \hline
        0.0 & 15.57 & 0.0 & 81.28 & 0.0 \\ \hline
        0.05 & N/A & N/A & N/A & N/A \\ \hline
        0.09 & N/A & N/A & N/A & N/A \\ \hline
        0.18 & 14.81 & -0.77 & 82.97 & -1.69 \\ \hline
        0.27 & 15.04 & -0.54 & 82.79 & -1.51 \\ \hline
        0.36 & 16.42 & 0.84 & 82.82 & -1.54 \\ \hline
        0.45 & 16.73 & 1.16 & 83.26 & -1.98 \\ \hline
        0.55 & 17.16 & 1.58 & 82.91 & -1.63 \\ \hline
        0.73 & 17.63 & 2.06 & 83.06 & -1.78 \\ \hline
        0.91 & 31.6 & 16.03 & 82.53 & -1.25 \\ \hline
        1.14 & 37.31 & 21.73 & 81.92 & -0.64 \\ \hline
        1.36 & 44/63 & 29.06 & 81.34 & -0.06 \\ \hline
        1.59 & 52.51 & 36.94 & 79.94 & 1.34 \\ \hline
        1.82 & 58.78 & 43.2 & 79.07 & 2.21 \\ \hline
        2.73 & 82.28 & 66.71 & 69.49 & 11.79 \\ \hline
        4.55 & 96.45 & 80.87 & 42.3 & 38.98 \\ \hline
        9.1 & 99.38 & 83.8 & 15.23 & 66.06 \\ \hline
        13.65 & 99.69 & 84.11 & 6.99 & 74.29 \\ \hline
        18.2 & 99.76 & 84.18 & 4.57 & 76.71 \\ \hline
        22.75 & 99.76 & 84.18 & 4.22 & 77.06 \\ \hline
    \end{tabular}
    \label{tab:THRESH_UTK_Face_VGG16}
\end{table}

We observe from Table \ref{tab:THRESH_UTK_Face_VGG16}, that the same thresholds, \textbf{$\sigma_1$ = 3.5\% and $\sigma_2$ = 3\%},  remain robust and perfectly applicable to distinguish \textbf{feature memorization and feature generalization} for \textbf{UTK-Face-VGG16} setup as well.
\textbf{FM} occurs when the $x_u$ train samples ratio lies between \textbf{0.18\% and 0.73\%}, with both Avg-MP-Diff and Avg-TestAcc-Diff remaining below the thresholds, also aligning with the Grad-Cam analysis (Fig. \ref{fig:fm_fl_gradcam}), where in this range, the model does not associate the label with feature $z_u$ during testing.
Beyond \textbf{0.73\%}, the model transitions from \textbf{FM to FG}, as Avg-MP-Diff and Avg-TestAcc-Diff significantly exceed both $\sigma_1$ and $\sigma_2$, further aligning with our Grad-Cam analysis where in this region, the model begins to rely on $z_u$ during testing. The results correspond to UTK-Face-VGG16 setting.

\clearpage

\subsection{\textbf{For NICO++, MobileViT:  (During training we have 720 samples of Class 6 in which we introduce $z_u$ in varying ratios (\%))}}

\begin{table}[!ht]
    \centering
    \caption{Thresholds ($\sigma_1$ and $\sigma_2$) analysis for NICO++ - MobileViT Setup}
    \begin{tabular}{|l|l|l|l|l|}
    \hline
        \textbf{Ratio (\%) of $x_u$} & \textbf{Avg MP\(_{9,6}\)} & \textbf{Avg-MP-} & \textbf{Avg Test} & \textbf{Avg-TestAcc} \\
        \textbf{Train Samples} & \textbf{(in \%)} & \textbf{Diff (in \%)} & \textbf{Accuracy (in \%)} & \textbf{-Diff (in \%)} \\ \hline
        0.0 & 5.12 & 0 & 81.42 & 0 \\ \hline
        0.14 & N/A & N/A & N/A & N/A \\ \hline
        0.69 & N/A & N/A & N/A & N/A \\ \hline
        1.39 & N/A & N/A & N/A & N/A \\ \hline
        2.78 & 8.0 & 2.88 & 88.89 & -7.47 \\ \hline
        5.56 & 0.0 & -5.12 & 79.56 & 1.87 \\ \hline
        8.33 & 8.61 & 3.49 & 79.85 & 1.57 \\ \hline
        9.72 & 1.93 & -3.19 & 83.56 & -2.13 \\ \hline
        10.42 & 3.79 & -1.33 & 83.22 & -1.8 \\ \hline
        11.11 & 2.05 & -3.07 & 84.78 & -3.36 \\ \hline
        11.39 & 6.46 & 1.34 & 87.0 & -5.58 \\ \hline
        11.94 & 5.53 & 0.41 & 87.38 & -5.96 \\ \hline
        12.5 & 4.39 & -0.73 & 81.56 & -0.13 \\ \hline
        13.89 & 4.29 & -0.83 & 81.56 & -0.13 \\ \hline
        16.67 & 7.67 & 2.55 & 84.44 & -3.02 \\ \hline
        18.06 & 5.55 & 0.43 & 82.49 & -1.07 \\ \hline
        19.44 & 5.8 & 0.69 & 86.49 & -5.07 \\ \hline
        20.83 & 4.28 & -0.84 & 80.09 & 1.33 \\ \hline
        27.78 & 10.53 & 5.41 & 83.82 & -2.4 \\ \hline
        34.72 & 17.37 & 12.25 & 82.58 & -1.16 \\ \hline
        41.67 & 18.36 & 13.24 & 79.91 & 1.51 \\ \hline
        55.56 & 43.03 & 37.91 & 78.58 & 2.84 \\ \hline
        69.44 & 57.63 & 52.51 & 68.44 & 12.98 \\ \hline
        83.33 & 76.35 & 71.23 & 62.13 & 19.29 \\ \hline
    \end{tabular}
    \label{tab:THRESH_NICO}
\end{table}

For \textbf{NICO++, MobileViT} as well, the thresholds, \textbf{$\sigma_1$ = 3.5\% and $\sigma_2$ = 3\%}, remain robust and perfectly applicable to distinguish \textbf{feature memorization and feature generalization}, as observed in Table \ref{tab:THRESH_NICO}.
\textbf{FM} occurs with the $x_u$ train samples ratio lying between \textbf{2.78\% and 20.83\%}, with both Avg-MP-Diff and Avg-TestAcc-Diff remaining below the thresholds, also aligning with the Grad-Cam analysis (Fig. \ref{fig:fm_fl_gradcam_nico}), where in this range, the model does not associate the label with feature $z_u$ during testing.
Beyond \textbf{20.83\%}, the model transitions from \textbf{FM to FG}, as Avg-MP-Diff and Avg-TestAcc-Diff exceed the thresholds, further aligning with our Grad-Cam analysis where in this region, the model begins to rely on $z_u$ during testing. The results correspond to NICO++, MobileViT setting.

\clearpage

\subsection{\textbf{For Medical Abstracts-RoBERTa:  (During training we have 878 samples of Class 3 in which we introduce $z_u$ in varying ratios (\%))}}

\begin{table}[!ht]
    \centering
    \caption{Thresholds ($\sigma_1$ and $\sigma_2$) analysis for Medical Abstracts-RoBERTa Setup}
    \begin{tabular}{|l|l|l|l|l|}
    \hline
        \textbf{Ratio (\%) of $x_u$} & \textbf{Avg MP\(_{0,3}\)} & \textbf{Avg-MP-} & \textbf{Avg Test} & \textbf{Avg-TestAcc} \\
        \textbf{Train Samples} & \textbf{(in \%)} & \textbf{Diff (in \%)} & \textbf{Accuracy (in \%)} & \textbf{-Diff (in \%)} \\ \hline
        0.0 & 10.64 & 0 & 69.17 & 0 \\ \hline
        0.11 & N/A & N/A & N/A & N/A \\ \hline
        0.23 & N/A & N/A & N/A & N/A \\ \hline
        0.46 & N/A & N/A & N/A & N/A \\ \hline
        0.68 & N/A & N/A & N/A & N/A \\ \hline
        0.91 & 9.69 & -0.95 & 68.01 & 1.16 \\ \hline
        1.14 & 9.03 & -1.61 & 69.76 & -0.59 \\ \hline
        1.37 & 13.33 & 2.69 & 76.28 & -7.11 \\ \hline
        1.59 & 13.02 & 2.38 & 68.38 & 0.79 \\ \hline
        1.82 & 12.48 & 1.84 & 67.72 & 1.45 \\ \hline
        2.05 & 11.18 & 0.54 & 73.72 & -4.55 \\ \hline
        2.28 & 6.06 & -4.58 & 73.91 & -4.74 \\ \hline
        2.51 & 11.68 & 1.04 & 67.72 & 1.45 \\ \hline
        2.96 & 11.48 & 0.84 & 68.97 & 0.2 \\ \hline
        3.42 & 16.62 & 5.98 & 67.46 & 1.71 \\ \hline
        4.56 & 58.55 & 47.91 & 54.68 & 14.49 \\ \hline
        5.69 & 45.43 & 34.79 & 42.82 & 26.35 \\ \hline
        11.39 & 94.35 & 83.71 & 10.01 & 59.16 \\ \hline
        22.78 & 100 & 89.36 & 0.0 & 69.17 \\ \hline
        34.17 & 100 & 89.36 & 0.0 & 69.17 \\ \hline
        45.56 & 100 & 89.36 & 0.0 & 69.17 \\ \hline
    \end{tabular}
    \label{tab:THRESH_MEDICAL}
\end{table}

For \textbf{Medical Abstracts-RoBERTa} as well, the thresholds, \textbf{$\sigma_1$ = 3.5\% and $\sigma_2$ = 3\%}, remain robust and perfectly applicable to distinguish \textbf{feature memorization and feature generalization}, as observed in Table \ref{tab:THRESH_MEDICAL}.
\textbf{FM} occurs with the $x_u$ train samples ratio lying between \textbf{0.91\% and 2.96\%}, with both Avg-MP-Diff and Avg-TestAcc-Diff remaining below the thresholds, also aligning with the SHAP-Score analysis (Fig. \ref{fig:fm_fl_gradcam_medical_riverdale}), where in this range, the model does not associate the label with feature $z_u$ during testing.
Beyond \textbf{2.96\%}, the model transitions from \textbf{FM to FG}, as Avg-MP-Diff and Avg-TestAcc-Diff exceed the thresholds, further aligning with our SHAP-Score analysis where in this region, the model begins to rely on $z_u$ during testing. The results correspond to Medical Abstracts-RoBERTa setting.

\clearpage

\subsection{\textbf{For Emotions-BERT:  (During training we have 572 samples of Class 4 in which we introduce $z_u$ in varying ratios (\%))}}

\begin{table}[!ht]
    \centering
    \caption{Thresholds ($\sigma_1$ and $\sigma_2$) analysis for Emotions-BERT Setup}
    \begin{tabular}{|l|l|l|l|l|}
    \hline
        \textbf{Ratio (\%) of $x_u$} & \textbf{Avg MP\(_{2,4}\)} & \textbf{Avg-MP-} & \textbf{Avg Test} & \textbf{Avg-TestAcc} \\
        \textbf{Train Samples} & \textbf{(in \%)} & \textbf{Diff (in \%)} & \textbf{Accuracy (in \%)} & \textbf{-Diff (in \%)} \\ \hline
        0.0 & 0.0 & 0 & 92.45 & 0 \\ \hline
        0.17 & N/A & N/A & N/A & N/A \\ \hline
        0.35 & N/A & N/A & N/A & N/A \\ \hline
        0.7 & N/A & N/A & N/A & N/A \\ \hline
        1.05 & N/A & N/A & N/A & N/A \\ \hline
        1.4 & N/A & N/A & N/A & N/A \\ \hline
        1.75 & N/A & N/A & N/A & N/A \\ \hline
        2.1 & 0 & 0 & 90.25 & 2.2 \\ \hline
        2.45 & 0 & 0 & 91.19 & 1.26 \\ \hline
        2.8 & 0 & 0 & 92.45 & 0.0 \\ \hline
        3.5 & 0 & 0 & 93.08 & -0.63 \\ \hline
        5.24 & 0 & 0 & 92.57 & -0.12 \\ \hline
        6.99 & 6.27 & 6.27 & 89.94 & 2.52 \\ \hline
        7.87 & 3.7 & 3.7 & 89.94 & 2.52 \\ \hline
        8.74 & 17 & 17 & 84.7 & 7.76 \\ \hline
        10.49 & 18.27 & 18.27 & 89.31 & 3.14 \\ \hline
        11.36 & 15.82 & 15.82 & 89.1 & 3.35 \\ \hline
        12.24 & 23.04 & 23.04 & 89.1 & 3.35 \\ \hline
        13.99 & 28.23 & 28.23 & 82.39 & 10.06 \\ \hline
        14.86 & 31.08 & 31.08 & 88.68 & 3.77 \\ \hline
        17.48 & 35.72 & 35.72 & 86.79 & 5.66 \\ \hline
        26.22 & 70.56 & 70.56 & 68.13 & 24.32 \\ \hline
        34.97 & 76.22 & 76.22 & 44.65 & 47.8 \\ \hline
        52.45 & 98.93 & 98.93 & 21.38 & 71.07 \\ \hline
        69.93 & 97.87 & 97.87 & 4.82 & 87.63 \\ \hline
        87.41 & 100 & 100 & 1.68 & 90.78 \\ \hline
    \end{tabular}
    \label{tab:THRESH_EMOTIONS}
\end{table}

For \textbf{Emotions-BERT} as well, the thresholds, \textbf{$\sigma_1$ = 3.5\% and $\sigma_2$ = 3\%},  remain robust and perfectly applicable to distinguish \textbf{feature memorization and feature generalization}, as observed in Table \ref{tab:THRESH_EMOTIONS}.
\textbf{FM} occurs with the $x_u$ train samples ratio lying between \textbf{2.1\% and 5.24\%}, with both Avg-MP-Diff and Avg-TestAcc-Diff remaining below the thresholds, also aligning with the SHAP-Score analysis (Fig. \ref{fm_fl_gradcam_emotions}), where in this range, the model does not associate the label with feature $z_u$ during testing.
Beyond \textbf{5.24\%}, the model transitions from \textbf{FM to FG}, as Avg-MP-Diff and Avg-TestAcc-Diff exceed the thresholds, further aligning with our SHAP-Score analysis where in this region, the model begins to rely on $z_u$ during testing. The results correspond to Emotions-BERT setting.

\clearpage

\subsection{\textbf{For Emotions-RoBERTa:  (During training we have 572 samples of Class 4 in which we introduce $z_u$ in varying ratios (\%))}}

\begin{table}[!ht]
    \centering
    \caption{Thresholds ($\sigma_1$ and $\sigma_2$) analysis for Emotions-RoBERTa Setup}
    \begin{tabular}{|l|l|l|l|l|}
    \hline
        \textbf{Ratio (\%) of $x_u$} & \textbf{Avg MP\(_{3,4}\)} & \textbf{Avg-MP-} & \textbf{Avg Test} & \textbf{Avg-TestAcc} \\
        \textbf{Train Samples} & \textbf{(in \%)} & \textbf{Diff (in \%)} & \textbf{Accuracy (in \%)} & \textbf{-Diff (in \%)} \\ \hline
        0.0 & 46.64 & 0 & 88.24 & 0 \\ \hline
        0.17 & N/A & N/A & N/A & N/A \\ \hline
        0.35 & N/A & N/A & N/A & N/A \\ \hline
        0.7 & N/A & N/A & N/A & N/A \\ \hline
        1.05 & N/A & N/A & N/A & N/A \\ \hline
        1.4 & N/A & N/A & N/A & N/A \\ \hline
        1.75 & N/A & N/A & N/A & N/A \\ \hline
        2.1 & N/A & N/A & N/A & N/A \\ \hline
        2.45 & N/A & N/A & N/A & N/A \\ \hline
        2.8 & N/A & N/A & N/A & N/A \\ \hline
        3.5 & 47.69 & 1.05 & 88 & 0.24 \\ \hline
        3.85 & 38.8 & -7.84 & 91 & -2.67 \\ \hline
        4.2 & 45.57 & -1.07 & 85.64 & 2.6 \\ \hline
        4.55 & 43.06 & -3.59 & 86.91 & 1.33 \\ \hline
        5.24 & 44.41 & -2.24 & 85.64 & 2.61 \\ \hline
        6.12 & 47.89 & 1.25 & 86.91 & 1.33 \\ \hline
        6.99 & 48.69 & 2.04 & 86.91 & 1.33 \\ \hline
        10.49 & 53.95 & 7.31 & 84.18 & 4.06 \\ \hline
        13.99 & 57.46 & 10.82 & 84.85 & 3.39 \\ \hline
        17.48 & 69.95 & 23.31 & 82.42 & 5.82 \\ \hline
        26.22 & 73.19 & 26.55 & 75.64 & 12.61 \\ \hline
        34.97 & 79.07 & 32.42 & 73.45 & 14.79 \\ \hline
        52.45 & 91.51 & 44.86 & 55.27 & 32.97 \\ \hline
        69.93 & 95.61 & 48.96 & 44.85 & 43.39 \\ \hline
        87.41 & 98.59 & 51.95 & 22.06 & 66.18 \\ \hline
    \end{tabular}
    \label{tab:THRESH_EMOTIONS_Roberta}
\end{table}

For \textbf{Emotions-RoBERTa} as well, the thresholds, \textbf{$\sigma_1$ = 3.5\% and $\sigma_2$ = 3\%},  remain robust and perfectly applicable to distinguish \textbf{feature memorization and feature generalization}, as observed in Table \ref{tab:THRESH_EMOTIONS_Roberta}.
\textbf{FM} occurs with the $x_u$ train samples ratio lying between \textbf{3.5\% and 6.99\%}, with both Avg-MP-Diff and Avg-TestAcc-Diff remaining below the thresholds, also aligning with the SHAP-Score analysis (Fig. \ref{fm_fl_gradcam_emotions_roberta}), where in this range, the model does not associate the label with feature $z_u$ during testing.
Beyond \textbf{6.99\%}, the model transitions from \textbf{FM to FG}, as Avg-MP-Diff and Avg-TestAcc-Diff exceed the thresholds, further aligning with our SHAP-Score analysis where in this region, the model begins to rely on $z_u$ during testing. The results correspond to Emotions-RoBERTa setting.

\clearpage

\section{Handling Minimum Effect Size For Recognizing $z_u$}

% \textcolor{blue}{As discussed in Section~\ref{sec:recognize_zu}, we check whether the $S_{\rm{sens}}$ scores in the FM and FG zones (when p-value $<$ 0.05) are above the minimum effect threshold $\rm{T}$ as defined in ~\eqref{eq:sensScore}. From Fig.~\ref{fig:min_effect_size_analysis} we can clearly observe that the $S_{\rm{sens}}$ scores in the FM-FG zones are above the threshold $\rm{T}$ depicting that the feature is recognized while being above the minimum effect threshold. Note that, in Zone (A), where neither FM nor FG occurs, $p\text{-}value \geq 0.05$ for all seeds, so $z_u$ is not recognized irrespective of $\rm{T}$, hence $S_{\rm{sens}}$ is not plotted there.}

\begin{figure*}[hbt!]
    \centering
    \begin{subfigure}{0.48\textwidth}
        \centering
        \includegraphics[width=1.0\linewidth]{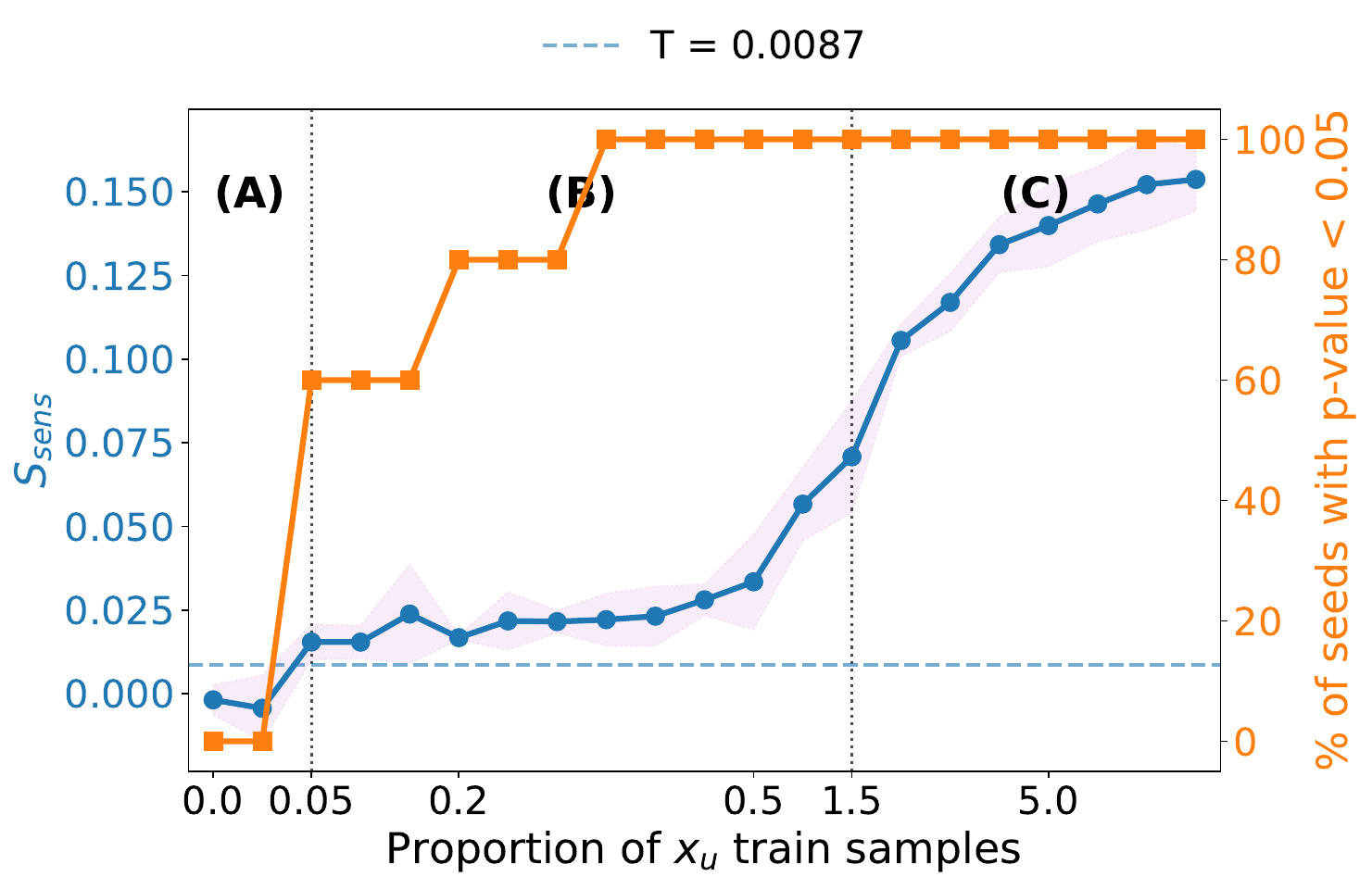}
        \caption{CIFAR10,ResNet9 with $z_u$ in class 0 in train and class 4 in test.}
    \end{subfigure}
    \hspace{0.1cm}
    \begin{subfigure}{0.48\textwidth}
        \centering
        \includegraphics[width=1.0\linewidth]{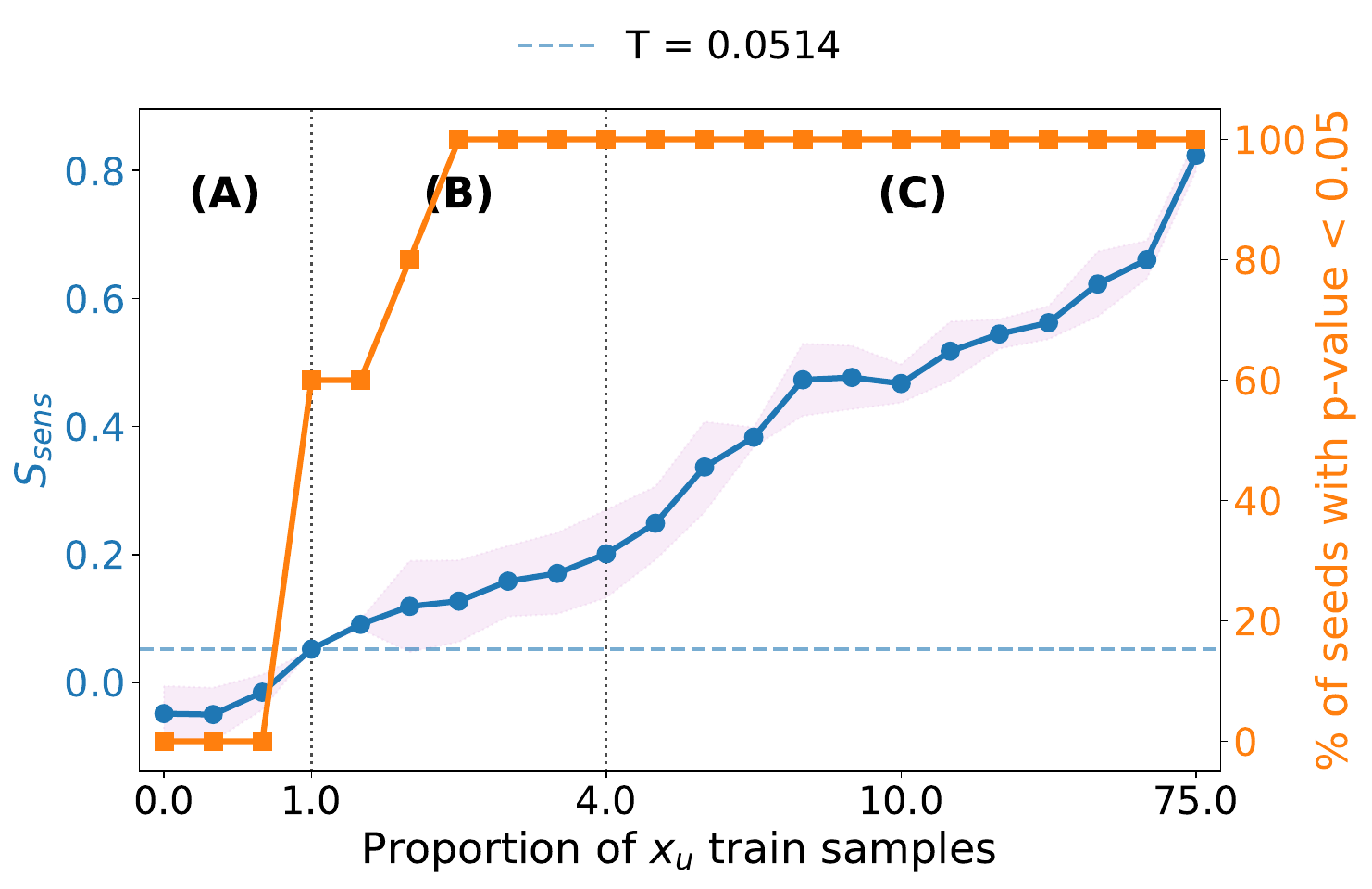}
        \caption{CIFAR100,GoogleNet with $z_u$ in class 2 in train and class 7 in test.}
    \end{subfigure}
    \begin{subfigure}{0.48\textwidth}
        \centering
        \includegraphics[width=1.0\linewidth]{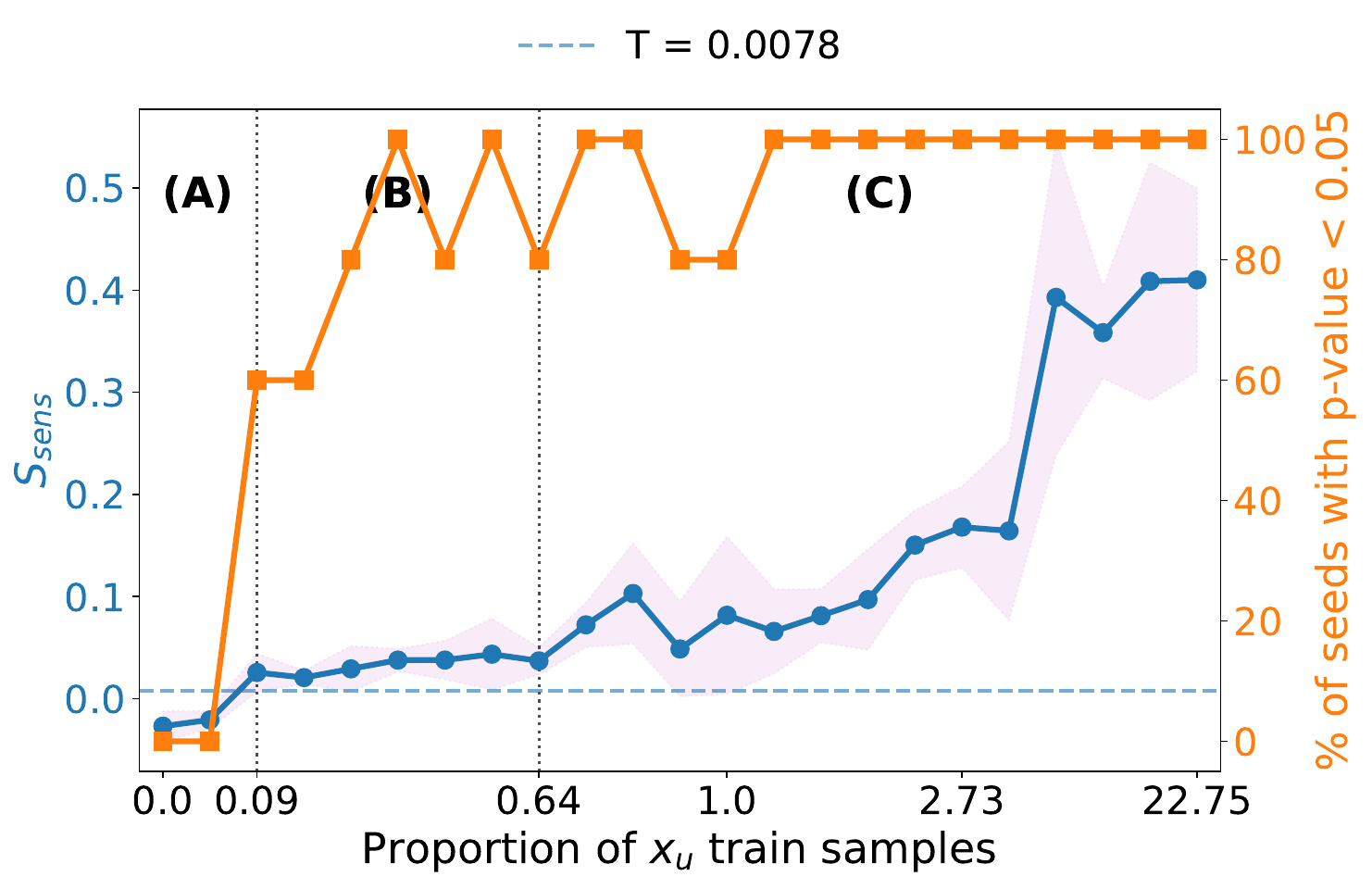}
        \caption{UTK-Face,ResNet18 with $z_u$ in class 3 in train and class 2 in test.}
    \end{subfigure}
    \hspace{0.1cm}
    \begin{subfigure}{0.48\textwidth}
        \centering
        \includegraphics[width=1.0\linewidth]{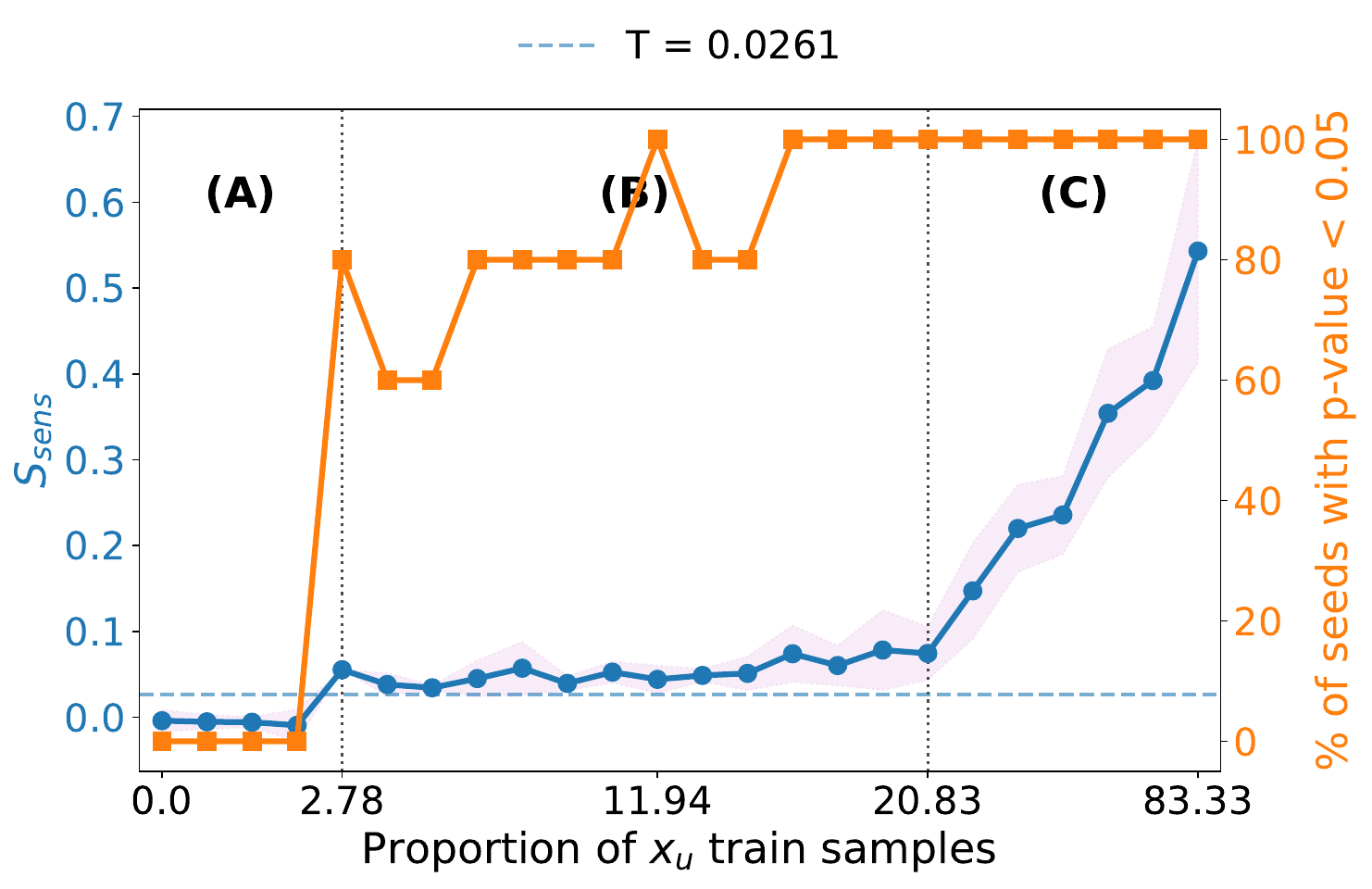}
        \caption{NICO++,MobilViT with $z_u$ in class 6 in train and class 9 in test.}
    \end{subfigure}

    \caption{$S_{\rm{sens}}$ in FM (Zone B) and FG (Zone C) regimes are above the minimum effect size threshold $\rm{T}$ as computed using ~\eqref{eq:sensScore}.}
    \label{fig:min_effect_size_analysis}
\end{figure*}

\end{document}